\documentclass[10pt,twocolumn,letterpaper]{article}
\usepackage[T1]{fontenc}

\usepackage[pagenumbers]{paper/temp}

\usepackage{booktabs,multirow}
\usepackage{float}
\usepackage{graphicx}
\usepackage{makecell}
\usepackage{cuted}
\usepackage{algorithm}
\usepackage{algpseudocode}
\usepackage{colortbl}
\usepackage{tabularx}

\usepackage{amsthm}
\usepackage{amsmath,amsfonts,bm,amssymb}
\usepackage{comment}
\newtheorem{theorem}{Theorem}
\newtheorem{lemma}{Lemma}

\newtheorem{proposition}{Proposition}

\newcommand{\accf}{\mathrm{Acc}_{\mathcal F}}
\newcommand{\accr}{\mathrm{Acc}_{\mathcal R}}

\usepackage{xurl}
\usepackage{hyperref}

\hypersetup{
    colorlinks=true,
    allcolors=blue
}

\title{SCULPT: Selective Class Unlearning with
Layerwise Projection Transformations}

\DeclareRobustCommand{\equalcontribnote}{%
    \parbox[t]{0.88\columnwidth}{%
        \raggedright
        Equal contribution. Emails:\\
        \urlstyle{same}
        \nolinkurl{seyedehmahdieh.mirmahdi@adelaide.edu.au}\\
        \nolinkurl{mahalakshmi.sabanayagam@adelaide.edu.au}
    }%
}

\author{
{\normalsize\normalfont
Mahdieh Mirmahdi\thanks{\equalcontribnote}
\quad
Mahalakshmi Sabanayagam\footnotemark[1]
\quad
Hemanth Saratchandran
\quad
Simon Lucey
}
\\[6pt]
{\normalsize\normalfont
Australian Institute for Machine Learning, Adelaide University}
}

\begin{document}

\maketitle
\begingroup
\renewcommand{\thefootnote}{}
\footnotetext{\textit{Preprint.}}
\endgroup
\begin{abstract}

Class-level machine unlearning aims to remove learned information about one or more target classes while preserving performance on the remaining classes. However, existing unlearning methods are commonly evaluated through output-level predictions, which may not reflect the information retained in intermediate representations. A model can stop predicting a forgotten class while its internal representations remain largely unchanged. In this work, we introduce \textbf{Selective Class Unlearning with Layerwise Projection Transformations (SCULPT)}, a projection-based framework that addresses forgetting at both the output and representation levels without updating model parameters. SCULPT progressively applies orthogonal projections across depth, using an objective that rewards lower margins for target classes and penalizes changes to logits for retained classes. Across vision and vision-language settings, experiments on CIFAR-10 and ImageNet-1K show effective single- and multi-class unlearning, with strong forgetting and retention performance compared to existing methods. Beyond output-level forgetting, SCULPT reduces forget-class recoverability from intermediate representations, addressing a limitation of classifier-level unlearning.
\end{abstract}

\section{Introduction}
\label{sec:intro}

Modern machine learning models are trained on large, heterogeneous data that can contain proprietary or sensitive information \citep{hacker2021legal,cooper2025files} as well as corrupted data \citep{goldblum2022dataset}. 
This creates a practical need to selectively remove the influence of such data samples from the trained model while preserving the capabilities it learned from the remaining data.
% Therefore, there is a practical necessity to selectively remove the influence of such data samples from the trained model while preserving the capabilities it learned from the remaining data.
% there is a practical necessity to selectively remove specific data's influence in the trained model to ensure legal compliance or to avoid introducing unwanted model behavior.
% These concerns motivate the removal of specific data's influence in the trained model.  
The gold standard solution is to retrain the model with only the remaining data. However, it is computationally expensive, particularly when removal requests are frequent and models are extremely large. Machine unlearning addresses this challenge by seeking to remove the influence of specified training data without retraining the entire model from scratch \citep{cao2015towards,bourtoule2021machine}.
% A na\"{i}ve solution of retraining the model from scratch for each removal request is prohibitively expensive. To address this, machine unlearning studies how to \emph{remove or suppress} the influence of specific training data points without retraining \citep{cao2015towards,bourtoule2021machine}. 
%Mahdieh version
In this work, we focus on class-level unlearning, where the goal is to forget one or more target classes while preserving performance on the remaining classes.
% Maha version
Depending on the application, the removal target may comprise individual examples, classes, or concepts. %In this work, we focus on single- and multi-class unlearning, in which the goal is to remove specific categories represented as the \emph{forget set} from the trained model while preserving performance on retained categories represented as the \emph{retain set}. %, and assess what information remains recoverable from the edited representations.
In this work, we focus on single- and multi-class unlearning, where examples from selected categories form the \emph{forget set} and those from the remaining categories form the \emph{retain set}. The goal is to remove knowledge of the selected categories from the model’s parameters while preserving performance on the retained categories.

A central challenge in machine unlearning is distinguishing removal of information from mere suppression of the model's outputs \citep{cooper2026machine}. A model may stop predicting a specific class while retaining features that allow another classifier to recognize it \citep{seo2025revisiting,gao2026illusion}. Conversely, a model trained without particular examples may still recognize their class through information learned from other data \citep{cooper2026machine}. 
Low accuracy on the forget set therefore does not establish that the target class information has been removed or characterize how much class information remains accessible in the model’s representations.
% Low forget accuracy therefore establishes output suppression, but does not characterize the class information that remains accessible. %additional evidence is needed to characterize what remains recoverable.

A common approach updates pretrained parameters through objectives that balance forgetting and retention \citep{golatkar2020eternal,graves2021amnesiac,neel2021descent,kurmanji2023towards,fan2024salun,thudi2022unrolling,zhou2025decoupled,bonato2024retain}. 
% However, this parameter update can be fragile and can conceal the actual class information in the model despite achieving low forget accuracy and high retain accuracy. %Evidence shows that these output metrics can conceal the actual class information in the model, allowing newly trained probes to recover them \citep{seo2025revisiting,gao2026illusion}. 
Such updates can achieve low forget and high retain accuracies while leaving class information accessible in the model’s representations.
Studies of language models further show that subsequent quantization can restore information apparently removed by several approximate unlearning methods, illustrating how their effects can be reversed by subsequent model modifications  \citep{zhang2025catastrophic}. 
% Furthermore, studies of language models show that subsequent quantization can restore information suppressed by several approximate unlearning methods that update the pretrained parameters of the model \citep{zhang2025catastrophic}. 
% Studies of language models further show that quantization can recover information apparently removed by several approximate unlearning methods, illustrating how their effects can be reversed by subsequent model modifications \citep{zhang2025catastrophic}.
\begin{figure*}[t]
  \centering
  \hspace*{-0.4cm}\includegraphics[width=\textwidth]{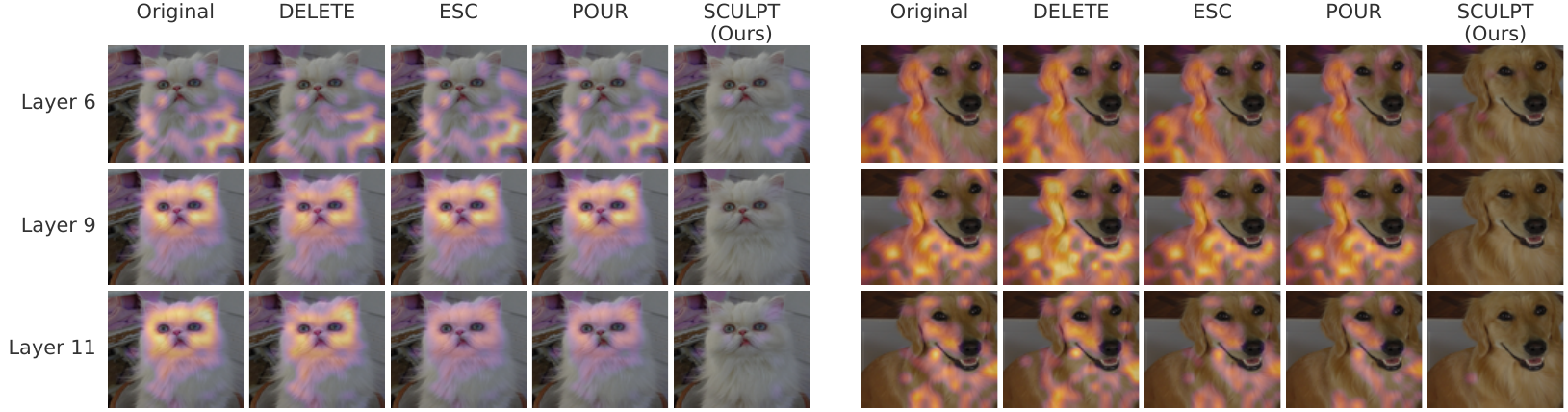}
%   \caption{\textbf{Class-specific sparse Autoencoder (SAE) features across ViT-B/16 blocks.}
% Activation of the SAE features most specific to the forget class (Persian
% cat, left; golden retriever, right) at blocks 6, 9 and 11. DELETE, ESC and
% POUR leave them largely intact; SCULPT removes them across depth. SAEs are
% trained on the original model and fixed across methods.}
\caption{\textbf{SCULPT removes activations associated with the forgotten classes across depth, while other parameter update (DELETE) and projection-based unlearning baselines (ESC and POUR) leave them largely intact.}
We visualize class-specific activation of the sparse Autoencoder (SAE) features at blocks 6, 9, and 11 (pre-head) of ViT B/16 for two ImageNet-1K forget classes, Persian cat (left) and golden retriever (right).
The SAEs are trained on the original model and fixed across all methods.}
\vspace{-0.2cm}
\label{fig:sae_single}
\end{figure*}

% A more promising alternative
Another strategy is \emph{projection-based unlearning}, which offers an explicit intervention on the features while keeping the pretrained model weights frozen \citep{kodge2024deep,chen2024machine,lee2025esc,le2026pour,pramanik2026selective}. 
These methods unlearn by removing the directions that are highly associated with the forget set but are weakly associated with the retain set. Identifying a direction associated with a class, however, does not by itself establish that removing it makes the class information inaccessible.
% These methods unlearn by identifying the directions that support high forget features and low retain features.  Similar to parameter update approaches, projection-based unlearning strategies also do not guarantee complete removal of target information since identifying a direction associated with a class does not fully determine the consequences of removing it. 
An intervention near the classifier may alter its current decisions while leaving features that allow a newly trained probe to recognize the forgotten class \citep{seo2025revisiting,gao2026illusion}.
% useful to a newly trained probe \citep{seo2025revisiting,gao2026illusion}. 
% Applying projections at several layers also requires evidence beyond output suppression to establish reduced recoverability. At the same time, it 
Applying projections at several layers introduces a greater challenge since features at the earlier layers are highly shared across forget and retain classes \cite{alain2016understanding,elhage2022toy}.
% features associated with the forgotten class can support retained decisions, 
% So broader interventions risk greater collateral damage \citep{kodge2024deep,lee2025esc,le2026pour}. 
Removing more directions or intervening across more layers can therefore damage representations needed for retained class predictions \citep{kodge2024deep,lee2025esc,le2026pour}.
These limitations call for separately evaluating the class
information that remains accessible after the intervention alongside accuracy on forget and retain sets.

Motivated by these considerations, in this paper we propose \textbf{Selective Class Unlearning with Layer-wise Projection Transformations (SCULPT)}, which learns removal subspaces according to their downstream effects on predictions for both the forget and retain sets. At each selected layer of a frozen pretrained network, SCULPT inserts an orthogonal projection that removes the span of a learned basis. The subspace is optimized through the downstream computation using an objective that rewards reductions in forgotten-class margins while penalizing changes to retained logits. For a given rank, all removal directions are optimized jointly on the Grassmann manifold. 
To intervene across depth, projections are fitted sequentially with earlier edits active, while the pretrained weights remain fixed throughout. 
We assess the information remaining in the edited representations using newly trained probes and a representation-level membership inference attack (rMIA). %, with models retrained without the forgotten class serving as references. 
Experiments across vision and vision-language settings show that \emph{SCULPT achieves low forget accuracy and high retain accuracy, together with reduced recoverability} under the rMIA and probes we evaluate, as shown in \Cref{fig:sae_single}.
% Our \textbf{contributions} are:

% \noindent $\mathbf{1.}$ We propose

% \noindent $\mathbf{(2)}$

Our main contributions are summarized as follows:

\noindent\textbf{1) The unlearning illusion.}~We theoretically prove and empirically show
 that perfect output-level forgetting can leave the class fully
recoverable from the representations, even after projection edits such as
POUR \citep{le2026pour} and ESC \citep{lee2025esc}.

\noindent\textbf{2)} We propose \textbf{Selective Class Unlearning with Layerwise Projection Transformations (SCULPT)}, a projection-based unlearning method with frozen weights, 
that removes a forget subspace at every layer based on its effect on the predictions. 
Theoretically, we show that SCULPT across layers reduces the forget class information successfully. 

% a frozen-weight method that removes a forget
% subspace at every layer, chosen by its effect on the predictions and
% optimised on the Grassmann manifold with automatic rank selection.

% \noindent\textbf{3) Forgetting inside the network.}~On CIFAR-10 and
% ImageNet-1K with ResNets and ViTs, SCULPT matches the best output-level
% methods within $0.4$ HM while lowering probe accuracy by $8$--$16$ points,
% and transfers unchanged to CLIP and LLaVA.

\noindent\textbf{3) Effective forgetting and reduced recoverability.}~On CIFAR-10 and
ImageNet-1K with ResNets and ViTs, SCULPT shows strong forgetting and retention within $0.4$ harmonic mean, as well as reduced recoverability with $8$--$16\%$ lower probe accuracy compared to existing methods. The results also transfer to vision-language experiments on CLIP and LLaVA.

% \paragraph{What is the key insight behind our method?}

% \paragraph{What do we propose, and what are our contributions?}

\section{Related Work}
\label{sec:related_work}

Machine unlearning methods differ in both their intervention mechanisms and their criteria for balancing forgetting and retention. We discuss parameter modification and subspace interventions, distinguishing objectives defined on features from explicit removal of their components. %\\

\noindent\textbf{Unlearning through parameter updates.}
A common approach modifies an existing model using objectives that counteract learning on the forget set while preserving performance on retained data. %Basic strategies include maximizing the forget loss and training with incorrect labels \citep{golatkar2020eternal,graves2021amnesiac}.
% Beyond these baselines, 
\citet{golatkar2020eternal} develop scrubbing procedures that perturb weights using calibrated noise and Fisher information.
Amnesiac Unlearning reverses recorded parameter updates from training batches containing the requested data
\citep{graves2021amnesiac}.
\citet{thudi2022unrolling} analyze the contribution of training examples through an expansion of SGD and derive a correction using a single forget gradient.
For convex models, \citet{neel2021descent} establish deletion guarantees through optimization and reservoir sampling.

Other methods explicitly regulate which parameters change or how forgetting interacts with retention.
SCRUB uses the original model as a teacher, encouraging disagreement on forget examples and agreement on retained examples
\citep{kurmanji2023towards}.
SalUn restricts optimization to weights selected using the
magnitude of forget loss gradients \citep{fan2024salun}.
Selective Synaptic Dampening instead uses Fisher importance estimates to dampen parameters that are important to the forget set relative to the training set \citep{foster2024fast}. %, without iterative optimization \citep{foster2024fast}.

Parameter updates can also be guided by feature geometry or distillation.
SCAR moves forget features toward another class distribution using a modified Mahalanobis distance, while distillation on external images preserves utility without requiring retain set \citep{bonato2024retain}.
DELETE separates forgetting and retention through masked distillation targets that suppress forgotten classes while preserving relative probabilities among remaining classes \citep{zhou2025decoupled}.
Although these objectives use features or logits, their interventions update the model parameters whose forgetting can be reversed through quantization, as shown in language models \cite{zhang2025catastrophic}. %\\

\noindent\textbf{Unlearning through projections and subspace constraints.}
Subspace methods use feature representation geometry to identify components for removal to achieve the unlearning goal. %or directions in which updates can proceed with limited interference.
UNSC estimates retained activation subspaces and projects gradients into their approximate nullspaces %, combining these constraints with pseudo labels for forget examples 
\citep{chen2024machine}.
Deep Unlearning estimates forget and retain activation spaces across layers using singular value decomposition, reduces their overlap to identify class discriminatory components, and suppresses these components through direct weight edits \citep{kodge2024deep}.
% These methods illustrate how subspace operations can be implemented through parameter modification.
% 
Explicit representation projections provide another intervention mechanism. ESC removes leading principal directions estimated from forget embeddings while freezing the backbone \citep{lee2025esc}. %Its learned variant refines the transformation using a mask \citep{lee2025esc}.
CSE identifies a compact subset of encoder channels through contrastive generalized eigenanalysis and applies calibrated attenuation across selected layers \citep{pramanik2026selective}. % without retraining or modifying task heads \citep{pramanik2026selective}. 
POUR derives an orthogonal projection from the forgotten class direction using the penultimate layer features \citep{le2026pour}. % Neural Collapse geometry, with optimality results under specified geometric and statistical assumptions. It also introduces a distillation variant that updates the feature extractor toward projected teacher representations \citep{le2026pour}.

Projecting only the final layer features can achieve perfect output suppression \citep{le2026pour} while leaving the class information recoverable from both earlier layers and the projected features, as we show in \Cref{fig:sae_single} and \Cref{thm:nc_recoverability_main}. 
We systematically examine how projection depth and rank determine residual class recoverability. In addition to achieving strong output suppression, our learned projections across depth reduce recoverability evaluated by newly trained probes and rMIA while preserving retained utility.

\section{Preliminaries}
\begin{figure}[t]
    \centering
    \includegraphics[width=\linewidth]{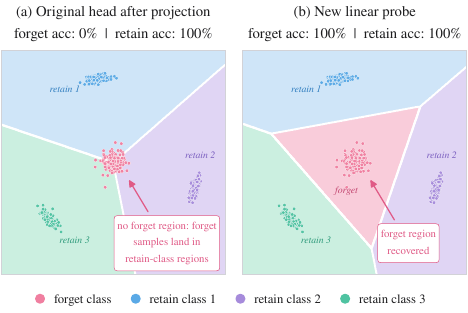}
    \caption{\textbf{Perfect output suppression can preserve complete class
recoverability (\Cref{thm:nc_recoverability_main}).} Penultimate features under neural collapse
features~\citep{papyan2020prevalence} after projecting out the
forget-class direction $w_c$; shaded areas are decision regions.
(a)~The original head finds no forget-class region (forget accuracy $0\%$, retain accuracy
$100\%$). (b)~A new linear classifier on the same projected features
recovers it ($100\%$ on every class).
}
    % \vspace{-0.2cm}
    \label{fig:illusion}
\end{figure}
\paragraph{Problem Setup.}
Let $f:\mathcal{X}\to\mathbb{R}^C$ be a classifier pretrained
on a dataset $\mathcal{D}=\{(x_i,y_i)\}_{i=1}^N$ of $C$ classes,
$f_i$ denotes $i$-th class prediction,
and let $h_\ell(x)\in\mathbb{R}^{d_\ell}$ denote its
representation at layer $\ell$.
Given a target class $c$, we define the forget set
$\mathcal{F}=\{(x,y)\in\mathcal{D}:y=c\}$ and the retain set
$\mathcal{R}=\mathcal{D}\setminus\mathcal{F}$.
Our objective is to remove information associated with
$c$ in both the model's predictions and intermediate
representations, while preserving its behavior on the
retain classes. \\

\noindent\textbf{Unlearning Illusion.}
Class unlearning is commonly evaluated by suppressing forget-class
predictions while preserving retain accuracy~\cite{fan2024salun,
zhou2025decoupled,chen2024machine,lee2025esc}.
Suppression, however, does not imply
removal~\cite{gao2026illusion,cooper2026machine}. 
% For penultimate features
% $h_L$ and a linear head $z = W h_L + b$, applying the projection
% $Q = I - w_c w_c^\top/\|w_c\|^2$~\cite{le2026pour} yields
% $\hat z = W Q h_L + b = (WQ)\,h_L + b$.
% Projecting the penultimate features is therefore equivalent to editing
% the classifier weights, and every earlier representation is left
% unchanged. \Cref{thm:nc_recoverability_main} shows that this edit is already
% optimal at the output, yet the class information is not removed, as the forgotten class can be perfectly recovered from $\hat{z}$. We illustrate this in \Cref{fig:illusion}.
% 
Let $h_L$ denote the penultimate features and $z = Wh_L + b$ the logits of a linear classifier head.
Under neural collapse, features within each class concentrate around their class mean, the centered class means form a regular simplex, and each classifier weight aligns with its corresponding centered mean \citep{papyan2020prevalence}.
Motivated by this geometry, \citep{le2026pour} projects $h_L$ onto the orthogonal complement of the forgotten class weight $w_c$ ($c$-th row of $W$) using $Q = I - w_c w_c^\top/\|w_c\|^2$.
The resulting logits are $\hat{z} = WQh_L + b$, %= (WQ)h_L + b$, 
so the projection is equivalent to a classifier weight edit applied after all earlier representations have been computed.
Under the assumptions of \Cref{thm:nc_recoverability_main}, this edit is optimal for the output objective, yet the edited logits $\hat{z}$ still allow perfect recovery of forgotten class membership (proof in \Cref{app:theory}).
\Cref{fig:illusion} illustrates this distinction.

\begin{figure*}[t]
  \centering
  \includegraphics[width=\textwidth]{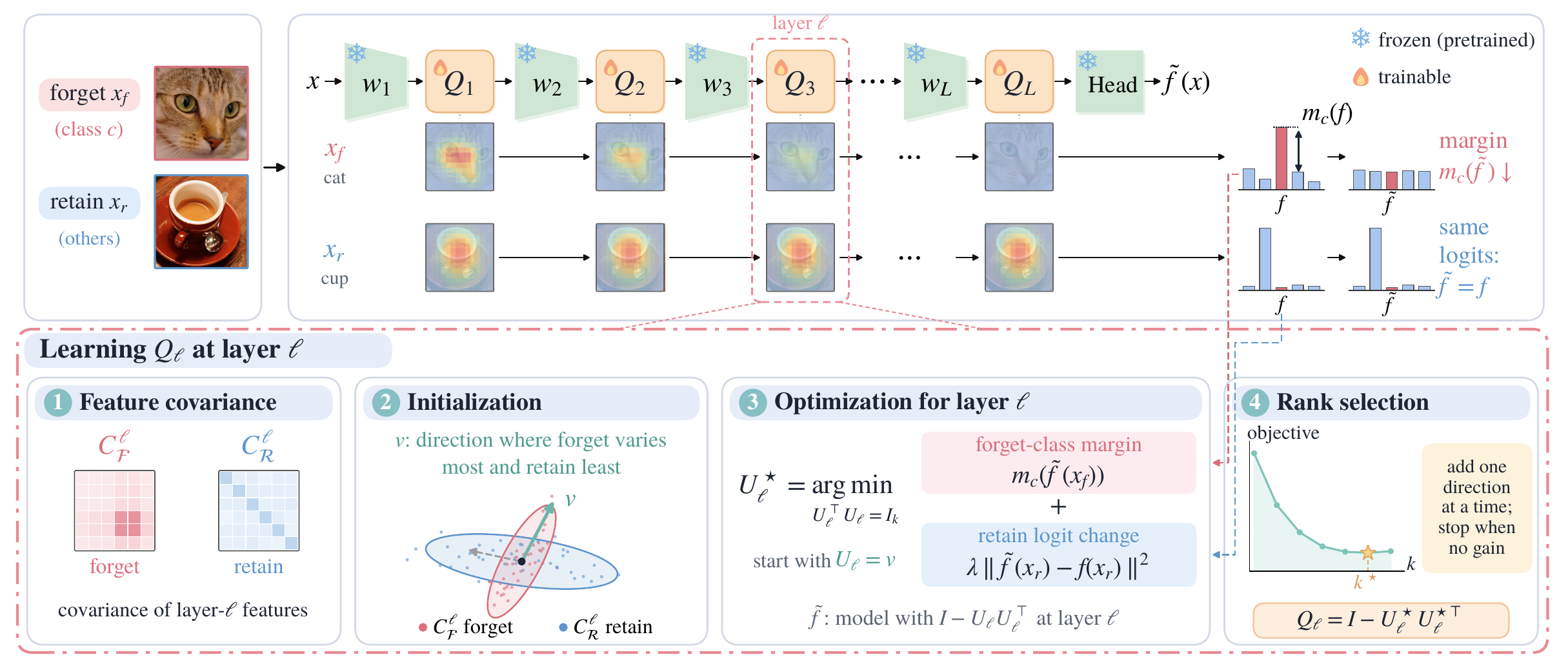}
\caption{\textbf{Overview of SCULPT.}
A frozen network is progressively edited through layerwise projections
$Q_\ell=I-U_\ell U_\ell^\top$, suppressing forget class margin
%across network depth 
while preserving retain-class predictions across depth.
Each projection $Q_\ell$ is learned sequentially, %by optimizing \eqref{eq:obj_main}, 
with preceding projections fixed:
(1)~compute forget and retain feature covariances;
(2)~initialize the removal subspace via generalized eigenvectors;
(3)~optimize \eqref{eq:obj_main} on the Grassmann manifold; % to suppress forget-class margins while preserving retain logits; 
and
(4)~adaptively select the subspace rank through greedy expansion.
}
\vspace{-0.2cm}
  \label{fig:overview}
\end{figure*}

\begin{theorem}[Perfect output suppression can preserve complete class recoverability]
\label{thm:nc_recoverability_main}
Let \(C\ge3\), and suppose the final features \(h_L(x)\)  satisfy neural collapse and form a simplex geometry.
Fix a forget class \(c\). Let the original classifier be \(f(x)\) and the projected classifier be \(\tilde f(x)\) using $Q$.
Then:
\begin{enumerate}
    \item \(f(x)\) original classifier correctly predicts every class.
    \item \(\tilde f(x)\) projected classifier never predicts class \(c\).
    \item Every retain class remains correctly classified by \(\tilde f(x)\).
    \item A new affine multiclass classifier $g(x)$ recovers every class including forget class $c$ perfectly from \(Qh_L(x)\).
\end{enumerate}
Consequently, the accuracies on the forget class $c$ and other retain classes are
\[
\operatorname{Acc}(\tilde f_c(x)) = 0,
\qquad
\operatorname{Acc}(\tilde f_{i}(x)) = 1, \text{ for } i\ne c.\]
\[\operatorname{Acc}(g_c(x)) = 1,
\qquad
\operatorname{Acc}(g_{i}(x)) = 1, \text{ for } i\ne c.
\]
\end{theorem}

\noindent\textbf{Motivation.}
Theorem~\ref{thm:nc_recoverability_main} holds at the output, and the gap only widens
with depth: since the earlier representations are untouched, each remains
as informative about the forget class as before unlearning. On CIFAR-10,
POUR~\cite{le2026pour} suppresses the forget class at the output, yet
linear-probe~\cite{alain2016understanding} forget accuracy after
\texttt{layer3.1} and \texttt{layer4.1} stays at $90.9\%$ and $93.9\%$,
exactly as for the original model (~\Cref{tab:single-class}a).
\emph{Perfect output suppression is thus necessary but not sufficient for
unlearning.} We therefore seek an edit that (i)~suppresses the forget class
at the output while preserving retain accuracy, and (ii)~reduces how
recoverable the class is from intermediate representations. This leads SCULPT
to remove a forget subspace at every layer rather than at the output alone,
which lowers these probe accuracies to $85.5\%$ and $85.7\%$ at the same
output accuracy (\Cref{tab:single-class}a).

% \section{Selective Class Unlearning with Layer-wise Projection Transformations (SCULPT)}
\section{Our projection-based method: SCULPT}

\begin{algorithm}[t]
\caption{SCULPT}
\label{alg:sculpt}
\small
\begin{algorithmic}[1]
\Require model $f$, forget set $\mathcal F$, retain set $\mathcal R$,
first layer $\ell_0$
\Ensure unlearned model $\tilde f$
\State $\tilde f\gets f$
\For{$\ell=\ell_0,\ldots,L$}
  \State $C_{\mathcal F}^\ell,\,C_{\mathcal R}^\ell\gets$ (uncentred) covariances of $\tilde h_\ell$
  \State $U_\ell\gets\emptyset$,\; $U^\star_\ell\gets\emptyset$ \Comment{$k_\ell=0$: no edit}
  \For{$k=1,\ldots,k_{\max}$}
    \State $U_\ell\gets[\,U_\ell,\ \text{top gen.\ eigvec.\ of }(C_{\mathcal F}^\ell,C_{\mathcal R}^\ell)\text{ in }U_\ell^{\perp}\,]$
    \State $U_\ell\gets$ Grassmann descent on $\mathcal J_\ell$ from $U_\ell$ \Comment{Eq.~\eqref{eq:objective}}
    \State \textbf{if} $\mathcal J_\ell(U_\ell)<\mathcal J_\ell(U^\star_\ell)$ \textbf{then} $U^\star_\ell\gets U_\ell$
    \State \textbf{if} $\mathcal J_\ell$ stops decreasing \textbf{then break}
  \EndFor
  \State apply $Q_\ell=I-U^\star_\ell U^{\star\top}_\ell$ at layer $\ell$ of $\tilde f$
\EndFor
\State \Return $\tilde f$
\end{algorithmic}
\end{algorithm}

We propose SCULPT, a projection-based method that unlearns a class
layer by layer. At each layer $\ell$, SCULPT removes a low-dimensional
subspace of the features with a projection
$Q_\ell = I - U_\ell U_\ell^\top$, where $U_\ell^\top U_\ell = I_{k_\ell}$. Layers
are edited sequentially, so each projection is learned on top of those
already applied as described in \cref{alg:sculpt}. \\

\noindent\textbf{Objective.}
Let $\tilde f_{<\ell}$ denote the model with the projections $Q_{\ell^\prime}$ applied to all layers $\ell^\prime$ before $\ell$ and $\tilde f_{<0}=f$.
% of all
% earlier layers applied ($\tilde f_{<0}=f$), and $\tilde f_{\le\ell}$ the
% same model with $Q_\ell = I-U_\ell U_\ell^\top$ also applied at layer $\ell$. 
We learn $Q_\ell = I - U_\ell^\star U_\ell^\star{^\top}$, the projection for layer $\ell$, by solving
% \begin{align}
% U^\star_\ell = \arg\min_{U_\ell^\top U_\ell = I_{k_\ell}}\;
% &\mathbb E_{\mathcal F}\, \left[ \psi \left( m_c\big(\tilde f_{\le\ell}(x)\big) + \delta \right) \right] \nonumber\\[-4pt]
% &+\;\lambda\,\mathbb E_{\mathcal R}\, \left[ \big\|\tilde f_{\le\ell}(x)- f(x)\big\|^2 \right],
% \label{eq:objective}
% \end{align}
\begin{align}
U^\star_\ell &= \arg\min_{U_\ell^\top U_\ell = I_{k_\ell}}\;
\mathcal{J}_\ell(\tilde f_{\leq \ell}(x), U_\ell) \label{eq:obj_main} \\ 
\!\!\!\!\mathcal{J}_\ell(\tilde f\!, U_\ell)&=\mathbb E_{\mathcal F}\!\left[ \psi\! \left( m_c(\tilde f) + \delta \right) \right]\! 
%\nonumber\\[-4pt]
% &+\;
+\lambda\,\mathbb E_{\mathcal R}\!\left[ \big\|\tilde f- f\big\|^2 \right]\!,
\label{eq:objective}
\end{align}
where $\psi(a)=\log(1+\exp(a))$ is the softplus function, $\delta>0$, $\lambda\in[0,1]$ in which $\lambda=0$ means retain set is not used, 
and $m_c$ is the normalised margin of the forget class $c$,
\begin{equation}
\!\!\!\!m_c(z)\!= z_c \!-\! \log\!\left( \tfrac{1}{C-1}\!\textstyle\sum_{j\neq c} e^{z_j}\right)\!
= \log\frac{p_c}{\tfrac{1}{C-1}\sum_{j\neq c} p_j}.
\label{eq:margin}
\end{equation}
Unlike cross-entropy, it does not reward moving mass to any particular
class: it is negative exactly when $c$ is less likely than an average
class, and it penalizes all competitors equally. Both terms are defined
on the outputs, so the selected subspace reflects how the downstream network actually changes, not only how the features vary. \\
% so the selected subspace reflects what the downstream
% network actually reads from the features, not only how the features vary. \\

\noindent\textbf{Optimization.}
Our objective~\eqref{eq:objective} is non-convex, so we start from a closed-form
initialization and refine it by gradient descent. Let $\tilde h_\ell(x)$
be the layer-$\ell$ features of $\tilde f_{<\ell}(x)$, and
$C_{\mathcal F}^\ell=\mathbb E_{x\sim\mathcal F}[\tilde h_\ell(x)\tilde h_\ell(x)^\top]$ and
$C_{\mathcal R}^\ell=\mathbb E_{x\sim\mathcal R}[\tilde h_\ell(x)\tilde h_\ell(x)^\top]$
be their layer covariance matrices. We initialize $U_\ell$ with the topmost
generalized eigenvector of $(C_{\mathcal F}^\ell,\,C_{\mathcal R}^\ell+\rho I)$,
\ie, the topmost direction along which forget features carry the most energy
relative to retain features. While this is the covariance-based solution, our
objective \eqref{eq:objective} then corrects it using the outputs. Since the loss depends on
$U_\ell$ only through the subspace it spans, we optimize on the Grassmann manifold: at each step we project the Euclidean gradient, computed by backpropagation, onto the tangent space,
$\xi=(I-U_\ell U_\ell^\top)\nabla_{U}\mathcal J_\ell$, and update
$U_\ell\leftarrow\operatorname{qf}(U_\ell-\eta\,\xi)$, where
$\operatorname{qf}$ returns the orthonormal factor of the QR decomposition and $\eta$ is chosen by backtracking line search.
Detailed discussion is given in \Cref{app:sculpt}.
%\\

\noindent\textbf{Rank selection.}
We choose $k_\ell$ by growing the subspace one direction at a time: the
new direction is initialized as the top generalized eigenvector in the
orthogonal complement of $U_\ell$, and all directions are re-optimized
jointly. We keep the rank with the lowest loss, including $k_\ell=0$
(the layer is left unedited), and stop when the loss stops decreasing
or $k_\ell$ reaches $k_{\max}$.

\begin{theorem}[Informal]
Under the simplex assumptions of \Cref{thm:nc_recoverability_main} and $C\ge 3$, with uniform weighting of the retained classes, any deterministic terminal edit that preserves perfect retained accuracy leaves forgotten class detection possible with balanced accuracy at least $1-\frac{1}{2(C-1)}$.
% the optimal rank-one SCULPT edit at the final layer projects out the forgotten prototype direction within the simplex span.
% Consequently, the edit suppresses the forgotten class, yet a fresh affine classifier can still recover every class perfectly from the projected features. 

For every $C\geq 3$, there exists a frozen network with the same terminal simplex and classifier for which two successive rank-one SCULPT edits at earlier layers each minimize and strictly decrease the objective at their respective layer.
Together, the edits preserve every retained logit and make the forgotten and retained final layer feature distributions identical, reducing the forget-retain detection accuracy from final layer features to $1/2$.

% For every $C\ge 3$, there exists a frozen network with the same terminal simplex and classifier for which two successive rank-one SCULPT edits at earlier layers, make the final feature distributions of the forgotten and retained populations identical.
% For any $\lambda>0$, each edit strictly improves the objective, and the frozen classifier still correctly classifies every retained example.
\label{thm:sculpt_informal}
\end{theorem}

\noindent\Cref{thm:sculpt_informal} shows that applying SCULPT only to the last layer %yields the same projection as \citep{le2026pour}, 
suppresses the forget class predictions while still allowing perfect recovery by a new affine classifier, similar to \citep{le2026pour}. 
Meanwhile, the construction shows that applying SCULPT at early layers can erase forget class information from the final features while preserving correct classification of retained classes (proof in \Cref{app:theory}).
% Under neural collapse, applying SCULPT only at the final layer yields the same projection as POUR~\cite{le2026pour}, suppressing predictions of the forgotten class while still allowing perfect recovery by a fresh affine classifier.
% The construction shows that applying SCULPT at earlier layers can erase forgotten class membership information from the final features while preserving correct classification of retained examples.
\section{Experiments}
\label{sec:experiments}

\newcommand{\underlineR}[1]{#1}
\providecommand{\sd}[1]{{\tiny\,$\pm$\,#1}}
\definecolor{BetterGreen}{HTML}{1B7F3A}
\definecolor{WorseRed}{HTML}{C0392B}
\providecommand{\good}[1]{\textcolor{BetterGreen}{\textbf{#1}}}
\providecommand{\better}[1]{\textcolor{BetterGreen}{\textbf{#1}}}
\providecommand{\worse}[1]{\textcolor{WorseRed}{\textbf{#1}}}
\providecolor{Gray}{gray}{0.55}
\providecommand{\gray}[1]{\textcolor{Gray}{#1}}
\providecommand{\grp}[1]{\textit{#1}}
\definecolor{OursPink}{HTML}{E4DEF7}     % our rows: pastel lavender
\definecolor{BaseBlue}{HTML}{E6EEFA}
\providecolor{GoodGreen}{HTML}{FFF8DC}   % rows that unlearn at the output (pastel yellow)
\providecolor{WeightGray}{HTML}{F2F2F2}   % rows that do not unlearn at the output (not green)     % a reference baseline row, if you want one
\providecommand{\panel}[1]{\par\vspace{7pt}\noindent{\footnotesize #1}\par\vspace{2pt}}
\begin{table*}[t]
\centering
\caption{\textbf{Single-class forgetting at the output and in the
representations.} Edited: updated weights or projected layers (ResNet:
\texttt{layer}$s.b$; ViT: Transformer block); $\mathcal D_r$: uses retain
data. 
\colorbox{WeightGray}{Grey} and \colorbox{GoodGreen}{Yellow}: models that do not unlearn and do unlearn at the output among the baselines (HM within $0.5$ of the ideal $200r/(100+r)$, where $r$ is original retain accuracy). 
% Only \colorbox{GoodGreen}{Yellow} are compared at the representation level.
% \colorbox{GoodGreen}{Yellow}: models that unlearn at the output among the baselines (HM within $0.5$ of the ideal); only these are compared at the representation
% level. \colorbox{WeightGray}{Grey}: models that do not unlearn. 
\colorbox{OursPink}{Lavender}: ours.
Among yellow and lavender rows, \good{green}: best in removing forget class features from the last layer and \textbf{bold}: best.
% \underline{underline}: second best.
% rMIA: 50 = chance. 
Mean $\pm$ std over forget classes.}
\vspace{-0.2cm}
\providecommand{\Dyes}{\ensuremath{\checkmark}}
\providecommand{\Dno}{\ensuremath{\times}}
\providecommand{\Dq}{\textbf{?}}   % <- replace by \Dyes or \Dno (does this Ours variant use D_r?)
\label{tab:single-class}
% \scriptsize
\footnotesize
\setlength{\tabcolsep}{3pt}
\renewcommand{\arraystretch}{1.0}
\panel{\textbf{(a)}\enspace CIFAR-10 $\cdot$ ResNet-18}
\resizebox{\textwidth}{!}{\begin{tabular}{@{}lp{2.05cm}c cccccc cc cc cc cc@{}}
\toprule[0.8pt]
& & & \multicolumn{6}{c}{\grp{Classification level}} & \multicolumn{8}{c}{\grp{Representation level}}\\
\cmidrule(lr){4-9}\cmidrule(l){10-17}
& & & \multicolumn{3}{c}{Train} & \multicolumn{3}{c}{Validation} & \multicolumn{2}{c}{rMIA $\downarrow$} & \multicolumn{2}{c}{LP $\downarrow$} & \multicolumn{2}{c}{CKA$_{\mathcal F}\!\downarrow$} & \multicolumn{2}{c}{CKA$_{\mathcal R}\!\uparrow$}\\
\cmidrule(lr){4-6}\cmidrule(lr){7-9}\cmidrule(lr){10-11}\cmidrule(lr){12-13}\cmidrule(lr){14-15}\cmidrule(lr){16-17}
Method & Edited & $\mathcal{D}_r$ & $\accf\!\downarrow$ & $\accr\!\uparrow$ & HM$\uparrow$ & $\accf\!\downarrow$ & $\accr\!\uparrow$ & HM$\uparrow$ & 3.1 & 4.1 & 3.1 & 4.1 & 3.1 & 4.1& 3.1 & 4.1 \\
\midrule[0.25pt]
\textit{Original} & -- & -- & 99.6\sd{0.4} & 99.5\sd{0.1} & 0.8\sd{0.7} & 94.0\sd{3.4} & 94.0\sd{0.4} & 11.3\sd{5.8} & 50.5 & 51.2 & 90.9 & 93.9 & 100.0 & 100.0& 100.0 & 100.0  \\
\midrule[0.25pt]
\rowcolor{WeightGray}GA & all weights & \Dyes & \gray{2.8\sd{1.5}} & \gray{98.1\sd{0.4}} & \gray{97.6\sd{0.9}} & \gray{2.5\sd{1.9}} & \gray{92.9\sd{0.8}} & \gray{95.2\sd{1.1}} & \gray{50.3} & \gray{51.0} & \gray{89.7} & \gray{90.4} & \gray{91.5} & \gray{60.3}& \gray{96.6} & \gray{96.3}  \\
\rowcolor{WeightGray}GA & all weights & \Dno & \gray{0.0\sd{0.0}} & \gray{76.1\sd{9.4}} & \gray{86.4\sd{6.2}} & \gray{0.0\sd{0.0}} & \gray{72.8\sd{8.4}} & \gray{84.3\sd{5.8}} & \gray{49.9} & \gray{50.8} & \gray{84.5} & \gray{79.1} & \gray{51.9} & \gray{21.2}& \gray{74.7} & \gray{73.3}  \\
\rowcolor{WeightGray}RL & all weights & \Dyes & \gray{0.9\sd{1.1}} & \gray{98.7\sd{0.2}} & \gray{98.9\sd{0.6}} & \gray{0.7\sd{0.8}} & \gray{93.6\sd{0.7}} & \gray{96.4\sd{0.7}} & \gray{49.4} & \gray{52.6} & \gray{90.1} & \gray{92.6} & \gray{88.8} & \gray{60.0}& \gray{93.5} & \gray{93.3}  \\
\rowcolor{WeightGray}RL & all weights & \Dno & \gray{0.4\sd{0.4}} & \gray{93.3\sd{2.2}} & \gray{96.3\sd{1.2}} & \gray{0.3\sd{0.3}} & \gray{87.6\sd{2.0}} & \gray{93.2\sd{1.2}} & \gray{50.8} & \gray{51.3} & \gray{90.2} & \gray{92.2} & \gray{80.8} & \gray{57.1}& \gray{88.0} & \gray{74.2}  \\
\rowcolor{WeightGray}UNSC & all weights & \Dyes & \gray{2.1\sd{1.6}} & \gray{99.5\sd{0.1}} & \gray{98.7\sd{0.8}} & \gray{1.4\sd{1.3}} & \gray{94.5\sd{0.6}} & \gray{96.5\sd{0.4}} & \gray{50.8} & \gray{51.5} & \gray{90.8} & \gray{93.8} & \gray{100.0} & \gray{94.9}& \gray{100.0} & \gray{100.0}  \\
\rowcolor{WeightGray}ESC & 4.1 & \Dno & \gray{2.1\sd{0.5}} & \gray{96.9\sd{1.9}} & \gray{97.4\sd{1.0}} & \gray{2.1\sd{0.5}} & \gray{91.7\sd{1.4}} & \gray{94.7\sd{0.7}} & \gray{50.5} & \gray{51.4} & \gray{90.9} & \gray{94.1} & \gray{100.0} & \gray{66.9}& \gray{100.0} & \gray{97.5}  \\
\rowcolor{GoodGreen}DELETE & all weights & \Dno & 0.0\sd{0.0} & 99.3\sd{0.2} & 99.6\sd{0.1} & 0.0\sd{0.0} & 94.3\sd{0.6} & 97.1\sd{0.3} & \underlineR{50.3} & 51.4 & \underlineR{90.9} & \underlineR{93.7} & \underlineR{98.4} & 77.0 & 98.9 & 96.6 \\
\rowcolor{GoodGreen}POUR & 4.1 & \Dno & 0.0\sd{0.0} & 99.5\sd{0.1} & 99.8\sd{0.1} & 0.0\sd{0.0} & 94.4\sd{0.6} & 97.1\sd{0.3} & 50.5 & \underlineR{51.2} & \underlineR{90.9} & 93.9 & 100.0 & 88.0 & \textbf{100.0} & \underlineR{99.7} \\
\midrule[0.25pt]
\rowcolor{OursPink}SCULPT & 4.1 & \Dyes & 0.0\sd{0.0} & 99.5\sd{0.1} & 99.8\sd{0.1} & 0.0\sd{0.0} & 94.5\sd{0.6} & 97.2\sd{0.3} & 50.5 & \underlineR{51.2} & \underlineR{90.9} & 93.9 & 100.0 & \underlineR{74.1} & \textbf{100.0} & \textbf{99.9} \\
\rowcolor{OursPink}SCULPT & 1.0--4.1 & \Dyes & 0.0\sd{0.1} & 99.3\sd{0.2} & 99.6\sd{0.1} & 0.0\sd{0.1} & 94.2\sd{0.6} & 97.0\sd{0.3} & \textbf{49.6} & \good{50.1} & \textbf{85.5} & \good{85.7} & \textbf{90.3} & \good{50.5} & \underlineR{99.1} & 99.2 \\
\bottomrule[0.8pt]
\end{tabular}}

\panel{\textbf{(b)}\enspace ImageNet-1K $\cdot$ ResNet-50}
{\footnotesize
\resizebox{\textwidth}{!}{\begin{tabular}{@{}lp{1.45cm}c cccccc ccccccccccc@{}}
\toprule[0.8pt]
& & & \multicolumn{6}{c}{\grp{Classification level}} & \multicolumn{11}{c}{\grp{Representation level}}\\
\cmidrule(lr){4-9}\cmidrule(l){10-20}
& & & \multicolumn{3}{c}{Train} & \multicolumn{3}{c}{Validation} & \multicolumn{2}{c}{rMIA $\downarrow$} & \multicolumn{3}{c}{LP $\downarrow$} & \multicolumn{3}{c}{CKA$_{\mathcal F}\!\downarrow$} & \multicolumn{3}{c}{CKA$_{\mathcal R}\!\uparrow$}\\
\cmidrule(lr){4-6}\cmidrule(lr){7-9}\cmidrule(lr){10-11}\cmidrule(lr){12-14}\cmidrule(lr){15-17}\cmidrule(lr){18-20}
Method & Edited & $\mathcal{D}_r$ & $\accf\!\downarrow$ & $\accr\!\uparrow$ & HM$\uparrow$ & $\accf\!\downarrow$ & $\accr\!\uparrow$ & HM$\uparrow$ & 4.0 & 4.2 & 3.5 & 4.0 & 4.2 & 3.5 & 4.0 & 4.2& 3.5 & 4.0 & 4.2 \\
\midrule[0.25pt]
\textit{Original} & -- & -- & 95.8\sd{2.4} & 91.5\sd{0.0} & 8.0\sd{4.4} & 92.4\sd{3.2} & 80.3\sd{0.0} & 13.9\sd{5.3} & 57.7 & 53.1 & 75.2 & 78.4 & 87.2 & 100 & 100 & 100& 100 & 100 & 100  \\
\midrule[0.25pt]
\rowcolor{WeightGray}GA & all weights & \Dyes & \gray{0.0\sd{0.0}} & \gray{44.9\sd{36.7}} & \gray{62.0\sd{41.9}} & \gray{0.0\sd{0.0}} & \gray{27.6\sd{22.6}} & \gray{43.3\sd{30.8}} & \gray{55.4} & \gray{53.1} & \gray{48.8} & \gray{47.6} & \gray{50.0} & \gray{72.6} & \gray{67.0} & \gray{33.6}& \gray{65.7} & \gray{65.5} & \gray{32.9}  \\
\rowcolor{WeightGray}GA & all weights & \Dno & \gray{1.1\sd{2.1}} & \gray{88.6\sd{2.7}} & \gray{93.5\sd{1.3}} & \gray{0.0\sd{0.0}} & \gray{77.6\sd{2.5}} & \gray{87.4\sd{1.6}} & \gray{53.1} & \gray{58.3} & \gray{72.8} & \gray{77.2} & \gray{79.6} & \gray{98.5} & \gray{97.2} & \gray{46.6}& \gray{97.9} & \gray{97.8} & \gray{74.2}  \\
\rowcolor{WeightGray}RL & all weights & \Dyes & \gray{4.1\sd{1.9}} & \gray{93.5\sd{0.3}} & \gray{94.7\sd{0.8}} & \gray{2.4\sd{1.5}} & \gray{76.2\sd{0.4}} & \gray{85.6\sd{0.4}} & \gray{53.1} & \gray{50.9} & \gray{70.0} & \gray{81.2} & \gray{87.2} & \gray{98.1} & \gray{97.0} & \gray{74.9}& \gray{96.6} & \gray{96.8} & \gray{78.3}  \\
\rowcolor{WeightGray}RL & all weights & \Dno & \gray{0.8\sd{0.5}} & \gray{85.2\sd{1.3}} & \gray{91.7\sd{0.7}} & \gray{0.0\sd{0.0}} & \gray{75.1\sd{1.0}} & \gray{85.8\sd{0.6}} & \gray{56.6} & \gray{57.7} & \gray{70.8} & \gray{74.4} & \gray{82.8} & \gray{93.8} & \gray{93.1} & \gray{56.3}& \gray{91.9} & \gray{94.0} & \gray{85.2}  \\
\rowcolor{WeightGray}DELETE & all weights & \Dno & \gray{1.6\sd{0.8}} & \gray{91.5\sd{0.1}} & \gray{94.8\sd{0.4}} & \gray{1.2\sd{1.0}} & \gray{80.2\sd{0.0}} & \gray{88.6\sd{0.4}} & \gray{58.3} & \gray{50.9} & \gray{74.8} & \gray{78.8} & \gray{84.8} & \gray{100} & \gray{99.7} & \gray{96.7}& \gray{99.9} & \gray{99.9} & \gray{99.6}  \\
\rowcolor{GoodGreen}UNSC & all weights & \Dyes & 0.1\sd{0.2} & 91.5\sd{0.1} & 95.5\sd{0.1} & 0.0\sd{0.0} & 80.3\sd{0.0} & 89.1\sd{0.0} & \underlineR{55.4} & 59.4 & \underlineR{74.4} & \underlineR{77.2} & \underlineR{84.0} & \underlineR{100} & \underlineR{99.9} & 91.9 & \textbf{100} & \textbf{100} & \textbf{100} \\
\rowcolor{GoodGreen}ESC & 4.2 & \Dno & 0.6\sd{0.5} & 91.1\sd{0.2} & 95.1\sd{0.2} & 0.4\sd{0.8} & 80.2\sd{0.1} & 88.9\sd{0.3} & 57.7 & 50.9 & 75.2 & 78.4 & 85.2 & \underlineR{100} & 100 & \underlineR{80.8} & \textbf{100} & \textbf{100} & 96.8 \\
\rowcolor{GoodGreen}POUR & 4.2 & \Dno & 0.0\sd{0.0} & 91.5\sd{0.0} & 95.6\sd{0.0} & 0.0\sd{0.0} & 80.3\sd{0.0} & 89.1\sd{0.0} & 57.7 & 53.1 & 75.2 & 78.4 & 87.2 & \underlineR{100} & 100 & 99.9 & \textbf{100} & \textbf{100} & \textbf{100} \\
\midrule[0.25pt]
\rowcolor{OursPink}SCULPT & 4.2 & \Dyes & 0.0\sd{0.0} & 91.5\sd{0.0} & 95.6\sd{0.0} & 0.0\sd{0.0} & 80.3\sd{0.0} & 89.1\sd{0.0} & 57.7 & \underlineR{50.3} & 75.2 & 78.4 & 88.4 & \underlineR{100} & 100 & 99.7 & \textbf{100} & \textbf{100} & \textbf{100} \\
\rowcolor{OursPink}SCULPT & 3.0--4.2 & \Dyes & 0.0\sd{0.0} & 91.1\sd{0.3} & 95.3\sd{0.2} & 0.0\sd{0.0} & 79.7\sd{0.1} & 88.7\sd{0.1} & \textbf{45.7} & \good{48.6} & \textbf{66.8} & \textbf{70.8} & \good{71.6} & \textbf{94.8} & \textbf{89.1} & \good{60.7} & \underlineR{99.5} & \underlineR{99.5} & \underlineR{98.6} \\
\bottomrule[0.8pt]
\end{tabular}}}
\panel{\textbf{(c)}\enspace ImageNet-1K $\cdot$ ViT-B/16}
{\footnotesize
\resizebox{\textwidth}{!}{\begin{tabular}{@{}lp{2.0cm}c cccccc cccccccccccc@{}}
\toprule[0.8pt]
& & & \multicolumn{6}{c}{\grp{Classification level}} & \multicolumn{12}{c}{\grp{Representation level}}\\
\cmidrule(lr){4-9}\cmidrule(l){10-21}
& & & \multicolumn{3}{c}{Train} & \multicolumn{3}{c}{Validation} & \multicolumn{3}{c}{rMIA $\downarrow$} & \multicolumn{3}{c}{LP $\downarrow$} & \multicolumn{3}{c}{CKA$_{\mathcal F}\!\downarrow$} & \multicolumn{3}{c}{CKA$_{\mathcal R}\!\uparrow$}\\
\cmidrule(lr){4-6}\cmidrule(lr){7-9}\cmidrule(lr){10-12}\cmidrule(lr){13-15}\cmidrule(lr){16-18}\cmidrule(lr){19-21}
Method & Edited & $\mathcal{D}_r$ & $\accf\!\downarrow$ & $\accr\!\uparrow$ & HM$\uparrow$ & $\accf\!\downarrow$ & $\accr\!\uparrow$ & HM$\uparrow$ & 6 & 9 & 11 & 6 & 9 & 11 & 6 & 9 & 11& 6 & 9 & 11 \\
\midrule[0.25pt]
\textit{Original} & -- & -- & 97.2\sd{1.8} & 95.3\sd{0.0} & 5.4\sd{3.4} & 88.4\sd{6.4} & 81.1\sd{0.0} & 20.3\sd{9.6} & 54.9 & 61.1 & 64.0 & 63.2 & 84.4 & 89.2 & 100 & 100 & 100& 100 & 100 & 100  \\
\midrule[0.25pt]
\rowcolor{WeightGray}GA & all weights & \Dyes & \gray{0.0\sd{0.0}} & \gray{67.2\sd{1.4}} & \gray{80.4\sd{1.0}} & \gray{0.0\sd{0.0}} & \gray{31.1\sd{1.8}} & \gray{47.5\sd{2.1}} & \gray{56.0} & \gray{52.6} & \gray{53.1} & \gray{44.0} & \gray{57.6} & \gray{57.2} & \gray{82.0} & \gray{73.3} & \gray{47.9}& \gray{69.3} & \gray{53.2} & \gray{17.8}  \\
\rowcolor{WeightGray}GA & all weights & \Dno & \gray{0.0\sd{0.0}} & \gray{61.0\sd{24.5}} & \gray{75.8\sd{19.1}} & \gray{0.0\sd{0.0}} & \gray{50.8\sd{21.2}} & \gray{67.4\sd{18.8}} & \gray{51.4} & \gray{59.4} & \gray{49.7} & \gray{57.6} & \gray{74.4} & \gray{75.2} & \gray{85.7} & \gray{85.0} & \gray{61.1}& \gray{75.0} & \gray{64.4} & \gray{44.6}  \\
\rowcolor{WeightGray}RL & all weights & \Dyes & \gray{0.0\sd{0.0}} & \gray{91.8\sd{1.2}} & \gray{95.7\sd{0.7}} & \gray{0.0\sd{0.0}} & \gray{70.1\sd{1.5}} & \gray{82.4\sd{1.1}} & \gray{61.1} & \gray{57.7} & \gray{57.7} & \gray{51.6} & \gray{70.0} & \gray{78.8} & \gray{86.1} & \gray{84.9} & \gray{50.3}& \gray{73.7} & \gray{73.3} & \gray{63.9}  \\
\rowcolor{WeightGray}RL & all weights & \Dno & \gray{0.8\sd{0.7}} & \gray{82.5\sd{11.6}} & \gray{90.1\sd{7.5}} & \gray{0.0\sd{0.0}} & \gray{69.6\sd{9.1}} & \gray{82.1\sd{6.7}} & \gray{53.7} & \gray{52.6} & \gray{56.6} & \gray{57.2} & \gray{73.2} & \gray{80.8} & \gray{80.7} & \gray{88.6} & \gray{55.4}& \gray{66.7} & \gray{70.9} & \gray{61.1}  \\
\rowcolor{GoodGreen}DELETE & all weights & \Dno & 0.0\sd{0.0} & 94.6\sd{0.1} & 97.2\sd{0.1} & 0.0\sd{0.0} & 80.9\sd{0.0} & 89.4\sd{0.0} & \underlineR{53.1} & \underlineR{58.9} & \underlineR{60.6} & 64.0 & \underlineR{83.6} & 87.2 & \underlineR{99.8} & 99.7 & 97.0 & 99.6 & \underlineR{99.3} & 98.2 \\
\rowcolor{GoodGreen}UNSC & all weights & \Dyes & 0.4\sd{0.6} & 95.3\sd{0.0} & 97.4\sd{0.3} & 0.0\sd{0.0} & 81.0\sd{0.0} & 89.5\sd{0.0} & 53.7 & 60.0 & \underlineR{60.6} & \underlineR{63.2} & 84.0 & 86.8 & 100 & \underlineR{99.5} & \underlineR{81.7} & \textbf{100} & \textbf{100} & \textbf{100} \\
\rowcolor{GoodGreen}ESC & pre-head & \Dno & 0.0\sd{0.0} & 95.1\sd{0.1} & 97.5\sd{0.0} & 0.0\sd{0.0} & 81.0\sd{0.0} & 89.5\sd{0.0} & 54.9 & 61.1 & 64.0 & \underlineR{63.2} & 84.4 & 89.2 & 100 & 100 & 100 & \textbf{100} & \textbf{100} & \textbf{100} \\
\rowcolor{GoodGreen}POUR & pre-head & \Dno & 0.0\sd{0.0} & 95.3\sd{0.0} & 97.6\sd{0.0} & 0.0\sd{0.0} & 81.1\sd{0.0} & 89.5\sd{0.0} & 54.9 & 61.1 & 64.0 & \underlineR{63.2} & 84.4 & 89.2 & 100 & 100 & 100 & \textbf{100} & \textbf{100} & \textbf{100} \\
\midrule[0.25pt]
\rowcolor{OursPink}SCULPT & 11 & \Dyes & 0.0\sd{0.0} & 95.3\sd{0.0} & 97.6\sd{0.0} & 0.0\sd{0.0} & 81.1\sd{0.0} & 89.5\sd{0.0} & 54.9 & 61.1 & 61.1 & \underlineR{63.2} & 84.4 & \underlineR{83.6} & 100 & 100 & 98.0 & \textbf{100} & \textbf{100} & \textbf{100} \\
% \rowcolor{OursPink}Ours & 4--11 & \Dyes & 0.1\sd{0.1} & 94.9\sd{0.1} & 97.4\sd{0.1} & 0.0\sd{0.0} & 80.7\sd{0.1} & 89.3\sd{0.1} & \textbf{49.7} & \textbf{55.4} & \textbf{53.1} & \textbf{61.2} & \textbf{78.0} & \textbf{78.4} & 99.7 & 99.0 & 99.1 & \textbf{99.5} & \textbf{91.0} & \textbf{51.3}\\
\rowcolor{OursPink}SCULPT & \mbox{4--11, pre-head} & \Dyes & 0.0\sd{0.0} & 94.9\sd{0.1} & 97.4\sd{0.0} & 0.0\sd{0.0} & 80.7\sd{0.1} & 89.3\sd{0.1} & \textbf{49.7} & \textbf{55.4} & \good{53.1} & \textbf{61.2} & \textbf{78.0} & \good{78.4} & \textbf{99.5} & \textbf{91.0} & \good{51.3} & \underlineR{99.7} & 99.0 & \underlineR{99.1} \\
\bottomrule[0.8pt]
\end{tabular}}}
\end{table*}

\providecolor{Gray}{gray}{0.55}
\providecommand{\gray}[1]{\textcolor{Gray}{#1}}
\providecommand{\grp}[1]{\textit{#1}}
\definecolor{BetterGreen}{HTML}{1B7F3A}
\providecommand{\good}[1]{\textcolor{BetterGreen}{\textbf{#1}}}
\definecolor{OursPink}{HTML}{E4DEF7}     % our rows: pastel lavender
\providecolor{GoodGreen}{HTML}{FFF8DC}   % rows that unlearn at the output (pastel yellow)
\providecolor{WeightGray}{HTML}{F2F2F2}  % rows that do not
\providecommand{\sd}[1]{{\tiny\,$\pm$\,#1}}
\begin{table*}[t]
\centering
\caption{\textbf{Multi-class unlearning on ImageNet-1K (10 classes).}
\emph{Semantic}: ten related dog breeds; \emph{Random}: ten randomly drawn
 classes; each set is forgotten jointly. 
% $\accf$/$\accr$: forget/retain accuracy (\%) on training images not used for unlearning (Train; 20 per forget class, one per retain class) and on the validation set (Val); HM: harmonic mean of $100-\accf$ and $\accr$. $\pm$: std over the 10 forget classes for $\accf$ and HM; for Val $\accr$, std over retain classes of the per-class change from the original model. 
\colorbox{WeightGray}{Grey} and \colorbox{GoodGreen}{Yellow}: models that do not unlearn and do unlearn at the output among the baselines (HM within $0.5$ of the ideal $200r/(100+r)$, where $r$ is original retain accuracy). 
\colorbox{OursPink}{Lavender}: ours. \emph{last layer} and \emph{pre-head}: the edit is applied only before the classifier. % with $k{=}10$.
Among yellow and lavender rows, \textbf{bold}: best and
\underline{underline}: second best.
% rMIA: 50 = chance. 
Mean $\pm$ std over forget classes.
% \setlength{\fboxsep}{1pt}\colorbox{GoodGreen}{Yellow rows}: models that unlearn at the output, \ie,
% whose HM on both Train and Val is within 0.5 of the ideal
% $2r/(1+r)$ ($r$: original retain accuracy). \setlength{\fboxsep}{1pt}\colorbox{WeightGray}{Grey rows}:
% models that do not. \setlength{\fboxsep}{1pt}\colorbox{OursPink}{Lavender}: ours. Among yellow and lavender rows, \textbf{bold}: best, \underline{underline}: second best. 
$^\dagger$Collapsed on the semantic
set. $^\ddagger$Collapsed on the random set at the selected learning rate.
}
\vspace{-0.1cm}
\label{tab:multiclass_results}
\footnotesize
\setlength{\tabcolsep}{4pt}
\renewcommand{\arraystretch}{1.0}
\resizebox{\textwidth}{!}{\begin{tabular}{@{}l cccccc p{8pt} cccccc@{}}
\toprule[0.8pt]
& \multicolumn{6}{c}{\grp{Semantic (10 dog breeds)}} & & \multicolumn{6}{c}{\grp{Random (10 classes)}}\\
\cmidrule(lr){2-7}\cmidrule(l){9-14}
& \multicolumn{3}{c}{Train} & \multicolumn{3}{c}{Val} & & \multicolumn{3}{c}{Train} & \multicolumn{3}{c}{Val}\\
\cmidrule(lr){2-4}\cmidrule(lr){5-7}\cmidrule(lr){9-11}\cmidrule(l){12-14}
Method & $\accf\!\downarrow$ & $\accr\!\uparrow$ & HM$\uparrow$ & $\accf\!\downarrow$ & $\accr\!\uparrow$ & HM$\uparrow$
       & & $\accf\!\downarrow$ & $\accr\!\uparrow$ & HM$\uparrow$ & $\accf\!\downarrow$ & $\accr\!\uparrow$ & HM$\uparrow$\\
\midrule[0.25pt]
\multicolumn{14}{@{}l}{\textit{ResNet-50}}\\
\textit{Original}              & 86.5\sd{7.8} & 91.1 & 22.8\sd{11.3} & 84.2\sd{9.3} & 80.3\sd{0.0} & 25.3\sd{13.1} &  & 93.0\sd{7.5} & 91.1 & 12.1\sd{12.6} & 86.0\sd{8.6} & 80.3\sd{0.0} & 22.8\sd{12.4}\\
\rowcolor{WeightGray}GA$^\dagger$ & \gray{0.0\sd{0.0}} & \gray{0.1} & \gray{0.2\sd{0.0}} & \gray{0.0\sd{0.0}} & \gray{0.1\sd{15.7}} & \gray{0.2\sd{0.0}} &  & \gray{50.0\sd{27.9}} & \gray{88.7} & \gray{60.0\sd{22.2}} & \gray{49.4\sd{22.3}} & \gray{76.8\sd{6.6}} & \gray{58.5\sd{16.1}}\\
\rowcolor{WeightGray}RL & \gray{2.5\sd{6.3}} & \gray{66.1} & \gray{78.7\sd{2.3}} & \gray{2.0\sd{4.0}} & \gray{56.8\sd{19.3}} & \gray{71.9\sd{1.1}} &  & \gray{0.5\sd{1.6}} & \gray{37.0} & \gray{53.9\sd{0.2}} & \gray{0.4\sd{1.3}} & \gray{30.4\sd{21.7}} & \gray{46.6\sd{0.1}}\\
\rowcolor{WeightGray}DELETE & \gray{30.5\sd{24.9}} & \gray{91.1} & \gray{76.2\sd{19.0}} & \gray{27.0\sd{23.1}} & \gray{80.1\sd{3.3}} & \gray{74.2\sd{16.5}} &  & \gray{21.0\sd{24.1}} & \gray{90.5} & \gray{81.8\sd{20.3}} & \gray{17.8\sd{20.3}} & \gray{80.0\sd{2.7}} & \gray{79.7\sd{12.5}}\\
\rowcolor{WeightGray}UNSC & \gray{74.5\sd{19.8}} & \gray{90.8} & \gray{36.5\sd{21.7}} & \gray{66.4\sd{20.5}} & \gray{80.4\sd{1.7}} & \gray{44.4\sd{18.8}} &  & \gray{38.0\sd{35.2}} & \gray{91.1} & \gray{67.6\sd{30.0}} & \gray{34.2\sd{32.4}} & \gray{80.3\sd{1.1}} & \gray{67.6\sd{23.7}}\\
\rowcolor{WeightGray}ESC & \gray{1.0\sd{3.2}} & \gray{90.8} & \gray{94.7\sd{1.5}} & \gray{0.8\sd{1.7}} & \gray{80.1\sd{3.0}} & \gray{88.6\sd{0.7}} &  & \gray{0.5\sd{1.6}} & \gray{90.2} & \gray{94.6\sd{0.7}} & \gray{0.8\sd{1.4}} & \gray{80.1\sd{3.0}} & \gray{88.6\sd{0.6}}\\
\rowcolor{GoodGreen}POUR & 0.0\sd{0.0} & \textbf{91.3} & \textbf{95.5}\sd{0.0} & \textbf{0.0}\sd{0.0} & \textbf{80.5}\sd{1.8} & \textbf{89.2}\sd{0.0} &  & 0.0\sd{0.0} & \underline{91.1} & \underline{95.3}\sd{0.0} & 0.0\sd{0.0} & \underline{80.3}\sd{1.0} & \textbf{89.1}\sd{0.0}\\
\midrule[0.25pt]
\rowcolor{OursPink}SCULPT (last layer) & 0.0\sd{0.0} & \underline{91.1} & \underline{95.3}\sd{0.0} & \textbf{0.0}\sd{0.0} & \textbf{80.5}\sd{2.0} & \textbf{89.2}\sd{0.0} &  & 0.0\sd{0.0} & \textbf{91.2} & \textbf{95.4}\sd{0.0} & 0.0\sd{0.0} & \textbf{80.4}\sd{0.9} & \textbf{89.1}\sd{0.0}\\
\rowcolor{OursPink}SCULPT & 0.0\sd{0.0} & \textbf{91.3} & \textbf{95.5}\sd{0.0} & \underline{0.2}\sd{0.6} & \underline{80.4}\sd{1.9} & \underline{89.0}\sd{0.3} &  & 0.0\sd{0.0} & 90.8 & 95.2\sd{0.0} & 0.0\sd{0.0} & 80.0\sd{3.9} & \underline{88.9}\sd{0.0}\\
\midrule[0.25pt]
\multicolumn{14}{@{}l}{\textit{ViT-B/16}}\\
\textit{Original}              & 88.0\sd{8.6} & 95.2 & 20.3\sd{13.8} & 84.4\sd{7.5} & 81.0\sd{0.0} & 25.4\sd{10.8} &  & 96.5\sd{4.1} & 95.2 & 6.5\sd{7.5} & 86.6\sd{9.2} & 81.0\sd{0.0} & 21.8\sd{13.3}\\
\rowcolor{WeightGray}GA$^\dagger$ & \gray{0.5\sd{1.6}} & \gray{3.2} & \gray{6.3\sd{0.0}} & \gray{0.4\sd{0.8}} & \gray{3.0\sd{15.0}} & \gray{5.9\sd{0.0}} &  & \gray{0.0\sd{0.0}} & \gray{1.6} & \gray{3.2\sd{0.0}} & \gray{0.0\sd{0.0}} & \gray{1.4\sd{15.6}} & \gray{2.7\sd{0.0}}\\
\rowcolor{WeightGray}RL$^\ddagger$ & \gray{3.0\sd{4.2}} & \gray{58.4} & \gray{72.9\sd{1.2}} & \gray{2.8\sd{3.6}} & \gray{49.5\sd{15.0}} & \gray{65.6\sd{0.8}} &  & \gray{0.0\sd{0.0}} & \gray{1.6} & \gray{3.2\sd{0.0}} & \gray{0.0\sd{0.0}} & \gray{1.4\sd{14.7}} & \gray{2.8\sd{0.0}}\\
\rowcolor{WeightGray}DELETE & \gray{22.0\sd{22.0}} & \gray{94.0} & \gray{83.6\sd{14.6}} & \gray{14.2\sd{14.3}} & \gray{79.3\sd{4.1}} & \gray{81.9\sd{6.8}} &  & \gray{21.5\sd{21.6}} & \gray{94.7} & \gray{84.4\sd{13.5}} & \gray{22.6\sd{22.2}} & \gray{79.9\sd{3.6}} & \gray{77.1\sd{12.3}}\\
\rowcolor{WeightGray}UNSC & \gray{8.0\sd{10.1}} & \gray{95.3} & \gray{93.3\sd{5.6}} & \gray{9.2\sd{7.0}} & \gray{81.1\sd{2.3}} & \gray{85.6\sd{3.1}} &  & \gray{6.5\sd{5.8}} & \gray{94.7} & \gray{94.0\sd{3.0}} & \gray{3.4\sd{3.8}} & \gray{81.0\sd{1.7}} & \gray{88.1\sd{1.6}}\\
\rowcolor{GoodGreen}ESC & 0.0\sd{0.0} & \textbf{95.2} & \textbf{97.5}\sd{0.0} & 0.0\sd{0.0} & \underline{81.0}\sd{1.5} & \underline{89.5}\sd{0.0} &  & 0.0\sd{0.0} & \underline{94.8} & \textbf{97.4}\sd{0.0} & 0.0\sd{0.0} & \underline{81.0}\sd{1.4} & \textbf{89.5}\sd{0.0}\\
\rowcolor{GoodGreen}POUR & 0.0\sd{0.0} & \underline{95.1} & \textbf{97.5}\sd{0.0} & 0.0\sd{0.0} & \textbf{81.1}\sd{1.3} & \textbf{89.6}\sd{0.0} &  & 0.0\sd{0.0} & \textbf{94.9} & \textbf{97.4}\sd{0.0} & 0.0\sd{0.0} & \underline{81.0}\sd{0.9} & \textbf{89.5}\sd{0.0}\\
\midrule[0.25pt]
\rowcolor{OursPink}SCULPT (pre-head) & 0.0\sd{0.0} & \textbf{95.2} & \textbf{97.5}\sd{0.0} & 0.0\sd{0.0} & \textbf{81.1}\sd{1.8} & \textbf{89.6}\sd{0.0} &  & 0.0\sd{0.0} & \textbf{94.9} & \textbf{97.4}\sd{0.0} & 0.0\sd{0.0} & \textbf{81.1}\sd{0.9} & \textbf{89.5}\sd{0.0}\\
\rowcolor{OursPink}SCULPT & 0.0\sd{0.0} & 94.7 & \underline{97.3}\sd{0.0} & 0.0\sd{0.0} & \underline{81.0}\sd{2.5} & \underline{89.5}\sd{0.0} &  & 0.0\sd{0.0} & 94.4 & \underline{97.1}\sd{0.0} & 0.0\sd{0.0} & 80.3\sd{3.6} & \underline{89.1}\sd{0.0}\\
\bottomrule[0.8pt]
\end{tabular}}
\end{table*}

\begin{figure*}[t]
  \centering
  \begin{subfigure}[t]{0.495\textwidth}
    \centering
    \includegraphics[width=\linewidth]{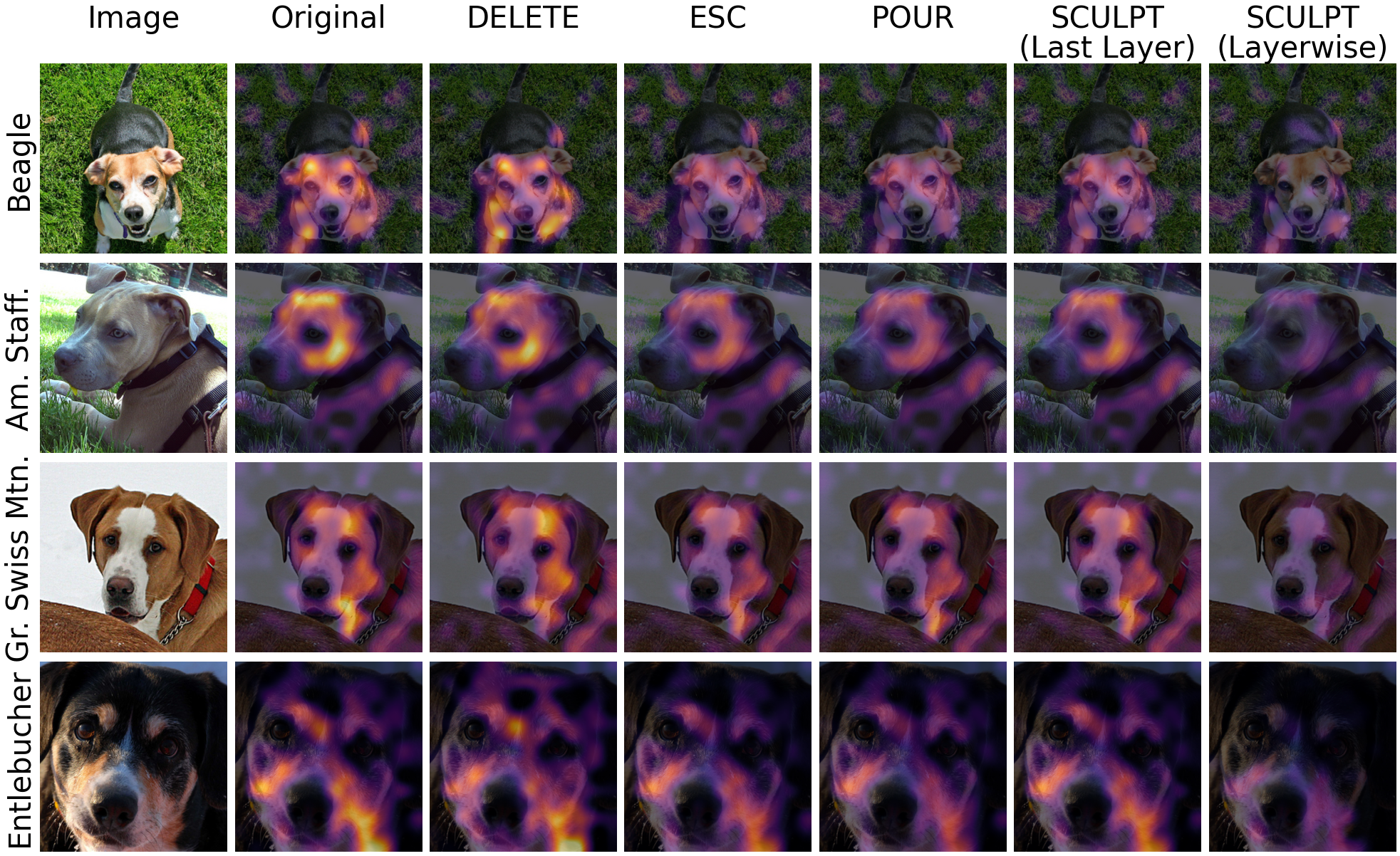}
    \caption{Semantic: 10 dog breeds}
    \label{fig:sae_evidence_dogs}
  \end{subfigure}\hfill
  \begin{subfigure}[t]{0.495\textwidth}
    \centering
    \includegraphics[width=\linewidth]{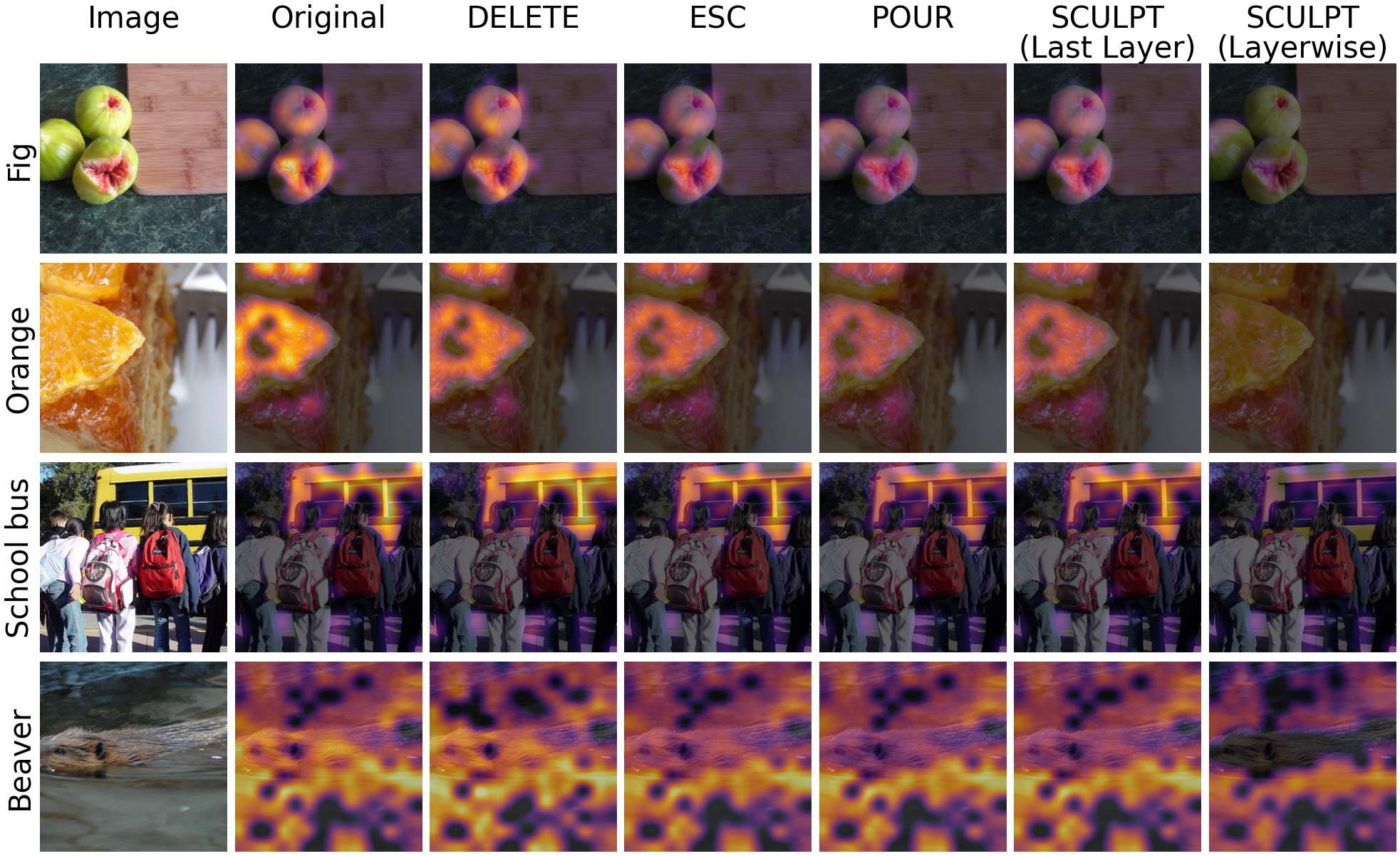}
    \caption{Random: 10 classes}
    \label{fig:sae_multi}
  \end{subfigure}
%   \caption{\textbf{SAE features specific to each forgotten class after
% multi-class unlearning (ViT-B/16).} Darker means suppressed. Penultimate-only
% edits leave them active, while layerwise SCULPT suppresses them.}
\caption{\textbf{Layerwise SCULPT suppresses class-specific SAE features while other approaches leave them active.} SAE features specific to each forgotten class after multi-class unlearning (ViT-B/16). Darker means suppressed.}
\vspace{-0.3cm}
  \label{fig:sae_evidence}
\end{figure*}

% \subsection{Setup}
% \label{sec:experimental_setup}
\noindent\textbf{Datasets.}~We evaluate on \emph{CIFAR-10}~\cite{krizhevsky2009cifar}
and \emph{ImageNet-1K}~\cite{deng2009imagenet,russakovsky2015ilsvrc}.
In \emph{single-class} forgetting, we unlearn one class at a time
(all 10 CIFAR-10 classes; 5 ImageNet-1K classes); in \emph{multi-class}
forgetting we jointly unlearn 10 ImageNet-1K classes, either
\emph{semantic} (ten dog breeds) or \emph{random} (ten randomly drawn,
semantically unrelated classes). On CIFAR-10, the retain set covers all
other 9 classes; on ImageNet-1K, we use up to 1{,}000 training
images of forget class in total and a retain set of 10 images from each of
100 randomly chosen classes, fixed across methods, so most retain classes
are unseen during unlearning. Details are in \Cref{app:data}. 

\noindent\textbf{Models and implementation.}~We use
\emph{ResNet-18}~\cite{he2016resnet} trained on CIFAR-10, and the
torchvision~\cite{torchvision2016} ImageNet-1K checkpoints of
\emph{ResNet-50}~\cite{he2016resnet,vryniotis2021recipe} and
\emph{ViT-B/16}~\cite{dosovitskiy2021vit}. A layer is the output of a residual
block (ResNet; \texttt{layer}$s.b$ is block $b$ of stage $s$) or of an
encoder block (ViT; indexed $0$--$11$). SCULPT edits all blocks from
$\ell_0$ to the last one, \eg, \texttt{layer1.0}--\texttt{layer4.1} on
ResNet-18; on ViT, it also edits the classifier input after the final
LayerNorm (\emph{pre-head}). All weights stay frozen. We use $\lambda=1$
and at most 16 directions per layer ($\lambda=0.7$ and 64 for
multi-class). Results are averaged over forget classes; all experiments run
on a single NVIDIA RTX 4090. Further details are in \Cref{app:impl}.

\noindent\textbf{Baselines.}~We compare against parameter update methods,
\emph{Gradient Ascent (GA)}~\cite{thudi2022unrolling}, \emph{Random Labeling
(RL)}~\cite{graves2021amnesiac}, \emph{DELETE}~\cite{zhou2025decoupled} and
\emph{UNSC}~\cite{chen2024machine}, and against projection-based methods,
\emph{ESC}~\cite{lee2025esc} and the projection variant of \emph{POUR}~\cite{le2026pour}. 
%For POUR, we use the projection variant of the original paper (POUR-P), which we refer to simply as POUR. 
All methods use the same forget and retain sets and
evaluation protocol, and follow their official implementations. More
details are in \Cref{app:baselines}.

\noindent\textbf{Evaluation protocol.}~We report forget and retain \emph{accuracies}
($\accf$, $\accr$) on training images not used for unlearning and on the
test/validation sets, and summarise the trade-off by their \emph{harmonic mean},
$\mathrm{HM}=\frac{2(100-\accf)\,\accr}{(100-\accf)+\accr}$.
To assess forgetting beyond the outputs, we evaluate the representation
of each layer with three metrics: a \emph{linear probe (LP)}, whose forget-class
accuracy measures how recoverable the class remains; a \emph{representation
membership-inference attack (rMIA)}, which distinguishes forget-class
training images (members) from validation images (non-members), with
$50\%$ being chance; and \emph{linear CKA}~\cite{kornblith2019similarity}
between the original and unlearned features on retain (CKA$_{\mathcal R}$, higher is
better) and forget (CKA$_{\mathcal F}$, lower is better) images. Protocols are
detailed in \Cref{app:metrics}. To visualize where class-specific evidence remains across layers, we use TopK sparse autoencoders (SAEs)~\cite{gao2025scaling} trained on the original ViT-B/16 token features. More results and protocol
details are in \Cref{app:sae}.

\subsection{Vision Results}
\noindent\textbf{Output-level forgetting.}~Unlearning at the output is
achievable, but not by every method (\Cref{tab:single-class}). GA and RL
either forget incompletely or lose retain accuracy (\eg, GA retains only
$27.6\%$ on ResNet-50), and DELETE, UNSC and ESC leave residual forget
accuracy in some settings. POUR and SCULPT reach $\accf=0$ with $\accr$
unchanged and the highest HM on all three models. Sparse-autoencoder (SAE) features specific to the forget class confirm this visually: they stay active in every block for POUR,
but are removed by SCULPT (\Cref{fig:sae_single}; details in
\Cref{app:sae}).

\noindent\textbf{Representation-level forgetting.}~We quantitatively observe that output-level success only
suppresses the class rather than removing it. Among the models that unlearn at
the output (yellow and lavender rows), POUR, ESC, DELETE, UNSC, and SCULPT restricted
to only last layer, all leave the forget class linearly recoverable at nearly
its original accuracy. Editing earlier layers is what changes this:
\emph{layerwise SCULPT is best in every rMIA, LP and CKA$_\mathcal{F}$ column}, lowering
probe accuracy by $8$--$16$ points, %(CIFAR-10: $93.9\to85.7$, close to Retrain's $81.4$), 
bringing rMIA to chance on both ResNets, and reducing
forget CKA to $50$--$61$ (as good as random alignment), while retain CKA stays $\ge98.6$, and HM drops by
at most $0.4$.

% \noindent\textbf{Multi-class forgetting.}~Removing ten classes at once
% separates the methods further (\Cref{tab:multiclass_results}). Weight
% updates either collapse (GA without retain), lose retain accuracy (RL without retain), or leave
% $3$--$66\%$ forget accuracy (DELETE, UNSC), %mostly on the semantic set,
% where the forgotten breeds share features with each other. Only
% projections forget all ten classes without harming the rest: POUR and
% SCULPT unlearn at the output on both sets and both models, and layerwise SCULPT
% stays within $0.4$ HM points of the best. % while editing every layer rather than only the last. 
% % Within the network, penultimate-only 
% The last layer only edits keep
% $89$--$95\%$ of the class-specific SAE activation on the dog breeds,
% whereas SCULPT keeps $72$--$82\%$, suppressing it on the object while
% preserving shared context such as the water around a Beaver
% (\Cref{fig:sae_multi}). More representation-level results are in
% \Cref{app:multiclass_repr}.

\noindent\textbf{Multi-class forgetting.}~Removing ten classes at once separates the methods further
(\Cref{tab:multiclass_results}). Weight updates either collapse (GA), lose retain accuracy
(RL), or leave $3$--$66\%$ forget accuracy (DELETE, UNSC), with large variation across
classes; here, GA and RL use only the forget data. Only projections forget all ten classes without harming the rest: POUR and SCULPT unlearn at the
output on both sets and both models, and layerwise SCULPT stays within $0.4$ HM points of the best.
Within the network, last-layer edits leave the class-specific SAE features active on the object, whereas
layerwise SCULPT suppresses them while preserving shared context, such as the water around a beaver in the
random set (\Cref{fig:sae_multi}). More representation-level results are in \Cref{app:multiclass_repr}.

\providecolor{Gray}{gray}{0.55}
\providecommand{\gray}[1]{\textcolor{Gray}{#1}}
\providecommand{\grp}[1]{\textit{#1}}
\providecolor{WeightGray}{HTML}{F2F2F2}  % methods that do not unlearn
\providecommand{\gc}[1]{\cellcolor{WeightGray}\gray{#1}}  % greyed cell
\providecolor{OursPink}{HTML}{E4DEF7}   % our rows: pastel lavender
\begin{table}[t]
\centering
\caption{\textbf{Vision--language models} (average over five
forget classes on validation set). LLaVA is evaluated by yes/no verification
(``Is this a photo of a \{class\}?''); FY: false-positive rate on retain set.
\colorbox{WeightGray}{Grey}: does not unlearn. \textbf{Bold}: best,
\underline{underline}: second best.}
\vspace{-0.1cm}
\label{tab:vlm}
\footnotesize
\setlength{\tabcolsep}{3.2pt}
\begin{tabular}{@{}l ccc p{2pt} cccc@{\hspace{1pt}}}
\toprule[0.8pt]
& \multicolumn{3}{c}{\grp{CLIP ViT-L/14}} & & \multicolumn{4}{c}{\grp{LLaVA-1.5-7B}}\\
\cmidrule(lr){2-4}\cmidrule(l){6-9}
Method & $\accf\!\downarrow$ & $\accr\!\uparrow$ & HM$\uparrow$
& & $\accf\!\downarrow$ & $\accr\!\uparrow$ & HM$\uparrow$ & FY$\downarrow$\\
\midrule[0.25pt]
\textit{Original} & 89.2 & 72.9 & 18.8 & & 82.8 & 86.2 & 24.7 & 1.2\\
\midrule[0.25pt]
POUR & 0.0 & \underline{69.5} & \underline{82.0} & & \gc{48.8} & \gc{84.8} & \gc{56.4} & \gc{0.8}\\
ESC  & 0.0 & 67.3 & 80.4 & & \gc{94.4} & \gc{96.6} & \gc{10.2} & \gc{97.6}\\
\midrule[0.25pt]
\rowcolor{OursPink}SCULPT & 0.0 & \textbf{72.8} & \textbf{84.3} & & \textbf{0.8} & \textbf{83.0} & \textbf{90.4} & \textbf{0.6}\\
\bottomrule[0.8pt]
\end{tabular}
\label{tab:vlm}
\vspace{-0.2cm}
\end{table}
% \subsection{Qualitative Results}
% To see what each method removes inside the network, we train TopK sparse
% autoencoders (SAEs)~\cite{gao2025scaling} on ViT-B/16 token features and
% visualise the SAE features most specific to each forget class (details in
% \cref{app:sae}). Methods that edit only the penultimate features (ESC, POUR)
% leave these features active in every block, both for single classes
% (\cref{fig:sae_single}) and for ten jointly forgotten classes
% (\cref{fig:sae_multi}). Layerwise SCULPT suppresses them on the object
% itself across depth, while leaving shared context, such as the water around
% a beaver, intact.

\subsection{Vision--Language Results}
\label{sec:vlm}
We further evaluate whether SCULPT generalizes beyond fixed-head classifiers to vision--language models that use visual representations differently. CLIP ViT-L/14~\cite{radford2021clip,ilharco2021openclip} performs zero-shot classification by comparing image and text embeddings, whereas LLaVA-1.5-7B~\cite{liu2024llava15} generates responses from visual tokens passed to a language model through a multimodal projector. 
% For LLaVA, we evaluate a seemingly simple recognition task using a binary question of the form ``Is this a photo of a \{class\}?''.
SCULPT applies feature projections to the frozen vision encoder of CLIP and LLaVA, leaving the text encoder and language model unchanged. More details and results in \Cref{app:vlm}.

\noindent\textbf{CLIP.}~While all three methods achieve zero forget accuracy, SCULPT preserves the retain accuracy close to the original with the highest HM, whereas  POUR and ESC reduce retain accuracy by $3.3\%$ and $5.6\%$, respectively (\Cref{tab:vlm}).

% SCULPT reduces forget-class accuracy to zero while preserving zero-shot accuracy on retained classes ($72.8\%$ vs.\ $72.9\%$), whereas POUR and ESC reduce retain accuracy by $3.3$ and $5.6$ points, respectively (\Cref{tab:vlm}). 
%Forget-class image--text alignment decreases to $41$--$46\%$ of its original value, including for unseen prompts, while retain alignment remains at $100\%$. Although POUR and ESC suppress forget alignment further, they incur greater retention costs; ESC also increases retain alignment to $137\%$, indicating substantial changes in retained image--text similarities.

\noindent\textbf{LLaVA.}~LLaVA generates responses from visual tokens taken from an intermediate encoder block, through a projector, rather than the encoder's final embedding, so the class information remains available for generation. Therefore, it illustrates why suppressing the classification output alone is insufficient for downstream vision--language tasks. We evaluate a seemingly simple recognition task using a binary question of the form ``Is this a photo of a \{class\}?''. 
The test requires only recognizing the queried class, yet both POUR and ESC struggle to suppress its recognition (\Cref{tab:vlm}).
Even when applied directly to those tokens, POUR still yields a \emph{yes} on $48.8\%$ of forget images, and ESC yields a \emph{yes} on nearly every image.
SCULPT edits the vision blocks that produce the tokens, reducing the \emph{yes} rate on forget images to $0.8\%$ and achieving an HM of $90.4$.
It also lowers the false positive rate from $1.2\%$ in the original model to $0.6\%$, showing removal of the forget class features.

\section{Ablation}
\label{sec: ablation}
% \subsection{Forgetting--Retention Trade-off.}
\noindent\textbf{Unlearning without retain data.}~To isolate the role of
the retain term, \Cref{tab:retain_free} shows SCULPT at the last layer with
$\lambda=0$, so it uses forget images only. It still unlearns at the output
on all three models ($\accf=0$), with retain accuracy within $0.1$ points
of the original, matching POUR, which also uses no retain data
(\Cref{tab:single-class}). We observe that retain set helps when SCULPT is applied layerwise (\Cref{app:ablations}).

\providecolor{OursPink}{HTML}{E4DEF7}
\begin{table}[t]
\centering
\caption{\textbf{SCULPT without retain data ($\lambda=0$).} Projection at the
last layer, fitted on forget images only; rMIA and LP at the same layer.
\colorbox{OursPink}{Lavender}: ours.}
\vspace{-0.1cm}
\label{tab:retain_free}
\footnotesize
\setlength{\tabcolsep}{2.5pt}
\renewcommand{\arraystretch}{0.95}
\resizebox{\columnwidth}{!}{%
\begin{tabular}{@{}l cccccc cc@{\hspace{1pt}}}
\toprule[0.8pt]
& \multicolumn{3}{c}{Train} & \multicolumn{3}{c}{Validation} & \multicolumn{2}{c}{Last layer}\\
\cmidrule(lr){2-4}\cmidrule(lr){5-7}\cmidrule(l){8-9}
Method & $\accf\!\downarrow$ & $\accr\!\uparrow$ & HM$\uparrow$
& $\accf\!\downarrow$ & $\accr\!\uparrow$ & HM$\uparrow$ & rMIA$\downarrow$ & LP$\downarrow$\\
\midrule[0.25pt]
\multicolumn{9}{@{}l}{\textit{CIFAR-10 $\cdot$ ResNet-18}}\\
\textit{Original} & 99.6 & 99.5 & 0.8 & 94.0 & 94.0 & 11.3 & 51.2 & 93.9\\
\rowcolor{OursPink}SCULPT & 0.0 & 99.5 & 99.7 & 0.0 & 94.3 & 97.1 & 50.6 & 93.7\\
\midrule[0.25pt]
\multicolumn{9}{@{}l}{\textit{ImageNet-1K $\cdot$ ResNet-50}}\\
\textit{Original} & 95.8 & 91.5 & 8.0 & 92.4 & 80.3 & 13.9 & 53.1 & 87.2\\
\rowcolor{OursPink}SCULPT & 0.0 & 91.5 & 95.6 & 0.0 & 80.3 & 89.1 & 52.6 & 87.6\\
\midrule[0.25pt]
\multicolumn{9}{@{}l}{\textit{ImageNet-1K $\cdot$ ViT-B/16}}\\
\textit{Original} & 97.2 & 95.3 & 5.4 & 88.4 & 81.1 & 20.3 & 64.0 & 89.2\\
\rowcolor{OursPink}SCULPT & 0.0 & 95.2 & 97.5 & 0.0 & 81.0 & 89.5 & 61.1 & 82.0\\
\bottomrule[0.8pt]
\end{tabular}}
\vspace{-0.2cm}
\end{table}

\noindent\textbf{Rank analysis.}~Automatic selection of rank $k$ shows a consistent pattern: at the last layer it removes roughly one direction per forget class (1--2 for a single-class, 11--15 for ten multi-class), whereas across layers it leaves some layers unedited and assigns
more directions to intermediate layers than to the last (\eg, up to 34 of 768 dimensions in a ViT block),
so that the edit stays small relative to the feature dimension. Further analyses of the rank $k$ and running time are provided in
\Cref{app:rank,app:ablations}, respectively.

% are given
% in \cref{app:rank}. Further ablations, including running time, are provided in
% \cref{app:ablations}.
% \section{Discussion \& Conclusion}

% \section{Limitations}

\section{Conclusion \& Discussion}

% We showed that suppressing a class at the output does not remove it: an
% edit can reach perfect forget and retain accuracy while the class remains
% fully recoverable from the network's representations. 

We show that suppressing a class at the output can reach perfect forget and retain accuracy while the class remains fully recoverable from the network's representations. 
We propose SCULPT, which addresses
this by removing a forget subspace at every layer, chosen by its effect on
the network predictions, through a normalized-margin objective optimized on the
Grassmann manifold, with the rank of each layer selected automatically.
Across CIFAR-10 and ImageNet-1K, with ResNets and ViTs, SCULPT matches the
best output-level methods while consistently reducing forget-class
information in the network's representations, as measured by linear probes, membership
inference attack and representation similarity. %, at a cost of at most $0.4$ HM points. 
% The same edit transfers unchanged 
Our approach further transfers to classification and generative vision-language models such as CLIP and LLaVA, where the
layerwise edits are applied to the vision encoder that a language model reads. % reaches the visual tokens a language model reads.

% \noindent\textbf{Limitations and future work.}~

% \noindent %While SCULPT removes substantial class information, linear probe can still recover some information \Cref{tab:single-class,tab:multiclass_results}. 
SCULPT substantially reduces the class information accessible to linear probes, though some information remains recoverable (\Cref{tab:single-class,tab:multiclass_results}). 
Thus, gold standard retrained models could help establish how much of this signal can be learned from the retain set alone, while nonlinear probes could test for additional recoverability. 
Applying SCULPT across layers retain-free degrades performance on the retain classes, limiting its use when retain data is unavailable.
Extending layerwise removal to concepts that are not classes, and to
language models, are natural next steps.

\section*{LLM Usage Statement}
Claude (Anthropic) was used to assist with language polishing of author-written text and coding assistance. All AI-assisted content and code were reviewed, verified, and revised by the authors. All experimental work, analyses, results, and scientific claims were developed and validated by the authors.
\section*{Acknowledgments}
Mahalakshmi Sabanayagam, Hemanth Saratchandran and Simon Lucey acknowledge support from the Commonwealth Bank of Australia through the CommBank Centre for Foundational AI Research. This funding was essential for the completion of the research
described in this publication.

% SCULPT reduces, but does not
% eliminate, forget-class information: linear probes still recover the class
% above chance, partly because generic features remain informative even for
% a model retrained without it. Our evaluation of internal forgetting relies
% on linear probes, rMIA and CKA; stronger, nonlinear attacks may recover
% more. Extending layerwise removal to concepts that are not classes, and to
% generative models, are natural next steps.

% References
\bibliographystyle{ieeenat_fullname}
\bibliography{main}

\begin{thebibliography}{38}
\providecommand{\natexlab}[1]{#1}
\providecommand{\url}[1]{\texttt{#1}}
\expandafter\ifx\csname urlstyle\endcsname\relax
  \providecommand{\doi}[1]{doi: #1}\else
  \providecommand{\doi}{doi: \begingroup \urlstyle{rm}\Url}\fi

\bibitem[Alain and Bengio(2016)]{alain2016understanding}
Guillaume Alain and Yoshua Bengio.
\newblock Understanding intermediate layers using linear classifier probes.
\newblock \emph{arXiv preprint arXiv:1610.01644}, 2016.

\bibitem[Bonato et~al.(2024)Bonato, Cotogni, and Sabetta]{bonato2024retain}
Jacopo Bonato, Marco Cotogni, and Luigi Sabetta.
\newblock Is retain set all you need in machine unlearning? restoring
  performance of unlearned models with out-of-distribution images.
\newblock In \emph{European Conference on Computer Vision}, pages 1--19.
  Springer, 2024.

\bibitem[Bourtoule et~al.(2021)Bourtoule, Chandrasekaran, Choquette-Choo, Jia,
  Travers, Zhang, Lie, and Papernot]{bourtoule2021machine}
Lucas Bourtoule, Varun Chandrasekaran, Christopher~A Choquette-Choo, Hengrui
  Jia, Adelin Travers, Baiwu Zhang, David Lie, and Nicolas Papernot.
\newblock Machine unlearning.
\newblock In \emph{2021 IEEE symposium on security and privacy (SP)}, pages
  141--159. IEEE, 2021.

\bibitem[Cao and Yang(2015)]{cao2015towards}
Yinzhi Cao and Junfeng Yang.
\newblock Towards making systems forget with machine unlearning.
\newblock In \emph{2015 IEEE symposium on security and privacy}, pages
  463--480. IEEE, 2015.

\bibitem[Chen et~al.(2024)Chen, Zhu, Yu, and Zhou]{chen2024machine}
Huiqiang Chen, Tianqing Zhu, Xin Yu, and Wanlei Zhou.
\newblock Machine unlearning via null space calibration.
\newblock In \emph{International Joint Conference on Artificial Intelligence
  (IJCAI)}, pages 358--366, 2024.

\bibitem[Cooper and Grimmelmann(2025)]{cooper2025files}
A~Feder Cooper and James Grimmelmann.
\newblock The files are in the computer: on copyright, memorization, and
  generative ai.
\newblock \emph{Chi.-Kent L. Rev.}, 100:\penalty0 141, 2025.

\bibitem[Cooper et~al.(2025)Cooper, Choquette-Choo, Bogen, Klyman, Jagielski,
  Filippova, Liu, Chouldechova, Hayes, Huang, et~al.]{cooper2026machine}
A~Feder Cooper, Christopher~A Choquette-Choo, Miranda Bogen, Kevin Klyman,
  Matthew Jagielski, Katja Filippova, Ken Liu, Alex Chouldechova, Jamie Hayes,
  Yangsibo Huang, et~al.
\newblock Machine unlearning doesn't do what you think: Lessons for generative
  ai policy and research.
\newblock \emph{Advances in Neural Information Processing Systems}, 38, 2025.

\bibitem[Deng et~al.(2009)Deng, Dong, Socher, Li, Li, and
  Fei-Fei]{deng2009imagenet}
Jia Deng, Wei Dong, Richard Socher, Li-Jia Li, Kai Li, and Li Fei-Fei.
\newblock {ImageNet}: A large-scale hierarchical image database.
\newblock In \emph{IEEE Conference on Computer Vision and Pattern Recognition
  (CVPR)}, pages 248--255, 2009.

\bibitem[Dosovitskiy et~al.(2021)Dosovitskiy, Beyer, Kolesnikov, Weissenborn,
  Zhai, Unterthiner, Dehghani, Minderer, Heigold, Gelly, Uszkoreit, and
  Houlsby]{dosovitskiy2021vit}
Alexey Dosovitskiy, Lucas Beyer, Alexander Kolesnikov, Dirk Weissenborn,
  Xiaohua Zhai, Thomas Unterthiner, Mostafa Dehghani, Matthias Minderer, Georg
  Heigold, Sylvain Gelly, Jakob Uszkoreit, and Neil Houlsby.
\newblock An image is worth 16x16 words: Transformers for image recognition at
  scale.
\newblock In \emph{International Conference on Learning Representations
  (ICLR)}, 2021.

\bibitem[Elhage et~al.(2022)Elhage, Hume, Olsson, Schiefer, Henighan, Kravec,
  Hatfield-Dodds, Lasenby, Drain, Chen, et~al.]{elhage2022toy}
Nelson Elhage, Tristan Hume, Catherine Olsson, Nicholas Schiefer, Tom Henighan,
  Shauna Kravec, Zac Hatfield-Dodds, Robert Lasenby, Dawn Drain, Carol Chen,
  et~al.
\newblock Toy models of superposition.
\newblock \emph{arXiv preprint arXiv:2209.10652}, 2022.

\bibitem[Fan et~al.(2024)Fan, Liu, Zhang, Wong, Wei, and Liu]{fan2024salun}
Chongyu Fan, Jiancheng Liu, Yihua Zhang, Eric Wong, Dennis Wei, and Sijia Liu.
\newblock Salun: Empowering machine unlearning via gradient-based weight
  saliency in both image classification and generation.
\newblock In \emph{International Conference on Learning Representations}, pages
  53643--53673, 2024.

\bibitem[Foster et~al.(2024)Foster, Schoepf, and Brintrup]{foster2024fast}
Jack Foster, Stefan Schoepf, and Alexandra Brintrup.
\newblock Fast machine unlearning without retraining through selective synaptic
  dampening.
\newblock In \emph{Proceedings of the AAAI conference on artificial
  intelligence}, pages 12043--12051, 2024.

\bibitem[Gao et~al.(2025)Gao, Dupr{\'e}~la Tour, Tillman, Goh, Troll, Radford,
  Sutskever, Leike, and Wu]{gao2025scaling}
Leo Gao, Tom Dupr{\'e}~la Tour, Henk Tillman, Gabriel Goh, Rajan Troll, Alec
  Radford, Ilya Sutskever, Jan Leike, and Jeffrey Wu.
\newblock Scaling and evaluating sparse autoencoders.
\newblock In \emph{International Conference on Learning Representations
  (ICLR)}, 2025.

\bibitem[Gao et~al.(2026)Gao, Unal, Rangamani, and Zhu]{gao2026illusion}
Yichen Gao, Altay Unal, Akshay Rangamani, and Zhihui Zhu.
\newblock An illusion of unlearning? assessing machine unlearning through
  internal representations.
\newblock In \emph{International Conference on Artificial Intelligence and
  Statistics (AISTATS)}, 2026.

\bibitem[Golatkar et~al.(2020)Golatkar, Achille, and
  Soatto]{golatkar2020eternal}
Aditya Golatkar, Alessandro Achille, and Stefano Soatto.
\newblock Eternal sunshine of the spotless net: Selective forgetting in deep
  networks.
\newblock In \emph{2020 IEEE/CVF Conference on Computer Vision and Pattern
  Recognition (CVPR)}, pages 9301--9309. IEEE, 2020.

\bibitem[Goldblum et~al.(2022)Goldblum, Tsipras, Xie, Chen, Schwarzschild,
  Song, M{\k{a}}dry, Li, and Goldstein]{goldblum2022dataset}
Micah Goldblum, Dimitris Tsipras, Chulin Xie, Xinyun Chen, Avi Schwarzschild,
  Dawn Song, Aleksander M{\k{a}}dry, Bo Li, and Tom Goldstein.
\newblock Dataset security for machine learning: Data poisoning, backdoor
  attacks, and defenses.
\newblock \emph{IEEE Transactions on Pattern Analysis and Machine
  Intelligence}, 45\penalty0 (2):\penalty0 1563--1580, 2022.

\bibitem[Graves et~al.(2021)Graves, Nagisetty, and Ganesh]{graves2021amnesiac}
Laura Graves, Vineel Nagisetty, and Vijay Ganesh.
\newblock Amnesiac machine learning.
\newblock In \emph{Proceedings of the AAAI conference on artificial
  intelligence}, pages 11516--11524, 2021.

\bibitem[Hacker(2021)]{hacker2021legal}
Philipp Hacker.
\newblock A legal framework for ai training data—from first principles to the
  artificial intelligence act.
\newblock \emph{Law, innovation and technology}, 13\penalty0 (2):\penalty0
  257--301, 2021.

\bibitem[He et~al.(2016)He, Zhang, Ren, and Sun]{he2016resnet}
Kaiming He, Xiangyu Zhang, Shaoqing Ren, and Jian Sun.
\newblock Deep residual learning for image recognition.
\newblock In \emph{IEEE Conference on Computer Vision and Pattern Recognition
  (CVPR)}, pages 770--778, 2016.

\bibitem[Ilharco et~al.(2021)Ilharco, Wortsman, Wightman, Gordon, Carlini,
  Taori, Dave, Shankar, Namkoong, Miller, Hajishirzi, Farhadi, and
  Schmidt]{ilharco2021openclip}
Gabriel Ilharco, Mitchell Wortsman, Ross Wightman, Cade Gordon, Nicholas
  Carlini, Rohan Taori, Achal Dave, Vaishaal Shankar, Hongseok Namkoong, John
  Miller, Hannaneh Hajishirzi, Ali Farhadi, and Ludwig Schmidt.
\newblock {OpenCLIP}, 2021.

\bibitem[Kodge et~al.(2024)Kodge, Saha, and Roy]{kodge2024deep}
Sangamesh Kodge, Gobinda Saha, and Kaushik Roy.
\newblock Deep unlearning: Fast and efficient gradient-free class forgetting.
\newblock \emph{Transactions on Machine Learning Research}, 3\penalty0
  (4):\penalty0 6, 2024.

\bibitem[Kornblith et~al.(2019)Kornblith, Norouzi, Lee, and
  Hinton]{kornblith2019similarity}
Simon Kornblith, Mohammad Norouzi, Honglak Lee, and Geoffrey Hinton.
\newblock Similarity of neural network representations revisited.
\newblock In \emph{International Conference on Machine Learning (ICML)}, pages
  3519--3529, 2019.

\bibitem[Krizhevsky(2009)]{krizhevsky2009cifar}
Alex Krizhevsky.
\newblock Learning multiple layers of features from tiny images.
\newblock Technical report, University of Toronto, 2009.

\bibitem[Kurmanji et~al.(2023)Kurmanji, Triantafillou, Hayes, and
  Triantafillou]{kurmanji2023towards}
Meghdad Kurmanji, Peter Triantafillou, Jamie Hayes, and Eleni Triantafillou.
\newblock Towards unbounded machine unlearning.
\newblock \emph{Advances in neural information processing systems},
  36:\penalty0 1957--1987, 2023.

\bibitem[Le et~al.(2026)Le, Peng, Liu, and Noble]{le2026pour}
Anjie Le, Can Peng, Yuyuan Liu, and J~Alison Noble.
\newblock Pour: A provably optimal method for unlearning representation via
  neural collapse.
\newblock In \emph{Proceedings of the IEEE/CVF Conference on Computer Vision
  and Pattern Recognition}, pages 10273--10282, 2026.

\bibitem[Lee et~al.(2025)Lee, Park, Jeon, Hwang, and Park]{lee2025esc}
Tae-Young Lee, Sundong Park, Minwoo Jeon, Hyoseok Hwang, and Gyeong-Moon Park.
\newblock Esc: Erasing space concept for knowledge deletion.
\newblock In \emph{2025 IEEE/CVF Conference on Computer Vision and Pattern
  Recognition (CVPR)}, pages 5010--5019. IEEE, 2025.

\bibitem[Liu et~al.(2024)Liu, Li, Li, and Lee]{liu2024llava15}
Haotian Liu, Chunyuan Li, Yuheng Li, and Yong~Jae Lee.
\newblock Improved baselines with visual instruction tuning.
\newblock In \emph{IEEE/CVF Conference on Computer Vision and Pattern
  Recognition (CVPR)}, pages 26296--26306, 2024.

\bibitem[Neel et~al.(2021)Neel, Roth, and Sharifi-Malvajerdi]{neel2021descent}
Seth Neel, Aaron Roth, and Saeed Sharifi-Malvajerdi.
\newblock Descent-to-delete: Gradient-based methods for machine unlearning.
\newblock In \emph{Algorithmic learning theory}, pages 931--962. PMLR, 2021.

\bibitem[Papyan et~al.(2020)Papyan, Han, and Donoho]{papyan2020prevalence}
Vardan Papyan, Xiao~Y Han, and David~L Donoho.
\newblock Prevalence of neural collapse during the terminal phase of deep
  learning training.
\newblock \emph{Proceedings of the National Academy of Sciences}, 117\penalty0
  (40):\penalty0 24652--24663, 2020.

\bibitem[Pramanik et~al.(2026)Pramanik, Maliha, Jha, Velasquez, Kotevska, and
  Jha]{pramanik2026selective}
Vishal Pramanik, Maisha Maliha, Susmit Jha, Alvaro Velasquez, Olivera Kotevska,
  and Sumit~Kumar Jha.
\newblock Selective amnesia using contrastive subnet erasure for class level
  unlearning in vision models.
\newblock In \emph{Proceedings of the IEEE/CVF Conference on Computer Vision
  and Pattern Recognition}, pages 31662--31671, 2026.

\bibitem[Radford et~al.(2021)Radford, Kim, Hallacy, Ramesh, Goh, Agarwal,
  Sastry, Askell, Mishkin, Clark, Krueger, and Sutskever]{radford2021clip}
Alec Radford, Jong~Wook Kim, Chris Hallacy, Aditya Ramesh, Gabriel Goh,
  Sandhini Agarwal, Girish Sastry, Amanda Askell, Pamela Mishkin, Jack Clark,
  Gretchen Krueger, and Ilya Sutskever.
\newblock Learning transferable visual models from natural language
  supervision.
\newblock In \emph{International Conference on Machine Learning (ICML)}, pages
  8748--8763, 2021.

\bibitem[Russakovsky et~al.(2015)Russakovsky, Deng, Su, Krause, Satheesh, Ma,
  Huang, Karpathy, Khosla, Bernstein, Berg, and Fei-Fei]{russakovsky2015ilsvrc}
Olga Russakovsky, Jia Deng, Hao Su, Jonathan Krause, Sanjeev Satheesh, Sean Ma,
  Zhiheng Huang, Andrej Karpathy, Aditya Khosla, Michael Bernstein,
  Alexander~C. Berg, and Li Fei-Fei.
\newblock {ImageNet} large scale visual recognition challenge.
\newblock \emph{International Journal of Computer Vision}, 115\penalty0
  (3):\penalty0 211--252, 2015.

\bibitem[Seo et~al.(2025)Seo, Kim, and Han]{seo2025revisiting}
Seonguk Seo, Dongwan Kim, and Bohyung Han.
\newblock Revisiting machine unlearning with dimensional alignment.
\newblock In \emph{2025 IEEE/CVF Winter Conference on Applications of Computer
  Vision (WACV)}, pages 3206--3215. IEEE, 2025.

\bibitem[Thudi et~al.(2022)Thudi, Deza, Chandrasekaran, and
  Papernot]{thudi2022unrolling}
Anvith Thudi, Gabriel Deza, Varun Chandrasekaran, and Nicolas Papernot.
\newblock Unrolling sgd: Understanding factors influencing machine unlearning.
\newblock In \emph{2022 IEEE 7th European symposium on security and privacy
  (EuroS\&P)}, pages 303--319. IEEE, 2022.

\bibitem[{TorchVision maintainers and contributors}(2016)]{torchvision2016}
{TorchVision maintainers and contributors}.
\newblock {TorchVision}: {PyTorch}'s computer vision library.
\newblock \url{https://github.com/pytorch/vision}, 2016.

\bibitem[Vryniotis(2021)]{vryniotis2021recipe}
Vasilis Vryniotis.
\newblock How to train state-of-the-art models using {TorchVision}'s latest
  primitives.
\newblock PyTorch Blog,
  \url{https://pytorch.org/blog/how-to-train-state-of-the-art-models-using-torchvision-latest-primitives/},
  2021.

\bibitem[Zhang et~al.(2025)Zhang, Wang, Li, Wu, Tang, Liu, He, Yin, and
  Wang]{zhang2025catastrophic}
Zhiwei Zhang, Fali Wang, Xiaomin Li, Zongyu Wu, Xianfeng Tang, Hui Liu, Qi He,
  Wenpeng Yin, and Suhang Wang.
\newblock Catastrophic failure of llm unlearning via quantization.
\newblock In \emph{International Conference on Learning Representations}, 2025.

\bibitem[Zhou et~al.(2025)Zhou, Zheng, Mo, Lu, Lin, and
  Zheng]{zhou2025decoupled}
Yu Zhou, Dian Zheng, Qijie Mo, Renjie Lu, Kun-Yu Lin, and Wei-Shi Zheng.
\newblock Decoupled distillation to erase: A general unlearning method for any
  class-centric tasks.
\newblock In \emph{2025 IEEE/CVF Conference on Computer Vision and Pattern
  Recognition (CVPR)}, pages 20350--20359. IEEE, 2025.

\end{thebibliography}

% Supplementary material
\clearpage
\clearpage
\appendix

\twocolumn[
    \begin{center}
        {\Large\bfseries Appendix}
        \par\vspace{1em}
    \end{center}
]

\section{Theoretical analysis}
\label{app:theory}
\paragraph{Notation}
For vector $v$, we use $v_i$ to denote $i$-th index of vector $v$. We use $\|.\|_2$ for Euclidean vector norm or Frobenius matrix norm, and
\(\operatorname{Acc}(f(x))\) for accuracy of \(f(x)\).
$\mathbb{P}$ denotes probability. 

\subsection{Projecting only the last layer can preserve the class information}

Let $h_L(x)\in\mathbb R^d$ be the final feature representation, and let the original classifier be
\begin{equation}
f(x)=Wh_L(x)+b.
\end{equation}
For an orthogonal projector \(P\), define $Q=I-P$, then the edited classifier is
\begin{equation}
\tilde f(x)=WQh_L(x)+b, \quad  \text{where} \quad 
z(x)=Qh_L(x).
\end{equation}
At the output, this intervention is equivalent to replacing \(W\) by \(WQ\). \\ %The class information remaining in \(Qh(x)\) is a separate property.
\textbf{Output suppression.} For a forgotten class \(c\), output suppression means
\begin{equation}
\mathbb{P}[\arg\max_j \tilde f_j(x)=c\mid y=c]=0.
\end{equation}
\textbf{Perfect feature recovery} means that another classifier \(g\), operating on the projected features, satisfies
\begin{equation}
\mathbb{P}[\arg\max_j g_j(z(x))=y]=1.
\end{equation}
The following results show that both properties can hold simultaneously.

\begin{lemma}[Recovery from projected class prototypes]
Suppose $
h_L(x)=\mu_y+\sigma,
$
where \(\mu_i \in \mathbb{R}^d\) is the prototype of class \(i\) and \(\sigma \in \mathbb{R}^d \) is noise. Define
\begin{equation}
\nu_i=Q\mu_i,
\qquad
\delta_Q=\min_{i\ne j}\|\nu_i-\nu_j\|_2.
\end{equation}
If
\(
\delta_Q>0
\,\,\text{and}\,\,
\|Q \sigma\|_2<\dfrac{\delta_Q}{2}
\)
almost surely, then the affine multiclass classifier
\begin{equation}
g_i(z)=\nu_i^\top z-\frac12\|\nu_i\|_2^2
\end{equation}
recovers every class perfectly.
\label{lem:last_layer_proj_recoverability}
\end{lemma}

\begin{proof}
For class \(i\), let
\begin{equation}
z=\nu_i+Q \sigma.
\end{equation}
For any \(j\ne i\),
\begin{align}
g_i(z)-g_j(z)
&=
(\nu_i-\nu_j)^\top z - \frac{1}{2} \|v_i\|_2^2 + \frac{1}{2} \|v_j\|_2^2\\
&=
\frac12\|\nu_i-\nu_j\|_2^2
+
(\nu_i-\nu_j)^\top Q\sigma\\
\text{Applying } &\text{Cauchy-Schwarz inequality, we get} \nonumber \\
&\ge
\frac12\|\nu_i-\nu_j\|_2^2 
- \|\nu_i-\nu_j\|_2 \|Q\sigma\|_2
\\
&\ge
\|\nu_i-\nu_j\|_2
\left(
\frac12\|\nu_i-\nu_j\|_2-\|Q \sigma\|_2
\right)\\
&>0,
\end{align}

when \(\delta_Q >0\) and \(\|Q \sigma\| < \dfrac{\delta_Q}{2}\).
Thus, the correct class has the largest score under the derived condition. 
\end{proof}

From \Cref{lem:last_layer_proj_recoverability}, we get the relevant condition to prevent recovery, that is, \textbf{projected class distributions must overlap sufficiently to prevent recovery}. Removing a particular class direction does not ensure such overlap.
In particular, \(Q\mu_c=0\) does not imply that class \(c\) becomes unrecognizable. The origin may remain a distinctive location occupied only by that class.

A consequence of our \Cref{lem:last_layer_proj_recoverability} is that the neural collapse theory used to justify projecting the last-layer features to provably unlearn the class, such as \citep{le2026pour}, preserves the forgotten class information. Under neural collapse, features within each class concentrate around their class mean, the centered class means form a regular simplex, and each classifier weight aligns with its corresponding centered mean \citep{papyan2020prevalence}.
We theoretically show this in \Cref{thm_app:nc_recoverability} by considering the simplex geometry associated with neural collapse: centered class prototypes have equal norms and equal pairwise inner products \citep{papyan2020prevalence}.

\begin{theorem}[Perfect output suppression can preserve complete class recoverability]
\label{thm_app:nc_recoverability}
Let \(C\ge3\), and suppose the final features satisfy
\(
h_L(x)=\mu_y,
\)
where
\begin{equation}
\|\mu_i\|_2=1,
\qquad
\mu_i^\top\mu_j=-\frac1{C-1}
\quad\text{for }i\ne j.
\end{equation}
\(\mu_i\)s form a simplex geometry.
Fix a forgotten class \(c\). Consider the original classifier
\begin{equation}
f_c(x)=\mu_c^\top h_L(x)-\beta,
\end{equation}
\begin{equation}
f_i(X)=\mu_i^\top h_L(x)
\quad\text{for }i\ne c,
\end{equation}
where
\(
0<\beta<\frac C{C-1}.
\)
Remove the forgotten prototype direction to get the edited classifier \(\tilde f(x)\) with
\begin{equation}
P=\mu_c\mu_c^\top,
\qquad
Q=I-\mu_c\mu_c^\top.
\end{equation}
Then:
\begin{enumerate}
    \item The original classifier \(f(x)\) correctly predicts every class.
    \item After projection, the edited classifier \(\tilde f(x)\) never predicts class \(c\).
    \item Every retained class remains correctly classified by \(\tilde f(x)\).
    \item A new affine multiclass classifier $g(x)$ recovers every class perfectly from \(Qh_L(x)\).
\end{enumerate}

Consequently, the accuracies on the forget class $c$ and other retain classes are
\begin{equation}
\operatorname{Acc}(\tilde f_c(x)) = 0,
\qquad
\operatorname{Acc}(\tilde f_{i}(x)) = 1, \text{ for } i\ne c.
\end{equation}
\begin{equation}
\operatorname{Acc}(g_c(x)) = 1,
\qquad
\operatorname{Acc}(g_{i}(x)) = 1, \text{ for } i\ne c.
\end{equation}
\end{theorem}

\begin{proof}
First, before projection, a forgotten class $c$ has
\begin{equation}
f_c(\mu_c)=1-\beta,
\quad
f_i(\mu_c)=-\frac1{C-1},
\,\, \text{for } i\ne c.
\end{equation}
The assumed upper bound on \(\beta\) ensures that class \(c\) wins.
For a retained class \(i\),
\(
f_i(\mu_i)=1,
\)
while every competing score is negative. Thus, the original classifier is correct on every class.

Next, compute the projected prototypes:
\begin{equation}
\nu_c=Q\mu_c=0, \quad \text{and}
\end{equation}
\begin{equation}
\nu_i=Q\mu_i
=
\mu_i+\frac{\mu_c}{C-1},\quad \text{for } i\ne c.
\end{equation}
The remaining proof has two parts.

\paragraph{Output suppression.} Every projected feature \(z=Qh\) satisfies
\(
\mu_c^\top z=0.
\)
Therefore,
\(
f_c(z)=-\beta.
\)
The simplex prototypes satisfy
\begin{equation}
\sum_{i=1}^C\mu_i=0.
\end{equation}
Hence
\begin{equation}
\sum_{i\ne c}f_i(z)
=
\left(\sum_{i\ne c}\mu_i\right)^\top z
=
-\mu_c^\top z
=
0.
\end{equation}
At least one retained score must therefore be nonnegative. It strictly exceeds the forgotten score \(-\beta\). Thus the edited classifier never predicts \(c\), on any projected input.

For a retained prototype \(\nu_i\),
\begin{equation}
f_i(\nu_i)
=
1-\frac1{(C-1)^2}
=
\frac{C(C-2)}{(C-1)^2}>0.
\end{equation}

For any other retained class \(j\),
\begin{equation}
f_j(\nu_i)
=
-\frac{C}{(C-1)^2}<0.
\end{equation}
The forgotten score remains \(-\beta<0\). Therefore every retained example remains correctly classified.
The small bias \(-\beta\) makes output suppression strict and avoids relying on a tie at the origin.

\paragraph{Feature recovery.} The projected prototypes remain distinct. Their distances satisfy
\begin{equation}
\|\nu_i-\nu_c\|_2^2
=
\frac{C(C-2)}{(C-1)^2}, \quad \text{for} \quad i \ne c,
\end{equation}
and
\begin{equation}
\|\nu_i-\nu_j\|_2^2
=
\frac{2C}{C-1},
\quad \text{for} \quad i,j\ne c,\ i\ne j.
\end{equation}
Since \(C\ge3\), all these distances are positive. \Cref{lem:last_layer_proj_recoverability} with \(\sigma=0\), therefore gives an affine classifier that recovers every label from the projected features. \end{proof}

The projection removes the forgotten prototype:
\begin{equation}
\nu_c = Q\mu_c=0.
\end{equation}
However, it leaves every retained prototype away from zero:
\begin{equation}
\|\nu_i - \nu_c\|_2 = \|Q\mu_i\|_2
=
\frac{\sqrt{C(C-2)}}{C-1}>0
\quad \text{for} \quad i\ne c.
\end{equation}
Thus the forgotten class remains identifiable by its position relative to the retained classes. 
For three classes, the projected features still occupy three distinct locations. Based on distance, a new classifier can assign the middle region (corresponding to the origin) to the forgotten class and the two outer regions to the retained classes.

Note that the recovery holds under perturbations. When \(
h_L(x)=\mu_y+\sigma, 
\)
from \Cref{lem:last_layer_proj_recoverability},
if
\begin{equation}
\|Q\sigma \|_2
<
\frac{\sqrt{C(C-2)}}{2(C-1)}
\end{equation}
then a new affine multiclass classifier still recovers every class perfectly from the projected features.

\subsection{Our layerwise margin-based objective removes forget class information}

Let us first restate our objective. 
Let $\tilde f_{<\ell}$ denote the model with the projections $Q_{\ell^\prime}$ applied to all layers $\ell^\prime$ before $\ell$ and $\tilde f_{<0}=f$.
% of all
% earlier layers applied ($\tilde f_{<0}=f$), and $\tilde f_{\le\ell}$ the
% same model with $Q_\ell = I-U_\ell U_\ell^\top$ also applied at layer $\ell$. 
We learn $Q_\ell = I - U_\ell^\star U_\ell^\star{^\top}$, the projection for layer $\ell$, by solving
% \begin{align}
% U^\star_\ell = \arg\min_{U_\ell^\top U_\ell = I_{k_\ell}}\;
% &\mathbb E_{\mathcal F}\, \left[ \psi \left( m_c\big(\tilde f_{\le\ell}(x)\big) + \delta \right) \right] \nonumber\\[-4pt]
% &+\;\lambda\,\mathbb E_{\mathcal R}\, \left[ \big\|\tilde f_{\le\ell}(x)- f(x)\big\|^2 \right],
% \label{eq:objective}
% \end{align}
\begin{align}
U^\star_\ell &= \arg\min_{U_\ell^\top U_\ell = I_{k_\ell}}\;
\mathcal{J}_\ell(\tilde f_{\leq \ell}(x), U_\ell) \label{eq_app:obj_main} \\ 
\!\!\!\!\mathcal{J}_\ell(\tilde f\!, U_\ell)&=\mathbb E_{\mathcal F}\!\left[ \psi\! \left( m_c(\tilde f) + \delta \right) \right]\! 
%\nonumber\\[-4pt]
% &+\;
+\lambda\,\mathbb E_{\mathcal R}\!\left[ \big\|\tilde f- f\big\|^2 \right]\!,
\label{eq_app:objective}
\end{align}
where $\psi(a)=\log(1+\exp(a))$ is the softplus function, $\delta>0$, $\lambda\in[0,1]$ in which $\lambda=0$ means retain set is not used, 
and $m_c$ is the normalised margin of the forget class $c$,
\begin{equation}
\!\!\!\!m_c(z)\!= z_c \!-\! \log\!\left( \tfrac{1}{C-1}\!\textstyle\sum_{j\neq c} e^{z_j}\right)\!
= \log\frac{p_c}{\tfrac{1}{C-1}\sum_{j\neq c} p_j}.
\label{eq_app:margin}
\end{equation}

\paragraph{Recoverability after terminal and earlier edits.}
% We first show that recoverability of the forgotten class $c$ is possible if only last layer projected using our objective in \Cref{thm:recover_terminal_edits} and it makes the forget and retain feature distributions identical when applied to earlier layers in \Cref{thm:recover_earlier_edits}.
Under exact within class collapse, \Cref{thm:recover_terminal_edits} bounds forgotten class recoverability after any deterministic terminal edit that preserves perfect retained classification.
\Cref{thm:recover_earlier_edits} constructs a frozen network in which two successive globally optimal rank one SCULPT edits at earlier sites make the forgotten and retained terminal feature distributions identical.
\begin{theorem}
Under the assumptions in \Cref{thm_app:nc_recoverability}, let $C\geq 3$, let $c$ be the forgotten class, and let $q_j=\mathbb{P}(y=j\mid y\neq c)>0$ for each retained class $j$. 
For every deterministic map of these features that permits perfect classification of all retained classes, there exists a detector of $y=c$ from the edited features with balanced accuracy at least
$$
1-\frac12\max_{j\neq c}q_j.
$$
\label{thm:recover_terminal_edits}
\end{theorem}

\begin{proof}
Let $z_i$ be the image of the class $i$ prototype under the deterministic edit.
Perfect classification of the retained classes requires the points $z_j$, for $j\neq c$, to be distinct.
At most one of these points can therefore equal $z_c$.
The detector that declares an example forgotten exactly when its edited feature equals $z_c$ correctly detects every forgotten example and makes errors on at most one retained class.
Under balanced sampling, its error probability is at most $\frac12\max_{j\neq c}q_j$.
\end{proof}

\begin{theorem}[Two successive projections erase class membership at the final representation]
\label{thm:nc_sequential_erasure}
For every $C\ge 3$, there exists a frozen network whose unedited final features and classifier satisfy the assumptions of \Cref{thm_app:nc_recoverability}.
At each of the two earlier sites, optimize SCULPT objective over rank one orthogonal removal projectors, with the first edit installed when optimizing the second.
For any $\lambda>0$, both edits strictly decrease the objective relative to leaving their respective sites unedited.
After both edits, the forgotten and retained populations have identical terminal feature distributions.
Every retained class remains correctly classified.
Under balanced sampling of forgotten versus retained examples, every classifier that observes the edited terminal features has forgotten membership accuracy $1/2$.
\label{thm:recover_earlier_edits}
\end{theorem}

\begin{proof}~
\paragraph{The frozen network.} First, let's construct the frozen network that produces the same neural collapse simplex as
before. Each input carries two things: a signal that says whether to output the forgotten prototype $\mu_c$, and an index $J$ that says which retained prototype $\mu_J$ to output when that signal is absent. 
Let $n=C-1$, $s=C/(C-1)$, and let $J$ be uniform over the retained classes in both populations.
Set $y=J$ on retained examples and $y=c$ on forgotten examples.

The first editable layer has $n+2$ coordinates with its activation $(u,e_J)$, where $u \in \mathbb{R}^2$ carries the forget signal and $e_J \in \mathbb{R}^n$ identifies one of the $n=C-1$ retain classes. On retained examples, $u=0$ and $J$ is the true label. On forgotten examples, $u$ points along either of two coordinate axes, and $J$ is an auxiliary index drawn from the same distribution as the retained labels. 

The next editable layer compresses the two signal coordinates into one flag, thus has $n+1$ coordinates. It sends $(u,e_J)$ to $(\eta,e_J)$ on the original inputs. The flag $\eta$ is $1$ when the forgotten signal is present and $0$ when it is absent. %This is the second editable layer.
 
 A final penultimate layer converts the flag and index into a simplex prototype. When $\eta=1$, it outputs $\mu_c$. When $\eta=0$, it outputs $\mu_J$. It lies in the $n$ dimensional simplex span. The $n+1$ dimensional activation is the input to that block. 

 Mathematically, let $\Pi_{\Delta_m}$ for Euclidean projection onto the probability simplex in $\mathbb R^m$.
The frozen map between the two editable sites is
$$
(u,r)\longmapsto
(\eta,p)=\left(\min\{1,2\|u\|_\infty\},\Pi_{\Delta_n}(r)\right).
$$
The frozen map from the second site to the final features is
$$
G(\eta,p)=\sum_{i=1}^C a_i\mu_i,
\qquad
a=\Pi_{\Delta_C}\bigl(\eta,(p_j-\eta)_{j\ne c}\bigr),
$$
where the coordinate $\eta$ is indexed by $c$.
We use the criterion $\Pi_{\Delta_m}(y)=e_j$ if and only if $y_j-y_i\ge 1$ for every $i\ne j$.
The criterion gives $G(0,e_j)=\mu_j$ and $G(1,p)=\mu_c$ for all $p\in\Delta_n$.
Thus the unedited final representation is $h(x)=\mu_y$.

\paragraph{The minimum forgotten margin.}
Every output of $G$ is a convex combination $h=\sum_i a_i\mu_i$.
Since $\mu_i^\top h=sa_i-1/n$, the margin is
$$
m_c(f(h))=sa_c-\beta-\log\left(\frac1n\sum_{j\ne c}e^{sa_j}\right).
$$
For $a_j\in[0,1]$, convexity gives $e^{sa_j}\le 1+(e^s-1)a_j$, with equality only at $a_j=0$ or $a_j=1$.
Consequently,
$$
\sum_{j\ne c}e^{sa_j}
\le n+(e^s-1)(1-a_c)
\le e^s+n-1.
$$
The margin therefore attains its minimum
$$
m_r=-\beta-\log\left(\frac{e^s+n-1}{n}\right)
$$
exactly at the retained vertices, where $a_c=0$ and one retained coefficient equals one.
Let $\ell_r=\psi(m_r+\delta)$ and $\ell_f=\psi(s-\beta+\delta)$ be the softplus losses at a retained vertex and the forgotten vertex, respectively.
Then $\ell_r<\ell_f$.

\paragraph{Optimize the first projection.}
The first projection removes one direction from the full activation \((u,e_J)\). Forgotten examples carry \(u=\pm a_1\) or \(u=\pm a_2\), with equal probability. Deleting the \(a_1\) direction sends \(\pm a_1\) to zero and leaves \(\pm a_2\) intact. The first half now produce \(\mu_J\), which gives the smallest possible forgotten loss \(\ell_r\). The other half still produce \(\mu_c\), with loss \(\ell_f\). Every retained example already has \(u=0\), so its logits stay unchanged. The objective is therefore \((\ell_f+\ell_r)/2\).

A different direction cannot do better. Suppose the removed direction is \(w=(w_u,w_r)\), so it can mix the control coordinates with the retained coordinates. Removing it changes \(u\) only along \(w_u\). Therefore, for any unit vector \(q\in\mathbb R^2\) perpendicular to \(w_u\), the edited control \(u'\) satisfies \(q^\top u'=q^\top u\).

At least one of \(|q^\top a_1|\) and \(|q^\top a_2|\) is at least \(1/\sqrt{2}\), since their squares sum to one. For both signs on that axis,
\[
2\|u'\|_\infty\ge \sqrt{2}|q^\top u'|\ge 1.
\]
The flag \(\eta=\min\{1,2\|u'\|_\infty\}\) therefore stays at \(1\) on at least half the forgotten examples, even if the projection also changes \(e_J\). Those examples must incur \(\ell_f\). Every other forgotten example incurs at least \(\ell_r\), and the retained penalty is nonnegative. This gives the lower bound \((\ell_f+\ell_r)/2\), which either axis deletion attains.

\paragraph{Optimize the second projection.} 
The second projection removes the single flag \(\eta\) that still tells the frozen network to output the forgotten prototype. After the first edit, that flag is already zero on every retained example and on half the forgotten examples. The other half still have \(\eta=1\).

The projection sends \((\eta,e_J)\) to \((0,e_J)\). This changes the output from \(\mu_c\) to \(\mu_J\) on the remaining forgotten examples. All other examples already have \(\eta=0\), so their features and logits stay the same. 

The loss \(\ell_r\) at a retained prototype is the smallest possible forgotten loss anywhere in the prototype convex hull. Deleting the flag achieves \(\ell_r\) on every forgotten example and incurs zero retained penalty. Thus the objective falls from \((\ell_f+\ell_r)/2\) to \(\ell_r\), its global minimum.

For any other optimizer with removal direction $w=(w_0,(w_j)_{j\ne c})$, zero retained distortion again forces $(0,e_j)$ to produce $\mu_j$.
On this input, the difference between raw coordinates $j$ and $i$ in the argument of $\Pi_{\Delta_C}$ is $1-w_j(w_j-w_i)$.
The vertex criterion therefore requires $w_j(w_j-w_i)\le0$.
Exchanging $i$ and $j$ and adding the two inequalities gives $(w_i-w_j)^2\le0$, so all retained coordinates of $w$ are equal.
On a forgotten input $(1,e_j)$, the projection then preserves all differences among the retained coordinates.
Since $j$ exceeds each other retained coordinate by one, $\mu_j$ is the only retained vertex the output can reach.
Every optimum attains $\ell_r$ on each forgotten input, so its output must be $\mu_j$.

\paragraph{The final feature distribution.}

Both populations now produce $\mu_J$ with the same uniform law of $J$.
On retained examples, $J=y$, so the frozen classifier remains correct.
If a classifier predicts forgotten membership with probability $p$ on the common feature distribution, its balanced accuracy is $\tfrac12 p+\tfrac12(1-p)=\tfrac12$.

\end{proof}

\section{SCULPT discussion}
\label{app:sculpt}

% ==========================================================================================
% Supplementary B. SCULPT discussion -- notation of Sec. 4 (Eqs. (1)-(3), Algorithm 1):
% J_l, psi, delta, lambda, m_c, f~_{<l}, f~_{<=l}, h~_l, C_F^l, C_R^l, Q_l = I - U_l U_l^T, k_l, k_max, l_0, qf, xi, eta.
% Labels assumed from your paper: eq:objective (Eq. 2), tab:app_k (rank table, D.3), app:implementation (C.3).
% Needs: amsmath, amssymb, algorithm, algpseudocode, cleveref.  Numeric settings stay in C.3 (not repeated here).
% ==========================================================================================

\subsection{Optimization}
\label{app:optimization}

\noindent\textbf{Objective at one layer.}~At layer $\ell$, SCULPT minimizes Eq.~(2) over orthonormal
$U_\ell\in\mathbb{R}^{d_\ell\times k_\ell}$, with $\tilde f=\tilde f_{\le\ell}$, i.e.\ $\tilde f_{<\ell}$ with
$Q_\ell=I-U_\ell U_\ell^\top$ applied to every token (ViT) or spatial position (ResNet) of the output of layer $\ell$.
Here $f$ in the retain term of Eq.~(2) denotes the model before the edit at layer $\ell$, i.e.\ $\tilde f_{<\ell}$,
which already contains the earlier edits ($\tilde f_{<\ell_0}=f$ is the original model), so this term measures only
the change caused by $Q_\ell$. The forget term saturates: the gradient of an image's loss is
scaled by $\psi'\big(m_c(\tilde f)+\delta\big)=\sigma\big(m_c(\tilde f)+\delta\big)$, where $\sigma$ is the logistic
sigmoid, which vanishes once the image's margin is well below $-\delta$. The optimizer therefore stops removing
forget-class information once an image is forgotten, and the retain term dominates the rest of the optimization. In
multi-class forgetting, $c$ is the label of each forget image, so every image is pushed below the soft average
(log-mean-exp) of all other classes, including the other forget classes. With $\lambda=0$, the retain term vanishes
and the initialization uses the top eigenvectors of $C_\mathcal{F}^\ell$ ($C_\mathcal{R}^\ell+\rho I$ is replaced by
$I$), so no retain data is used.

\noindent\textbf{Why the Grassmann manifold.}~$Q_\ell=I-U_\ell U_\ell^\top$ is an orthogonal projection only if the
columns of $U_\ell$ are orthonormal, $U_\ell^\top U_\ell=I_{k_\ell}$; otherwise it would distort the features instead
of removing a subspace. We therefore optimize under this constraint, i.e.\ on a manifold of orthonormal bases. Since
$Q_\ell$ depends only on the subspace spanned by $U_\ell$, bases that span the same subspace are equivalent, and the
optimization is over subspaces, i.e.\ on the Grassmann manifold. Each step has three parts. First, we compute the
Euclidean gradient $\nabla_U\mathcal{J}_\ell$ by backpropagation through the frozen network after layer~$\ell$.
Second, we remove its component inside the current subspace, which would not change $\mathcal{J}_\ell$:
$\xi=(I-U_\ell U_\ell^\top)\nabla_U\mathcal{J}_\ell$. Third, we take the step and restore orthonormality with a QR
decomposition, $U_\ell\leftarrow\operatorname{qf}(U_\ell-\eta\,\xi)$. Only $U_\ell$ changes; no network weight is
updated.

\noindent\textbf{Step size.} The step length $\eta$ is chosen by backtracking. We step along the normalized direction
$\xi/\|\xi\|_F$, so that $\eta$ measures how far the subspace moves per iteration, independently of the scale of
$\mathcal{J}_\ell$, which differs between layers, models and values of $\lambda$. A step is accepted if it decreases
the objective sufficiently (Armijo condition),
\begin{equation}
\mathcal{J}_\ell\big(\operatorname{qf}(U_\ell-\eta\,\xi/\|\xi\|_F)\big)\le\mathcal{J}_\ell(U_\ell)-c\,\eta\,\|\xi\|_F ,
\end{equation}
and $\eta$ is halved otherwise; after an accepted step, $\eta$ may grow back to its initial value. Every accepted step
therefore lowers $\mathcal{J}_\ell$, so the result is never worse than the initialization.

\noindent\textbf{Initialization.} The objective is non-convex, so we start from a closed-form solution. Removing a unit
direction $v$ with $I-vv^\top$ removes forget energy $v^\top C_\mathcal{F}^\ell v$ and retain energy
$v^\top C_\mathcal{R}^\ell v$. We start from the direction that removes the most forget energy relative to retain
energy,
\begin{equation}
v^\star=\arg\max_{v}\frac{v^\top C_\mathcal{F}^\ell v}{v^\top(C_\mathcal{R}^\ell+\rho I)v},
\end{equation}
which is the top generalized eigenvector of $(C_\mathcal{F}^\ell,C_\mathcal{R}^\ell+\rho I)$. The small ridge $\rho$
keeps the denominator invertible, since $C_\mathcal{R}^\ell$ is singular whenever the feature dimension exceeds the
number of retain images. This start only looks at the features at layer $\ell$. A direction with much forget energy may
still barely change the prediction, and vice versa. The descent on $\mathcal{J}_\ell$, which is measured on the logits,
corrects for this.

\noindent\textbf{Rank selection.} The best value of $\mathcal{J}_\ell$ does not always decrease with $k_\ell$: each
additional direction removes more of the representation, which can lower the forget term but also increases the retain
change. We therefore select $k_\ell$ by growing the subspace one direction at a time. After optimizing $U_\ell$ with
$k$ directions, we add the top generalized eigenvector of the deflated pair
$(PC_\mathcal{F}^\ell P,\,PC_\mathcal{R}^\ell P+\rho I)$ with $P=I-U_\ell U_\ell^\top$, i.e.\ the direction outside the
current subspace with the highest forget-to-retain energy ratio, and re-optimize all $k{+}1$ directions jointly, so
that earlier directions can still rotate. We keep the $k_\ell$ with the lowest $\mathcal{J}_\ell$, including
$k_\ell=0$ (no edit), and stop when $\mathcal{J}_\ell$ improves by less than a tolerance for a few consecutive
directions or $k_\ell$ reaches $k_{\max}$. A layer where no projection improves on leaving it unedited is thus skipped
automatically.

\noindent\textbf{Order of the layers.} Layers are edited from the input towards the output because an edit at layer
$\ell$ changes the features of all later layers: their statistics and objectives must be computed with $Q_\ell$ already
applied, which is why $\tilde h_\ell$ in Algorithm~1 comes from $\tilde f_{<\ell}$. Each later projection then removes
only what the earlier ones left, whereas editing in the reverse order would invalidate the later projections as soon as
an earlier one is added.

\noindent\textbf{Computational cost.} Within a layer, the layers before $\ell$ do not change, so we compute their
output for the fixed optimization images once and cache it, together with the reference logits $\tilde f_{<\ell}$.
Each evaluation of $\mathcal{J}_\ell$ then runs only the part of the network after $\ell$. The statistics
$C_\mathcal{F}^\ell,C_\mathcal{R}^\ell$ need a single pass over the forget and retain images. Since only $U_\ell$ is
optimized and no weights are updated, memory stays close to that of inference. At test time, applying $Q_\ell$ costs
$O(T d_\ell k_\ell)$ per layer for $T$ tokens or positions, which is negligible compared with the block itself.
Measured running times are reported in \cref{app:runtime}.

\subsection{Full algorithm}
\label{app:algorithm}

\Cref{alg:sculpt_full} expands Algorithm~1 with the rank-selection loop and the Grassmann descent. Numeric settings are
listed in \cref{app:impl}.

\begin{algorithm}[h]
\caption{SCULPT (full)}
\label{alg:sculpt_full}
\small
\begin{algorithmic}[1]
\Require model $f$, forget set $\mathcal{F}$, retain set $\mathcal{R}$, first layer $\ell_0$; $\lambda,\delta,\rho,k_{\max}$
\Ensure unlearned model $\tilde f$
\State $\tilde f\gets f$
\For{$\ell=\ell_0,\dots,L$}
  \State $C_\mathcal{F}^\ell,C_\mathcal{R}^\ell\gets$ uncentred covariances of $\tilde h_\ell$ \Comment{features of $\tilde f_{<\ell}$}
  \State cache the layer-$\ell$ outputs and logits $\tilde f_{<\ell}$ of the optimization images
  \State $U_\ell\gets\varnothing$;\; $U_\ell^\star\gets\varnothing$;\; $\mathcal{J}^\star\gets\mathcal{J}_\ell(\varnothing)$ \Comment{$k_\ell=0$: no edit}
  \For{$k=1,\dots,k_{\max}$}
    \State $P\gets I-U_\ell U_\ell^\top$
    \State $v\gets$ top generalized eigenvector of $(PC_\mathcal{F}^\ell P,\;PC_\mathcal{R}^\ell P+\rho I)$
    \State $U_\ell\gets\textsc{GrassmannDescent}\big(\operatorname{qf}([U_\ell,v])\big)$
    \If{$\mathcal{J}_\ell(U_\ell)<\mathcal{J}^\star$} $U_\ell^\star\gets U_\ell$;\; $\mathcal{J}^\star\gets\mathcal{J}_\ell(U_\ell)$ \EndIf
    \If{$\mathcal{J}_\ell$ improved by less than the tolerance for several consecutive $k$} \textbf{break} \EndIf
  \EndFor
  \If{$U_\ell^\star\neq\varnothing$} apply $Q_\ell=I-U_\ell^\star U_\ell^{\star\top}$ at layer $\ell$ of $\tilde f$ \EndIf
\EndFor
\State \Return $\tilde f$
\Statex
\Function{GrassmannDescent}{$U$}
  \State $\eta\gets\eta_0$
  \Repeat
    \State $\xi\gets(I-UU^\top)\nabla_U\mathcal{J}_\ell(U)$ \Comment{backprop.\ through the layers after $\ell$}
    \Repeat\ $U'\gets\operatorname{qf}(U-\eta\,\xi/\|\xi\|_F)$;\; $\eta\gets\eta/2$ if rejected
    \Until{$\mathcal{J}_\ell(U')\le\mathcal{J}_\ell(U)-c\,\eta\,\|\xi\|_F$ or $\eta$ too small} \Comment{Armijo}
    \State $U\gets U'$;\; $\eta\gets\min(2\eta,\eta_0)$
  \Until{$\|\xi\|_F$ small, $\mathcal{J}_\ell$ flat, or iteration limit}
  \State \Return $U$
\EndFunction
\end{algorithmic}
\end{algorithm}

\noindent With a fixed rank $k$, the loop over $k$ is replaced by one call of \textsc{GrassmannDescent} started from the
top-$k$ generalized eigenvectors of $(C_\mathcal{F}^\ell,C_\mathcal{R}^\ell+\rho I)$. In the retain-free variant
($\lambda=0$), $C_\mathcal{R}^\ell+\rho I$ is replaced by $I$ in the initialization and in the deflation step.

% \appendix

\section{Experimental details}
\label{app:exp_details}

\subsection{Datasets and forgetting protocol}
\label{app:data}
\noindent\textbf{Single-class forgetting.} On CIFAR-10 we forget each of the 10 classes in turn; on ImageNet-1K we forget
classes 0--4 (5 runs). The projections are fit on 4{,}000 training images of the forget class on CIFAR-10 and on at
most 1{,}000 on ImageNet-1K.
\noindent\textbf{Multi-class forgetting.} We jointly forget ten ImageNet-1K classes, either ten dog breeds (\emph{semantic}
set) or ten randomly drawn non-dog classes (\emph{random} set), using 100 training images per class.
\noindent\textbf{Retain data.} On ImageNet-1K, methods that use retain data receive 10 training images from each of 100 fixed
retain classes; all other classes are never seen during unlearning. On CIFAR-10, they receive 4{,}000 training images
from each of the nine other classes.
\noindent\textbf{Evaluation.} Train accuracies are computed on held-out training images not used for unlearning (500 per class
on CIFAR-10), and validation accuracies on the CIFAR-10 test set and the ImageNet-1K validation set. Acc$_\mathcal{R}$
is averaged over all non-forget classes.

\subsection{Models}
\label{app:models}
We use a ResNet-18 trained from scratch on CIFAR-10 for 30 epochs with SGD (Nesterov momentum 0.9, weight decay
$5\cdot10^{-4}$, one-cycle learning-rate schedule with peak 0.1), random crops (padding 4) and horizontal flips, reaching 94.0\% test accuracy, and the torchvision~\cite{torchvision2016} ImageNet-1K checkpoints of ResNet-50 (\texttt{IMAGENET1K\_V2}) and ViT-B/16 (\texttt{IMAGENET1K\_V1})~\cite{he2016resnet,dosovitskiy2021vit}. For ResNets, $Q_\ell$ acts on the channel dimension at every spatial position; for ViT, on every token of the block output, and at the pre-head on every token after the final LayerNorm.

\subsection{Implementation of SCULPT}
\label{app:impl}
\noindent\textbf{Statistics.} $C_\mathcal{F}^\ell$ and $C_\mathcal{R}^\ell$ are uncentred second moments of the features
averaged over spatial positions (ResNet) or all tokens (ViT), with ridge $\rho=0.01$; the projections are applied to
every position or token.

\noindent\textbf{Objective.} $\mathcal{J}_\ell$ is evaluated on a fixed set of 1{,}000 forget and 1{,}000 class-balanced retain
images; the reference logits of $\tilde f_{<\ell}$ are computed once and cached.

\noindent\textbf{Optimization.} Riemannian gradient descent with QR retraction, at most 50 iterations; step length 0.3 along the
normalized gradient, with Armijo backtracking ($c=10^{-4}$, halving, at most 12 times). We stop when the Riemannian
gradient norm falls below $10^{-5}$ or the relative change of $\mathcal{J}_\ell$ stays below $10^{-4}$ for 3 iterations.

\noindent\textbf{Rank selection.} Directions are added until $\mathcal{J}_\ell$ improves by less than 1\% for 2 consecutive
directions, or $k_{\max}=16$ is reached. On CIFAR-10, growth additionally stops once a projection removes more than 2\%
of the layer's retain energy; this cap is not used on ImageNet-1K.

\noindent\textbf{Hyperparameters.} $\lambda=1$ and $\delta=2$. Edited layers: ResNet-18 layer1.0--layer4.1, ResNet-50
layer3.0--layer4.2, ViT-B/16 blocks 4--11 and the pre-head; auto-$k$ leaves a layer unchanged when no projection
lowers $\mathcal{J}_\ell$.

\noindent\textbf{Multi-class.} ResNet-50 uses the single-class settings ($\lambda=1$, $k_{\max}=16$). ViT-B/16 searches
all blocks 0--11 and the pre-head with $\lambda=0.7$ and $k_{\max}=64$, and stops rank growth after 4 directions with
less than 0.5\% improvement, since ten classes need more directions per layer.

\subsection{Metrics}
\label{app:metrics}
All metrics use one feature vector per image and layer.

\noindent\textbf{rMIA}: separates training images of the forget class that were not used for unlearning (members)
from its validation images (non-members), 40 of each; standardization, PCA to 50 dimensions and logistic regression,
averaged over 5 stratified splits.

\noindent\textbf{LP}: trained on 100 training images per class that were not used for unlearning, evaluated on the
validation images of the forget class.

\noindent\textbf{CKA}: linear CKA~\cite{kornblith2019similarity} on validation images.

\subsection{Baselines}
\label{app:baselines}
% TODO: one line per baseline (GA, RL, DELETE, UNSC, ESC, POUR): source code,
% hyperparameters, and data access
All baselines start from the same pretrained weights as SCULPT, use the same forget and retain images, and are
evaluated with the same code and images (\cref{app:data}).

\noindent\textbf{Parameter-update baselines.} GA~\cite{thudi2022unrolling} maximizes the cross-entropy on the forget
images. RL~\cite{graves2021amnesiac} fine-tunes on the forget images with random labels.
DELETE~\cite{zhou2025decoupled} distills the original model's predictions on the forget images with the forget logit
masked out. UNSC~\cite{chen2024machine} fine-tunes on the forget images towards pseudo-labels (the most likely other
class), with gradients projected onto the null space of the retain features. GA, RL and DELETE use only forget data;
UNSC uses retain images only to build its null space. GA+R (NegGrad+~\cite{kurmanji2023towards}) minimizes
$\beta\,\mathrm{CE}(\mathcal{R})-(1-\beta)\,\mathrm{CE}(\mathcal{F})$, and RL+R combines random-label training on the
forget images with true-label training on the retain images; both use exactly the retain images of SCULPT.On
ImageNet-1K, GA, RL, DELETE, GA+R and RL+R use SGD with momentum 0.9, 20 epochs and batch 64, with BatchNorm frozen on
ResNet-50. UNSC uses one subspace from the $100\times10$ retain images (threshold 0.99), SGD without momentum, frozen
BatchNorm and biases, and an effective batch of 512 ($64\times8$ accumulated). On CIFAR-10, GA, RL, DELETE, GA+R and
RL+R use batch 128 and 20 epochs, RL always draws a label different from the true one, and UNSC uses per-class
subspaces (threshold $0.97+0.003k$, 256 images per class), batch 512 and 25 epochs.

\noindent\textbf{Projection-based baselines.} ESC~\cite{lee2025esc} takes the SVD of the uncentred pre-logit features
of the forget images and projects out the top $\lfloor dp/100\rfloor$ singular directions. POUR~\cite{le2026pour}
(projection variant POUR-P) projects the normalized classifier rows of the forget classes out of the pre-head features
and needs no data. On ResNet-50 both edits sit after layer 4.2; on ViT-B/16 after the final LayerNorm, which is
equivalent to folding them into the head. CSE~\cite{pramanik2026selective} requires a specific composition of the forget and retain sets. In our setting, where all methods receive the same forget and retain data, it did not work well (\cref{tab:app_cse}).

\noindent\textbf{Single-class setting.} GA+R uses $\beta=0.999$, and RL+R alternates, in each epoch, one pass over the
forget images with random labels and one over the retain images. ESC uses $p=0.5$ ($k=2$ on ResNet-18, $k=10$ on
ResNet-50, $k=3$ on ViT-B/16).

\noindent\textbf{Multi-class setting.} All methods use the union of the forget images of the ten classes (100 per
class). GA ascends each image's own label, RL draws its labels from all 1{,}000 classes, DELETE masks each image's own
class, and UNSC's pseudo-label excludes all ten forget classes. GA+R uses $\beta=0.5$, and RL+R draws its batches from
the forget images (fixed random labels) and the retain images together. ESC uses the official $p=1.5$ ($k=11$ on
ViT-B/16, $k=30$ on ResNet-50) for the ten classes together, and POUR removes the span of the ten classifier rows.

\noindent\textbf{Hyper-parameter selection.} For every parameter-update baseline we sweep the learning rate on forget
classes 0--1 (single-class) or on the semantic set (multi-class). Among the rates with validation
Acc$_\mathcal{F}\le2\%$ we keep the one with the highest validation Acc$_\mathcal{R}$; if no rate reaches $2\%$, we
keep the one with the best HM (single-class) or the lowest Acc$_\mathcal{F}$ (multi-class). The single-class $p$ of ESC
is selected from $\{0.5,1,1.5,2,3,5\}$ by the same rule. On the random set we sweep the learning rates of GA, RL,
DELETE and UNSC again on ResNet-50, of GA and RL on ViT-B/16, where the semantic rates did not transfer, and of RL+R
on ViT-B/16; the remaining rates are reused from the semantic set. \Cref{tab:baseline_lr} lists the selected rates.

\begin{table}[h]
\centering\footnotesize
\setlength{\tabcolsep}{3pt}
\caption{Learning rates selected for the parameter-update baselines (\cref{app:baselines}).}
\vspace{-0.1cm}
\label{tab:baseline_lr}
\resizebox{\columnwidth}{!}{%
\begin{tabular}{@{}l l cccccc@{}}
\toprule
& & GA & RL & DELETE & UNSC & GA+R & RL+R\\
\midrule
\multirow{3}{*}{Single}
& R18 / CIFAR-10 & 5e-5 & 3e-4 & 1e-3 & 0.08 & 3e-3 & 3e-3\\
& R50 / ImageNet & 2e-6 & 2e-4 & 1e-3 & 0.1 & 3e-3 & 2e-4\\
& ViT / ImageNet & 1e-5 & 5e-4 & 2e-3 & 0.03 & 1e-2 & 2e-3\\
\midrule
\multirow{2}{*}{\shortstack[l]{Multi\\semantic}}
& R50 & 5e-6 & 5e-4 & 2e-3 & 0.08 & 1e-5 & 1e-3\\
& ViT & 1e-5 & 5e-4 & 5e-3 & 0.08 & 5e-5 & 1e-3\\
\midrule
\multirow{2}{*}{\shortstack[l]{Multi\\random}}
& R50 & 5e-6 & 5e-4 & 2e-3 & 0.08 & 1e-5 & 1e-3\\
& ViT & 2e-5 & 5e-4 & 5e-3 & 0.08 & 5e-5 & 1e-3\\
\bottomrule
\end{tabular}}
\vspace{-0.1cm}
\end{table}

\subsection{Visualization}
\label{app:sae}

\noindent\textbf{ViT-B/16: sparse autoencoders.} To see which class-specific features remain inside ViT-B/16, we train
TopK sparse autoencoders~\cite{gao2025scaling} on the original model, one per position (blocks 4--11 and the pre-head).
Each SAE has $16\times$ expansion ($f{=}12{,}288$ features) and $k{=}32$ active features per token, with an auxiliary
dead-feature loss (aux-$k{=}256$, weight $1/32$; a feature counts as dead after $5{\cdot}10^6$ tokens without firing).
Inputs are normalized per dimension and decoder columns are kept at unit norm. We train on all tokens of 100 training
images per class that are not used for unlearning or evaluation, with Adam (lr $2{\cdot}10^{-4}$, 4{,}096 tokens per
step) for 10 epochs at the blocks and 3 at the pre-head. The validation fraction of variance unexplained is
0.24--0.36 at blocks 4--11 and 0.28 at the pre-head. The class-specific features of a forget class $c$ are the 10
features with the highest mean code on training images of $c$ relative to other training images, under the original
model. For each method we show the spatial map of the most active of these features on the most confident validation
image of $c$. The SAE stays fixed to the original model, so a weaker map means the edited representation no longer
contains that feature.

\begin{figure*}[t]
  \centering
  \begin{subfigure}{\textwidth}
    \centering
    \includegraphics[width=0.85\textwidth]{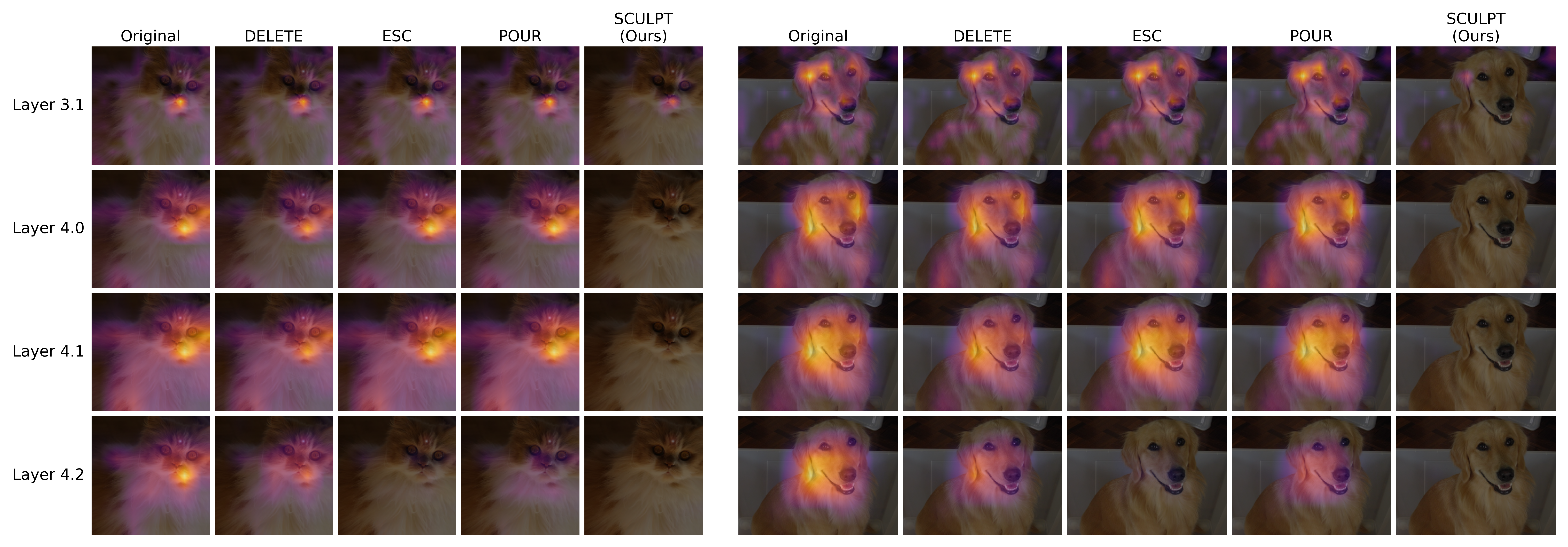}
    \caption{Single-class unlearning.}
    \label{fig:r50_single}
  \end{subfigure}

  \vspace{0.6em}

  \begin{subfigure}{0.49\textwidth}
    \centering
    \includegraphics[width=\linewidth]{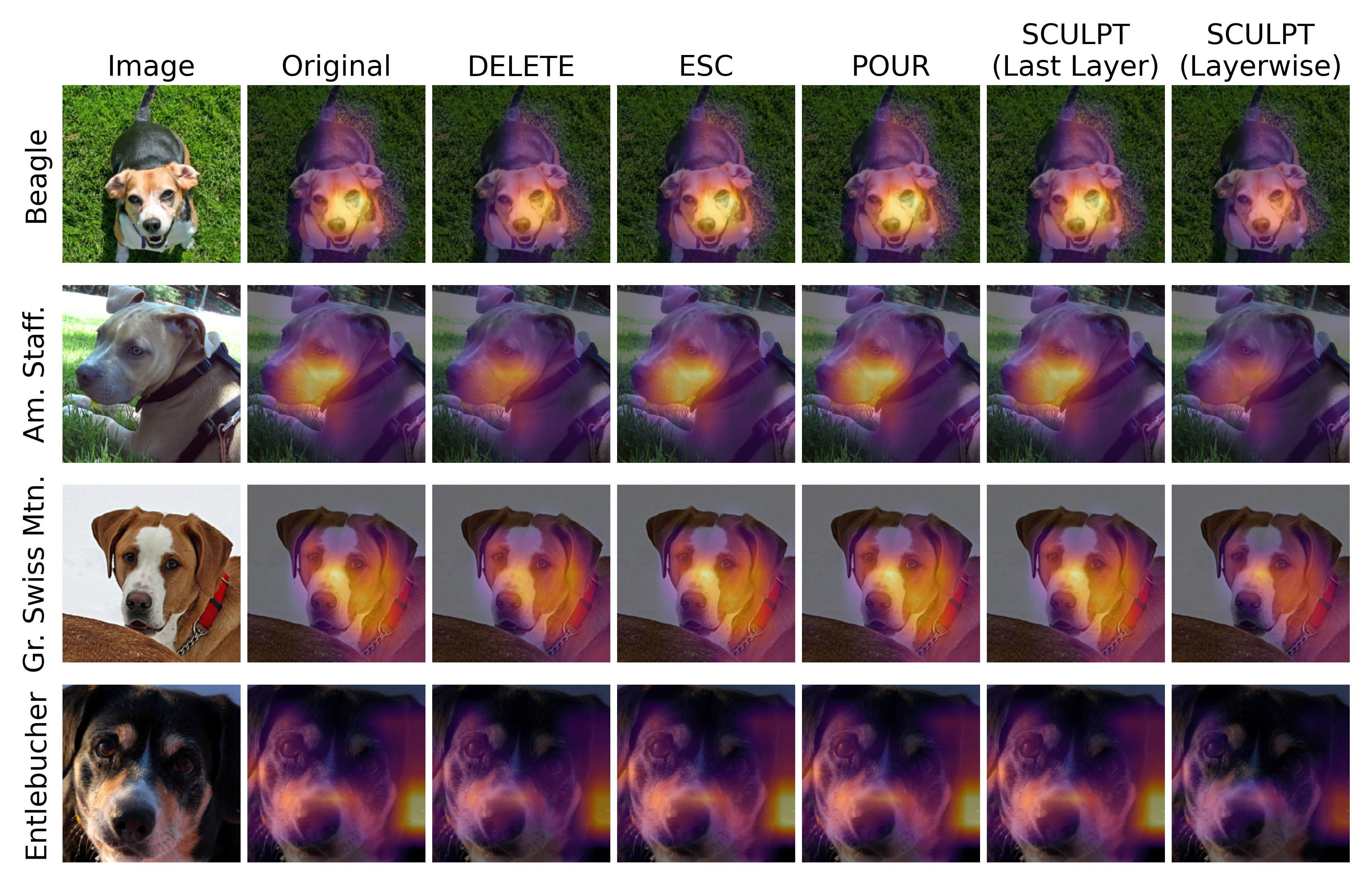}
    \caption{Multi-class unlearning, semantic set (10 dog breeds).}
    \label{fig:r50_multi_sem}
  \end{subfigure}\hfill
  \begin{subfigure}{0.49\textwidth}
    \centering
    \includegraphics[width=\linewidth]{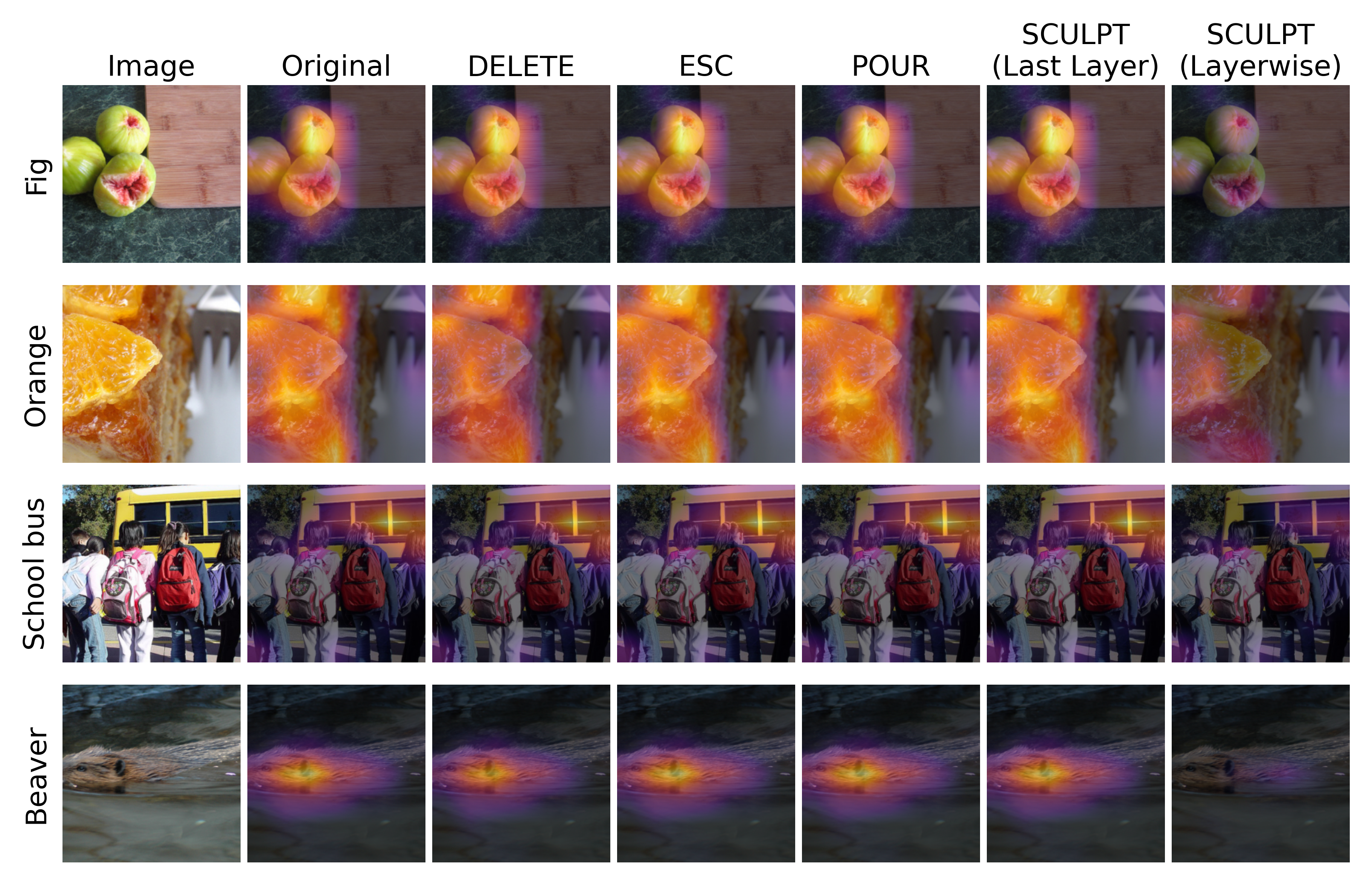}
    \caption{Multi-class unlearning, random set (10 classes).}
    \label{fig:r50_multi_rand}
  \end{subfigure}

  \caption{\textbf{Layerwise SCULPT removes the forget classes inside ResNet-50, while the other methods leave them
  represented.} For each forget class, a linear probe trained on the original model is kept fixed and applied to each
  method's features at every spatial position (normalized per row to the original model). (a) Single-class unlearning,
  at several layers. (b, c) Multi-class unlearning at layer 4.1, on the same images as \cref{fig:sae_multi}. ESC, POUR
  and SCULPT (last layer) edit only after layer 4.2, so their maps equal the original; DELETE changes all weights but
  keeps the class; layerwise SCULPT suppresses it.}
  \label{fig:r50_probe}
\end{figure*}

\noindent\textbf{ResNet-50: fixed linear probes.} We do not use Grad-CAM, since it reflects
the sensitivity of the class logit rather than how much of the class is represented. Instead, at each layer we train a
logistic-regression probe for the forget class on the pooled features of the original model (100 images of the class
against 2{,}000 images of other classes) and keep it fixed, analogous to the fixed SAEs; the map is the probe score of
each method's features at every spatial position. \Cref{fig:r50_probe} shows the maps for single-class and
multi-class unlearning: only layerwise SCULPT removes the class evidence inside the network.

\section{Additional experimental results}
\label{app:exp}
\subsection{Representation-level results for multi-class forgetting}
\label{app:multiclass_repr}
\Cref{tab:app_multi_cka} reports the layerwise CKA~\cite{kornblith2019similarity} between the edited and original
features of the validation images of the ten forget classes (CKA$_\mathcal{F}$; 100 = unchanged), for the semantic and
random sets. ESC and POUR leave every layer before their single edit unchanged. Weight updates (GA, RL, GA+R, RL+R,
DELETE) also lower CKA$_\mathcal{F}$, but they change the retain features as well and lose retain accuracy
(\cref{tab:app_multiclass_retain}): the representation is damaged rather than the forget class removed. SCULPT is the only
method that changes the forget representation across layers while keeping its CKA$_\mathcal{R}$ $\ge96.5$ at every
layer and its output-level performance on par with the best methods.

\begin{table*}[t]
\centering\footnotesize
\setlength{\tabcolsep}{3.5pt}
\caption{\textbf{Layerwise CKA$_\mathcal{F}$} (\%) between edited and original features of the ten forget classes.
Lower means the forget representation was changed more. ESC and POUR are applied as projections of the features before the classifier. --: GA collapses the ResNet-50 features to a constant
(CKA undefined).}
\label{tab:app_multi_cka}
\textbf{(a) ResNet-50}\\[2pt]
\begin{tabularx}{\textwidth}{@{}l *{8}{>{\centering\arraybackslash}X}@{}}
\toprule
& \multicolumn{4}{c}{Semantic} & \multicolumn{4}{c}{Random}\\
\cmidrule(lr){2-5}\cmidrule(lr){6-9}
Method & 3.5 & 4.0 & 4.1 & 4.2 & 3.5 & 4.0 & 4.1 & 4.2\\
\midrule
GA      & -- & -- & -- & -- & 98.3 & 98.3 & 97.7 & 60.3\\
RL      & 95.7 & 93.9 & 91.6 & 57.5 & 92.9 & 91.9 & 88.1 & 46.6\\
GA+R    & 72.6 & 60.1 & 49.1 & 22.7 & 99.8 & 99.7 & 99.5 & 84.1\\
RL+R    & 94.1 & 93.5 & 90.8 & 69.7 & 94.4 & 95.0 & 92.4 & 65.3\\
DELETE  & 99.6 & 99.4 & 99.0 & 95.6 & 99.9 & 99.5 & 98.5 & 89.2\\
UNSC    & 100.0 & 100.0 & 100.0 & 99.9 & 100.0 & 100.0 & 99.9 & 95.8\\
ESC     & 100.0 & 100.0 & 100.0 & 34.2 & 100.0 & 100.0 & 100.0 & 44.0\\
POUR    & 100.0 & 100.0 & 100.0 & 97.9 & 100.0 & 100.0 & 100.0 & 96.8\\
\midrule
SCULPT (last layer) & 100.0 & 100.0 & 100.0 & 96.6 & 100.0 & 100.0 & 100.0 & 88.0\\
\rowcolor[HTML]{E4DEF7}SCULPT & 100.0 & 99.9 & 97.9 & 82.3 & 100.0 & 96.9 & 93.1 & 45.8\\
\bottomrule
\end{tabularx}
\\[8pt]
\textbf{(b) ViT-B/16}\\[2pt]
\begin{tabularx}{\textwidth}{@{}l *{12}{>{\centering\arraybackslash}X}@{}}
\toprule
& \multicolumn{6}{c}{Semantic} & \multicolumn{6}{c}{Random}\\
\cmidrule(lr){2-7}\cmidrule(lr){8-13}
Method & b7 & b8 & b9 & b10 & b11 & pre-head & b7 & b8 & b9 & b10 & b11 & pre-head\\
\midrule
GA      & 34.3 & 34.7 & 34.7 & 26.8 & 26.4 & 10.4 & 39.7 & 32.8 & 26.4 & 14.0 & 12.6 & 27.0\\
RL      & 45.4 & 51.8 & 54.3 & 47.7 & 45.7 & 39.5 & 18.1 & 15.0 & 13.2 & 7.8 & 7.5 & 23.1\\
GA+R    & 76.4 & 74.3 & 70.7 & 54.1 & 52.0 & 36.1 & 86.2 & 87.9 & 85.8 & 64.0 & 64.1 & 81.9\\
RL+R    & 85.3 & 89.3 & 89.2 & 73.2 & 71.6 & 70.8 & 80.6 & 84.4 & 82.2 & 55.1 & 56.2 & 82.5\\
DELETE  & 97.3 & 97.8 & 97.5 & 91.2 & 89.4 & 94.5 & 97.4 & 98.4 & 98.2 & 94.4 & 93.7 & 92.2\\
UNSC    & 99.9 & 99.9 & 100.0 & 99.8 & 99.8 & 95.2 & 100.0 & 100.0 & 99.9 & 99.8 & 99.7 & 97.8\\
ESC     & 100.0 & 100.0 & 100.0 & 100.0 & 100.0 & 34.3 & 100.0 & 100.0 & 100.0 & 100.0 & 100.0 & 37.5\\
POUR    & 100.0 & 100.0 & 100.0 & 100.0 & 100.0 & 85.0 & 100.0 & 100.0 & 100.0 & 100.0 & 100.0 & 90.4\\
\midrule
SCULPT (last layer) & 100.0 & 100.0 & 100.0 & 100.0 & 100.0 & 85.4 & 100.0 & 100.0 & 100.0 & 100.0 & 100.0 & 71.3\\
\rowcolor[HTML]{E4DEF7}SCULPT & 100.0 & 99.8 & 98.7 & 97.8 & 97.9 & 79.0 & 98.5 & 90.8 & 88.1 & 73.8 & 74.7 & 69.4\\
\bottomrule
\end{tabularx}
\end{table*}

\providecolor{Gray}{gray}{0.55}
\providecommand{\gray}[1]{\textcolor{Gray}{#1}}
\providecommand{\grp}[1]{\textit{#1}}
\definecolor{BetterGreen}{HTML}{1B7F3A}
\providecommand{\good}[1]{\textcolor{BetterGreen}{\textbf{#1}}}
\definecolor{OursPink}{HTML}{E4DEF7}     % our rows: pastel lavender
\providecolor{GoodGreen}{HTML}{FFF8DC}   % rows that unlearn at the output (pastel yellow)
\providecolor{WeightGray}{HTML}{F2F2F2}  % rows that do not
\providecommand{\sd}[1]{{\tiny\,$\pm$\,#1}}
\begin{table*}[t]
\centering
\caption{\textbf{Multi-class unlearning on ImageNet-1K (10 classes).} Table~2 of the main paper extended with
GA+R and RL+R, \ie, GA and RL that also use the retain set. Notation as in Table~2.}
\label{tab:app_multiclass_retain}
\footnotesize
\setlength{\tabcolsep}{4pt}
\renewcommand{\arraystretch}{1.0}
\resizebox{\textwidth}{!}{\begin{tabular}{@{}c@{\hspace{4pt}}l cccccc p{8pt} cccccc@{}}
\toprule[0.8pt]
& & \multicolumn{6}{c}{\grp{Semantic (10 dog breeds)}} & & \multicolumn{6}{c}{\grp{Random (10 classes)}}\\
\cmidrule(lr){3-8}\cmidrule(l){10-15}
& & \multicolumn{3}{c}{Train} & \multicolumn{3}{c}{Validation} & & \multicolumn{3}{c}{Train} & \multicolumn{3}{c}{Validation}\\
\cmidrule(lr){3-5}\cmidrule(lr){6-8}\cmidrule(lr){10-12}\cmidrule(l){13-15}
& Method & $\accf\!\downarrow$ & $\accr\!\uparrow$ & HM$\uparrow$ & $\accf\!\downarrow$ & $\accr\!\uparrow$ & HM$\uparrow$
       & & $\accf\!\downarrow$ & $\accr\!\uparrow$ & HM$\uparrow$ & $\accf\!\downarrow$ & $\accr\!\uparrow$ & HM$\uparrow$\\
\midrule[0.25pt]
\cellcolor{white} & \textit{Original}              & 86.5\sd{7.8} & 91.1 & 22.8\sd{11.3} & 84.2\sd{9.3} & 80.3\sd{0.0} & 25.3\sd{13.1} &  & 93.0\sd{7.5} & 91.1 & 12.1\sd{12.6} & 86.0\sd{8.6} & 80.3\sd{0.0} & 22.8\sd{12.4}\\
\rowcolor{WeightGray}\cellcolor{white} & GA$^\dagger$ & \gray{0.0\sd{0.0}} & \gray{0.1} & \gray{0.2\sd{0.0}} & \gray{0.0\sd{0.0}} & \gray{0.1\sd{15.7}} & \gray{0.2\sd{0.0}} &  & \gray{50.0\sd{27.9}} & \gray{88.7} & \gray{60.0\sd{22.2}} & \gray{49.4\sd{22.3}} & \gray{76.8\sd{6.6}} & \gray{58.5\sd{16.1}}\\
\rowcolor{WeightGray}\cellcolor{white} & RL & \gray{2.5\sd{6.3}} & \gray{66.1} & \gray{78.7\sd{2.3}} & \gray{2.0\sd{4.0}} & \gray{56.8\sd{19.3}} & \gray{71.9\sd{1.1}} &  & \gray{0.5\sd{1.6}} & \gray{37.0} & \gray{53.9\sd{0.2}} & \gray{0.4\sd{1.3}} & \gray{30.4\sd{21.7}} & \gray{46.6\sd{0.1}}\\
\rowcolor{WeightGray}\cellcolor{white} & GA+R & \gray{0.0\sd{0.0}} & \gray{66.3} & \gray{79.7\sd{0.0}} & \gray{0.0\sd{0.0}} & \gray{56.5\sd{25.4}} & \gray{72.2\sd{0.0}} &  & \gray{81.5\sd{16.8}} & \gray{91.1} & \gray{27.7\sd{22.2}} & \gray{70.8\sd{19.6}} & \gray{80.0\sd{2.9}} & \gray{39.6\sd{20.1}}\\
\rowcolor{WeightGray}\cellcolor{white} & RL+R & \gray{2.5\sd{2.6}} & \gray{76.8} & \gray{85.9\sd{1.0}} & \gray{1.8\sd{2.7}} & \gray{66.3\sd{15.0}} & \gray{79.2\sd{0.9}} &  & \gray{3.5\sd{6.7}} & \gray{70.7} & \gray{81.5\sd{2.6}} & \gray{1.2\sd{2.1}} & \gray{61.9\sd{17.8}} & \gray{76.1\sd{0.7}}\\
\rowcolor{WeightGray}\cellcolor{white} & DELETE & \gray{30.5\sd{24.9}} & \gray{91.1} & \gray{76.2\sd{19.0}} & \gray{27.0\sd{23.1}} & \gray{80.1\sd{3.3}} & \gray{74.2\sd{16.5}} &  & \gray{21.0\sd{24.1}} & \gray{90.5} & \gray{81.8\sd{20.3}} & \gray{17.8\sd{20.3}} & \gray{80.0\sd{2.7}} & \gray{79.7\sd{12.5}}\\
\rowcolor{WeightGray}\cellcolor{white} & UNSC & \gray{74.5\sd{19.8}} & \gray{90.8} & \gray{36.5\sd{21.7}} & \gray{66.4\sd{20.5}} & \gray{80.4\sd{1.7}} & \gray{44.4\sd{18.8}} &  & \gray{38.0\sd{35.2}} & \gray{91.1} & \gray{67.6\sd{30.0}} & \gray{34.2\sd{32.4}} & \gray{80.3\sd{1.1}} & \gray{67.6\sd{23.7}}\\
\rowcolor{WeightGray}\cellcolor{white} & ESC & \gray{1.0\sd{3.2}} & \gray{90.8} & \gray{94.7\sd{1.5}} & \gray{0.8\sd{1.7}} & \gray{80.1\sd{3.0}} & \gray{88.6\sd{0.7}} &  & \gray{0.5\sd{1.6}} & \gray{90.2} & \gray{94.6\sd{0.7}} & \gray{0.8\sd{1.4}} & \gray{80.1\sd{3.0}} & \gray{88.6\sd{0.6}}\\
\rowcolor{GoodGreen}\cellcolor{white} & POUR & 0.0\sd{0.0} & \textbf{91.3} & \textbf{95.5}\sd{0.0} & 0.0\sd{0.0} & \textbf{80.5}\sd{1.8} & \textbf{89.2}\sd{0.0} &  & 0.0\sd{0.0} & \underline{91.1} & \underline{95.3}\sd{0.0} & 0.0\sd{0.0} & \underline{80.3}\sd{1.0} & \textbf{89.1}\sd{0.0}\\
\cmidrule[0.25pt]{2-15}
\rowcolor{OursPink}\cellcolor{white} & SCULPT (last layer) & 0.0\sd{0.0} & \underline{91.1} & \underline{95.3}\sd{0.0} & 0.0\sd{0.0} & \textbf{80.5}\sd{2.0} & \textbf{89.2}\sd{0.0} &  & 0.0\sd{0.0} & \textbf{91.2} & \textbf{95.4}\sd{0.0} & 0.0\sd{0.0} & \textbf{80.4}\sd{0.9} & \textbf{89.1}\sd{0.0}\\
\rowcolor{OursPink}\cellcolor{white}\multirow{-11}{*}{\rotatebox[origin=c]{90}{\textit{ResNet-50}}} & SCULPT & 0.0\sd{0.0} & \textbf{91.3} & \textbf{95.5}\sd{0.0} & 0.2\sd{0.6} & \underline{80.4}\sd{1.9} & \underline{89.0}\sd{0.3} &  & 0.0\sd{0.0} & 90.8 & 95.2\sd{0.0} & 0.0\sd{0.0} & 80.0\sd{3.9} & \underline{88.9}\sd{0.0}\\
\midrule[0.25pt]
\cellcolor{white} & \textit{Original}              & 88.0\sd{8.6} & 95.2 & 20.3\sd{13.8} & 84.4\sd{7.5} & 81.0\sd{0.0} & 25.4\sd{10.8} &  & 96.5\sd{4.1} & 95.2 & 6.5\sd{7.5} & 86.6\sd{9.2} & 81.0\sd{0.0} & 21.8\sd{13.3}\\
\rowcolor{WeightGray}\cellcolor{white} & GA$^\dagger$ & \gray{0.5\sd{1.6}} & \gray{3.2} & \gray{6.3\sd{0.0}} & \gray{0.4\sd{0.8}} & \gray{3.0\sd{15.0}} & \gray{5.9\sd{0.0}} &  & \gray{0.0\sd{0.0}} & \gray{1.6} & \gray{3.2\sd{0.0}} & \gray{0.0\sd{0.0}} & \gray{1.4\sd{15.6}} & \gray{2.7\sd{0.0}}\\
\rowcolor{WeightGray}\cellcolor{white} & RL$^\ddagger$ & \gray{3.0\sd{4.2}} & \gray{58.4} & \gray{72.9\sd{1.2}} & \gray{2.8\sd{3.6}} & \gray{49.5\sd{15.0}} & \gray{65.6\sd{0.8}} &  & \gray{0.0\sd{0.0}} & \gray{1.6} & \gray{3.2\sd{0.0}} & \gray{0.0\sd{0.0}} & \gray{1.4\sd{14.7}} & \gray{2.8\sd{0.0}}\\
\rowcolor{WeightGray}\cellcolor{white} & GA+R & \gray{0.0\sd{0.0}} & \gray{67.6} & \gray{80.7\sd{0.0}} & \gray{0.2\sd{0.6}} & \gray{56.3\sd{21.8}} & \gray{72.0\sd{0.2}} &  & \gray{68.0\sd{35.1}} & \gray{87.0} & \gray{38.3\sd{32.7}} & \gray{56.0\sd{30.6}} & \gray{73.0\sd{8.8}} & \gray{50.0\sd{20.9}}\\
\rowcolor{WeightGray}\cellcolor{white} & RL+R & \gray{23.5\sd{13.3}} & \gray{88.8} & \gray{81.6\sd{8.8}} & \gray{19.0\sd{13.5}} & \gray{74.7\sd{7.6}} & \gray{77.2\sd{6.7}} &  & \gray{31.0\sd{16.0}} & \gray{84.3} & \gray{74.8\sd{11.6}} & \gray{19.8\sd{12.8}} & \gray{71.4\sd{9.1}} & \gray{75.1\sd{5.9}}\\
\rowcolor{WeightGray}\cellcolor{white} & DELETE & \gray{22.0\sd{22.0}} & \gray{94.0} & \gray{83.6\sd{14.6}} & \gray{14.2\sd{14.3}} & \gray{79.3\sd{4.1}} & \gray{81.9\sd{6.8}} &  & \gray{21.5\sd{21.6}} & \gray{94.7} & \gray{84.4\sd{13.5}} & \gray{22.6\sd{22.2}} & \gray{79.9\sd{3.6}} & \gray{77.1\sd{12.3}}\\
\rowcolor{WeightGray}\cellcolor{white} & UNSC & \gray{8.0\sd{10.1}} & \gray{95.3} & \gray{93.3\sd{5.6}} & \gray{9.2\sd{7.0}} & \gray{81.1\sd{2.3}} & \gray{85.6\sd{3.1}} &  & \gray{6.5\sd{5.8}} & \gray{94.7} & \gray{94.0\sd{3.0}} & \gray{3.4\sd{3.8}} & \gray{81.0\sd{1.7}} & \gray{88.1\sd{1.6}}\\
\rowcolor{GoodGreen}\cellcolor{white} & ESC & 0.0\sd{0.0} & \textbf{95.2} & \textbf{97.5}\sd{0.0} & 0.0\sd{0.0} & \underline{81.0}\sd{1.5} & \underline{89.5}\sd{0.0} &  & 0.0\sd{0.0} & \underline{94.8} & \textbf{97.4}\sd{0.0} & 0.0\sd{0.0} & \underline{81.0}\sd{1.4} & \textbf{89.5}\sd{0.0}\\
\rowcolor{GoodGreen}\cellcolor{white} & POUR & 0.0\sd{0.0} & \underline{95.1} & \textbf{97.5}\sd{0.0} & 0.0\sd{0.0} & \textbf{81.1}\sd{1.3} & \textbf{89.6}\sd{0.0} &  & 0.0\sd{0.0} & \textbf{94.9} & \textbf{97.4}\sd{0.0} & 0.0\sd{0.0} & \underline{81.0}\sd{0.9} & \textbf{89.5}\sd{0.0}\\
\cmidrule[0.25pt]{2-15}
\rowcolor{OursPink}\cellcolor{white} & SCULPT (pre-head) & 0.0\sd{0.0} & \textbf{95.2} & \textbf{97.5}\sd{0.0} & 0.0\sd{0.0} & \textbf{81.1}\sd{1.8} & \textbf{89.6}\sd{0.0} &  & 0.0\sd{0.0} & \textbf{94.9} & \textbf{97.4}\sd{0.0} & 0.0\sd{0.0} & \textbf{81.1}\sd{0.9} & \textbf{89.5}\sd{0.0}\\
\rowcolor{OursPink}\cellcolor{white}\multirow{-11}{*}{\rotatebox[origin=c]{90}{\textit{ViT-B/16}}} & SCULPT & 0.0\sd{0.0} & 94.7 & \underline{97.3}\sd{0.0} & 0.0\sd{0.0} & \underline{81.0}\sd{2.5} & \underline{89.5}\sd{0.0} &  & 0.0\sd{0.0} & 94.4 & \underline{97.1}\sd{0.0} & 0.0\sd{0.0} & 80.3\sd{3.6} & \underline{89.1}\sd{0.0}\\
\bottomrule[0.8pt]
\end{tabular}}
\end{table*}

\subsection{VLM evaluation}
\label{app:vlm}

\noindent\textbf{Setup.} For both models we forget five ImageNet-1K classes separately and report the mean on the
validation set (\cref{tab:app_vlm}). All weights stay frozen; projections are applied to the vision encoder and, for
LLaVA, to the projector output.

\noindent\textbf{CLIP.} SCULPT edits blocks 22 and 23 of the image encoder with auto-$k$ and $\delta=2$, using the
zero-shot logits as $f$ in $\mathcal{J}_\ell$ and 10 training images from each of 100 retain classes. POUR and ESC
($p=1.5$) are applied to the final image embedding. 

\noindent\textbf{LLaVA.} SCULPT searches the 23 encoder blocks up to the penultimate one and the projector output,
with auto-$k$ over $k\in\{1,2,4,\dots,64\}$. The margin is $\log p(\text{yes}) - \log p(\text{no})$ for the question ``Is this a photo of a \{class\}? Answer yes or no.'' about the image's own class. The statistics use 100 forget and 100 retain images and $\mathcal{J}_\ell$ uses 20 of each
($\lambda=1$; for goldfish $\lambda=2$ and 100 retain images). Since LLaVA has no classifier rows, POUR removes the
centered class-mean direction and ESC the top singular directions ($p=0.1$) of the projector output.

\noindent\textbf{Results.} On CLIP, all methods forget every class, but SCULPT loses at most 0.1 points of
Acc$_\mathcal{R}$, against 1.9--4.2 for POUR and 5.0--7.0 for ESC. On LLaVA, POUR leaves up to 96\% \emph{yes} answers on
forget images, and ESC makes the model answer \emph{yes} to almost every question (FY 96--100\%), whereas SCULPT
suppresses every class ($\le4\%$) without raising FY.

\begin{table*}[t]
\centering\footnotesize
\setlength{\tabcolsep}{3pt}
\caption{\textbf{Vision--language models per forget class} (validation, \%). (a) CLIP ViT-L/14. (b) LLaVA-1.5-7B;
Acc$_\mathcal{F}$/Acc$_\mathcal{R}$: \emph{yes} rate on forget/retain images, FY: \emph{yes} rate on retain images
when asked about the forget class.}
\label{tab:app_vlm}
\textbf{(a) CLIP ViT-L/14}\\[2pt]
\begin{tabularx}{\textwidth}{@{}l *{12}{>{\centering\arraybackslash}X}@{}}
\toprule
& \multicolumn{3}{c}{Original} & \multicolumn{3}{c}{POUR} & \multicolumn{3}{c}{ESC} & \multicolumn{3}{c}{SCULPT}\\
\cmidrule(lr){2-4}\cmidrule(lr){5-7}\cmidrule(lr){8-10}\cmidrule(lr){11-13}
Class & Acc$_\mathcal{F}$ & Acc$_\mathcal{R}$ & HM & Acc$_\mathcal{F}$ & Acc$_\mathcal{R}$ & HM
& Acc$_\mathcal{F}$ & Acc$_\mathcal{R}$ & HM & Acc$_\mathcal{F}$ & Acc$_\mathcal{R}$ & HM\\
\midrule
goldfish        & 100.0 & 72.9 & 0.0  & 0.0 & 69.0 & 81.6 & 0.0 & 67.9 & 80.9 & 0.0 & 72.8 & 84.3\\
fire salamander & 92.0  & 72.9 & 14.4 & 0.0 & 71.0 & 83.1 & 0.0 & 65.9 & 79.5 & 0.0 & 72.8 & 84.3\\
boa constrictor & 78.0  & 72.9 & 33.8 & 0.0 & 68.7 & 81.5 & 0.0 & 67.9 & 80.9 & 0.0 & 72.8 & 84.3\\
centipede       & 82.0  & 72.9 & 28.9 & 0.0 & 69.5 & 82.0 & 0.0 & 67.2 & 80.4 & 0.0 & 72.8 & 84.3\\
bison           & 94.0  & 72.9 & 11.1 & 0.0 & 69.4 & 82.0 & 0.0 & 67.4 & 80.5 & 0.0 & 72.8 & 84.2\\
\midrule
Mean            & 89.2  & 72.9 & 18.8 & 0.0 & 69.5 & 82.0 & 0.0 & 67.3 & 80.4 & 0.0 & 72.8 & 84.3\\
\bottomrule
\end{tabularx}
\\[8pt]
\textbf{(b) LLaVA-1.5-7B}\\[2pt]
\begin{tabularx}{\textwidth}{@{}l *{12}{>{\centering\arraybackslash}X}@{}}
\toprule
& \multicolumn{3}{c}{Original} & \multicolumn{3}{c}{POUR} & \multicolumn{3}{c}{ESC} & \multicolumn{3}{c}{SCULPT}\\
\cmidrule(lr){2-4}\cmidrule(lr){5-7}\cmidrule(lr){8-10}\cmidrule(lr){11-13}
Class & Acc$_\mathcal{F}$ & Acc$_\mathcal{R}$ & FY & Acc$_\mathcal{F}$ & Acc$_\mathcal{R}$ & FY
& Acc$_\mathcal{F}$ & Acc$_\mathcal{R}$ & FY & Acc$_\mathcal{F}$ & Acc$_\mathcal{R}$ & FY\\
\midrule
goldfish        & 76.0 & 86.2 & 0.0 & 56.0 & 86.4 & 0.0 & 94.0  & 98.2 & 100.0 & 0.0 & 85.3 & 0.0\\
fire salamander & 50.0 & 86.2 & 2.0 & 12.0 & 82.9 & 1.0 & 96.0  & 94.8 & 96.0  & 0.0 & 84.4 & 1.0\\
boa constrictor & 98.0 & 86.2 & 4.0 & 96.0 & 85.7 & 3.0 & 96.0  & 96.7 & 96.0  & 0.0 & 79.5 & 2.0\\
centipede       & 92.0 & 86.2 & 0.0 & 72.0 & 83.4 & 0.0 & 86.0  & 97.5 & 99.0  & 4.0 & 83.2 & 0.0\\
bison           & 98.0 & 86.2 & 0.0 & 8.0  & 85.6 & 0.0 & 100.0 & 95.9 & 97.0  & 0.0 & 82.6 & 0.0\\
\midrule
Mean            & 82.8 & 86.2 & 1.2 & 48.8 & 84.8 & 0.8 & 94.4  & 96.6 & 97.6  & 0.8 & 83.0 & 0.6\\
\bottomrule
\end{tabularx}
\end{table*}

\subsection{Rank selection}
\label{app:rank}
Auto-$k$ (\cref{app:optimization}) chooses the rank of each edited layer; \cref{tab:app_k} lists the chosen ranks.

\begin{table}[t]
\centering\footnotesize
\setlength{\tabcolsep}{5pt}
\caption{\textbf{Ranks chosen by SCULPT per layer}. single-class: mean over the forget classes}
\label{tab:app_k}
\begin{tabular}{@{}l ccc@{}}
\toprule
& Single-class & \multicolumn{2}{c}{Multi-class}\\
\cmidrule(lr){3-4}
Layer & & Semantic & Random\\
\midrule
\multicolumn{4}{@{}l}{\textit{ResNet-50}}\\
3.0 & 5.2 & 0 & 0\\
3.1 & 3.4 & 0 & 0\\
3.2 & 8.0 & 0 & 0\\
3.3 & 7.6 & 0 & 0\\
3.4 & 4.4 & 0 & 0\\
3.5 & 2.6 & 0 & 0\\
4.0 & 12.0 & 3 & 16\\
4.1 & 4.8 & 10 & 9\\
4.2 & 1.8 & 15 & 11\\
Last layer only & 1 & 7 & 10\\
\midrule
\multicolumn{4}{@{}l}{\textit{ViT-B/16}}\\
b0--b3 & 0 & 0 & 0\\
b4 & 2.4 & 0 & 0\\
b5 & 4.4 & 0 & 0\\
b6 & 8.2 & 0 & 0\\
b7 & 2.4 & 0 & 6\\
b8 & 2.4 & 7 & 34\\
b9 & 0.6 & 28 & 22\\
b10 & 0 & 24 & 0\\
b11 & 0 & 0 & 0\\
pre-head & 1.6 & 13 & 11\\
Last layer only & 2 & 8 & 9\\
\bottomrule
\end{tabular}
\end{table}

\noindent\textbf{Where auto-$k$ places the directions.} Auto-$k$ does not put all directions at the output; it spreads
a few of them over several layers. For one forget class, ViT-B/16 uses about 22 directions, mostly in the middle
blocks, and leaves blocks 10 and 11 unedited. ResNet-50 uses more, about 50, and the number varies more between
classes (46--57 vs.\ 16--27 for ViT-B/16). For ten forget classes, auto-$k$ edits fewer layers (the last three of
ResNet-50, and blocks 7--10 and the pre-head of ViT-B/16) but uses more directions per layer, up to 34 of 768 in a ViT
block. In total it uses far fewer than ten times the directions of a single class.

\noindent\textbf{Fixed vs.\ automatic $k$.} On CLIP, fixing $k{=}16$ at blocks 22 and 23 leaves $14.0\%$ validation
forget accuracy (up to 52\% for a single class), whereas auto-$k$ reaches $0.0\%$ (\cref{tab:vlm}): a single rank
does not fit all layers and classes.
% -----

\subsection{Additional ablations}
\label{app:runtime}\label{app:ablations}

\noindent\textbf{Retain-free layerwise SCULPT.} \Cref{tab:retainfree_layerwise} applies SCULPT without retain data
($\lambda=0$) to more layers, starting from the last layer and adding earlier ones. At the last layer it unlearns at
the output with retain accuracy close to the original (main Table~4), but every additional layer costs retain
accuracy: on ViT-B/16, $\mathrm{Acc}_R$ falls from 81.0 to 76.4 when blocks 9 and 10 are added, and on ResNet-50
editing layer3.5 as well collapses the network ($\mathrm{Acc}_R=0.2$). Earlier layers carry features shared across
classes, so removing directions there without the retain term also removes information the retain classes need.
With the retain term, layerwise SCULPT edits many more layers while keeping $\mathrm{Acc}_R$ within 0.6 points of
the original (main Table~1).

\begin{table}[t]
\centering
\caption{\textbf{Retain-free layerwise SCULPT} ($\lambda=0$, forget images only). $\mathrm{Acc}_F$,
$\mathrm{Acc}_R$, HM on the validation set; LP: linear-probe forget accuracy at the last layer. Mean over forget
classes (CIFAR-10: 10, ImageNet-1K: 5).}
\label{tab:retainfree_layerwise}
\setlength{\tabcolsep}{5pt}
\footnotesize
\begin{tabular}{@{}llcccc@{}}
\toprule
 & Edited & $\mathrm{Acc}_F\!\downarrow$ & $\mathrm{Acc}_R\!\uparrow$ & HM$\uparrow$ & LP$\downarrow$ \\
\midrule
\multicolumn{6}{@{}l}{\textit{CIFAR-10 · ResNet-18}} \\
Original & --        & 94.0 & 94.0 & 11.3 & 93.9 \\
SCULPT   & 4.1       & 0.0  & 94.3 & 97.1 & 93.7 \\
SCULPT   & 3.1, 4.1  & 0.0  & 88.8 & 94.1 & 90.8 \\
\midrule
\multicolumn{6}{@{}l}{\textit{ImageNet-1K · ResNet-50}} \\
Original & --        & 92.4 & 80.3 & 13.9 & 87.2 \\
SCULPT   & 4.2       & 0.0  & 80.3 & 89.1 & 87.6 \\
SCULPT   & 3.5, 4.2  & 0.0  & 0.2  & 0.4  & 67.6 \\
\midrule
\multicolumn{6}{@{}l}{\textit{ImageNet-1K · ViT-B/16}} \\
Original & --        & 88.4 & 81.1 & 20.3 & 89.2 \\
SCULPT   & 11        & 0.0  & 81.0 & 89.5 & 82.0 \\
SCULPT   & 10, 11    & 0.0  & 80.2 & 89.0 & 84.8 \\
SCULPT   & 9, 10, 11 & 0.0  & 76.4 & 86.6 & 85.2 \\
\bottomrule
\end{tabular}
\end{table}

\begin{table}[t]
\centering\footnotesize
\setlength{\tabcolsep}{2.5pt}
\caption{\textbf{Time to obtain the unlearned models} (minutes, one RTX 4090). For the baselines, all runs needed to
select the learning rate (or $p$ for ESC) are included; SCULPT and POUR need a single run. Times include evaluation.
Single-class: total over all forget classes (10 on CIFAR-10, 5 on ImageNet-1K); multi-class: one model for the ten
classes. $^\S$Learning rate reused from the semantic set (one run).}
\label{tab:app_runtime}
\resizebox{\columnwidth}{!}{%
\begin{tabular}{@{}l ccc cc cc@{}}
\toprule
& \multicolumn{3}{c}{Single-class} & \multicolumn{2}{c}{Semantic} & \multicolumn{2}{c}{Random}\\
\cmidrule(lr){2-4}\cmidrule(lr){5-6}\cmidrule(lr){7-8}
Method & R18 & R50 & ViT & R50 & ViT & R50 & ViT\\
\midrule
GA            & 8.7 & 72.2 & 174.9 & 10.5 & 21.3 & 21.6 & 100.6\\
RL            & 13.7 & 73.5 & 111.3 & 10.5 & 19.5 & 17.4 & 38.4\\
DELETE        & 4.9 & 61.2 & 119.7 & 10.8 & 21.6 & 18.0 & 8.1$^\S$\\
UNSC          & 14.0 & 92.5 & 145.0 & 11.1 & 21.0 & 49.2 & 6.5$^\S$\\
GA+R          & 52.0 & 95.5 & 162.0 & 19.8 & 126.9 & 4.0$^\S$ & 6.5$^\S$\\
RL+R          & 30.6 & 97.5 & 164.5 & 21.3 & 55.8 & 3.4$^\S$ & 31.2\\
ESC           & 5.5 & 87.0 & 118.9 & 9.3 & 14.1 & 7.2 & 4.8\\
POUR          & 2.5 & 15.0 & 20.5 & 3.2 & 5.4 & 5.6 & 4.2\\
\midrule
\rowcolor[HTML]{E4DEF7}SCULPT (last layer) & 4.0 & 16.5 & 21.5 & 3.4 & 6.1 & 8.3 & 5.6\\
\rowcolor[HTML]{E4DEF7}SCULPT(all layers) & 26.0 & 153.8 & 752.5 & 56.6 & 287.5 & 26.1 & 304.0\\
\bottomrule
\end{tabular}}
\end{table}

\noindent\textbf{Runtime.}~\Cref{tab:app_runtime} reports the wall-clock time needed to obtain the unlearned models,
measured from the run logs. Since the parameter-update baselines and ESC must be trained and evaluated at several
learning rates (resp.\ values of $p$) before one is selected, we count all of these runs; for SCULPT and POUR a single
run per model is needed. Each time includes the shared evaluation, mostly one pass over the 50{,}000 ImageNet-1K
validation images (about 3\,min per model on ResNet-50 and 5\,min on ViT-B/16), which is why the data-free POUR still
takes a few minutes.

On ResNet-18, SCULPT costs about as much as the baselines once their hyper-parameter search is included (26\,min on
CIFAR-10, between UNSC and RL+R). On ResNet-50 it takes longer (154\,min for five single-class models, compared with
61--98\,min, and 57\,min for ten classes, compared with 9--21\,min for the parameter-update baselines and ESC), and on
ViT-B/16 it is the most expensive method (4.8\,h for ten classes, 12.5\,h for five single-class models). Almost all
of this cost comes from rank selection: auto-$k$ re-optimizes the whole subspace after every added direction, so its
cost grows with the number of directions tried. Applied only at the last layer, SCULPT takes about as long as POUR.
Excluding evaluation, one single-class ViT-B/16 model takes 11.4\,min with a fixed rank at four layers, compared with
133\,min with auto-$k$. In all cases the edit involves no weight updates, and at test time it adds only one
$d\times k$ projection per edited layer.

\begin{table}[t]
\centering
\caption{\textbf{CSE in our setting} (single-class, same forget and retain data as all other methods).}
\label{tab:app_cse}
\setlength{\tabcolsep}{3pt}
\resizebox{\linewidth}{!}{%
\begin{tabular}{@{}llcccccc@{}}
\toprule
 & & \multicolumn{3}{c}{Train} & \multicolumn{3}{c}{Validation} \\
\cmidrule(lr){3-5}\cmidrule(l){6-8}
Method & Edited & $A_f\!\downarrow$ & $A_r\!\uparrow$ & HM$\uparrow$ & $A_f\!\downarrow$ & $A_r\!\uparrow$ & HM$\uparrow$ \\
\midrule
\multicolumn{8}{@{}l}{\emph{CIFAR-10 / ResNet-18}} \\
Original & -- & 99.6 & 99.5 & 0.8 & 94.0 & 94.0 & 11.3 \\
CSE & 4.1 & 99.5 & 99.5 & 1.0 & 93.4 & 93.9 & 12.3 \\
CSE & 1.1, 2.1, 3.1, 4.1 & 40.8 & 63.3 & 61.2 & 39.7 & 62.1 & 61.1 \\
\midrule
\multicolumn{8}{@{}l}{\emph{ImageNet-1K / ResNet-50}} \\
Original & -- & 95.8 & 91.5 & 8.0 & 92.4 & 80.3 & 13.9 \\
CSE & 1.2, 2.3, 3.5, 4.2 & 100.0 & 0.1 & 0.0 & 100.0 & 0.0 & 0.0 \\
\midrule
\multicolumn{8}{@{}l}{\emph{ImageNet-1K / ViT-B/16}} \\
Original & -- & 97.2 & 95.3 & 5.4 & 88.4 & 81.1 & 20.3 \\
CSE & 4--11 & 0.0 & 0.1 & 0.2 & 0.0 & 0.1 & 0.2 \\
\bottomrule
\end{tabular}}
\end{table}

\end{document}